\pdfoutput=1
\documentclass[10pt,twocolumn,letterpaper]{article}

\usepackage[pagenumbers]{cvpr}

\usepackage{bm}
\usepackage{cuted}
\usepackage{tikz}
\usetikzlibrary{arrows.meta,backgrounds,calc,fit,positioning}
\usepackage{algorithm}
\usepackage[noend]{algpseudocode}

\newcounter{aotstage}

\makeatletter
\def\theHALG@line{\thealgorithm.\arabic{ALG@line}}
\makeatother

\definecolor{aotBlue}{HTML}{2B6F9C}
\definecolor{aotCyan}{HTML}{3AA6A0}
\definecolor{aotGreen}{HTML}{4E8B57}
\definecolor{aotOrange}{HTML}{D9822B}
\definecolor{aotRed}{HTML}{B94A48}
\definecolor{aotInk}{HTML}{2F3437}
\definecolor{aotGrid}{HTML}{AEB7BC}
\definecolor{aotLight}{HTML}{EEF2F3}
\tikzset{
  aot diagram/.style={font=\sffamily\scriptsize,text=aotInk,
    >=Latex,line cap=round,line join=round},
  aot title/.style={font=\sffamily\bfseries\scriptsize,anchor=west},
  aot note/.style={font=\sffamily\scriptsize,align=center},
  aot grid/.style={draw=aotGrid,line width=0.45pt},
  aot surface/.style={draw=aotBlue,line width=1.25pt},
  aot dual/.style={draw=aotGreen,line width=1.15pt},
  aot flow/.style={-{Latex[length=1.7mm]},draw=aotInk!70,line width=0.65pt},
  aot split/.style={draw=aotOrange,dashed,line width=0.7pt},
  aot box/.style={draw=aotGrid,rounded corners=2pt,fill=aotLight,
    align=center,inner sep=5pt},
  aot pending/.style={draw=aotGrid!70,fill=aotLight!55,
    rounded corners=1.5pt,line width=0.4pt}
}

\iftoggle{cvprfinal}{}{
  \leftlinenumbers*
  \setlength{\linenumbersep}{3pt}
}

\definecolor{cvprblue}{rgb}{0.21,0.49,0.74}
\usepackage[pagebackref,breaklinks,colorlinks,allcolors=cvprblue]{hyperref}

\title{Adaptive Octree Contouring for Scalable High-Fidelity Mesh Representation}

\author{Koushlendra Singh Jadon$^{1,2\star}$ \quad
Christopher May$^{1}$ \quad
Philip Becker-Ehmck$^{2}$ \quad
Botond Cseke$^{2}$\\
J\"org Franke$^{1}$ \quad
Sebastian Reitelsh\"ofer$^{1}$\\
$^{1}$Friedrich-Alexander-Universit\"at Erlangen-N\"urnberg \qquad
$^{2}$Volkswagen AG}

\begin{document}
\maketitle
{\renewcommand{\thefootnote}{$\star$}\footnotetext{Work done during an internship at Volkswagen AG.}}
\begin{strip}
  \centering
  \includegraphics[width=\textwidth]{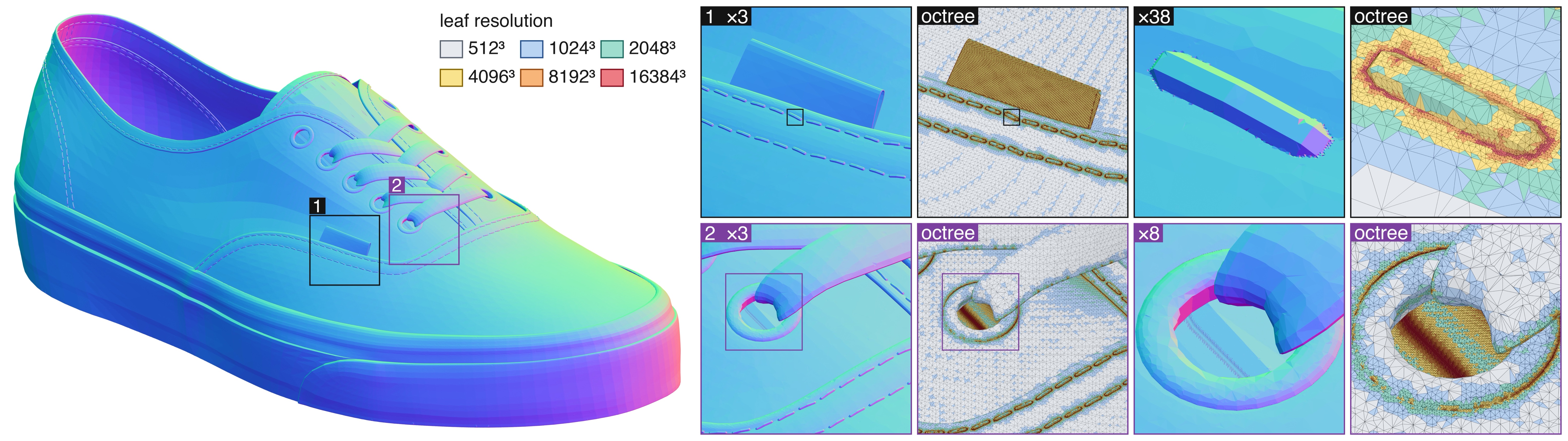}
  \captionsetup{hypcap=false}
  \captionof{figure}{\textbf{AOC on a shoe mesh.}
  The panels show the encoding and decoding of a Toys4K shoe mesh with an octree at resolutions $512^3$--$16384^3$.
  The color scheme represents the surface normals in RGB false colors.
  The zoomed-in regions show how AOC adaptively refines the resolution only where it is needed.
  The colored triangles highlight the chosen leaf resolution.}
  \captionsetup{hypcap=true}
  \label{fig:teaser}
\end{strip}

\newcommand{\TauObjCdLowPctEightK}{22.3}
\newcommand{\TauObjCdLowPctTwoK}{16.6}
\newcommand{\TauObjCdOffPctEightK}{43.9}
\newcommand{\TauObjCdOffPctTwoK}{34.6}
\newcommand{\TauObjDominatedEight}{5}
\newcommand{\TauObjFrontCdEightDef}{0.732}
\newcommand{\TauObjFrontCdFourLow}{0.627}
\newcommand{\TauObjFrontTokEightDef}{3.17}
\newcommand{\TauObjFrontTokFourLow}{1.80}
\newcommand{\TauObjInterLowFourEight}{0.981}
\newcommand{\TauObjInterLowFourEightHi}{0.985}
\newcommand{\TauObjInterLowFourEightLo}{0.977}
\newcommand{\TauObjInterLowTwoFour}{0.950}
\newcommand{\TauObjInterLowTwoFourHi}{0.959}
\newcommand{\TauObjInterLowTwoFourLo}{0.940}
\newcommand{\TauObjInterOffFourEight}{1.016}
\newcommand{\TauObjInterOffTwoFour}{1.053}
\newcommand{\TauObjLeafMidSharePct}{96}
\newcommand{\TauObjLeafTopSharePct}{11}
\newcommand{\TauObjMeanCdLowPctHi}{22.3}
\newcommand{\TauObjMeanCdLowPctLo}{16.6}
\newcommand{\TauObjMeanCdOffPctHi}{43.9}
\newcommand{\TauObjMeanCdOffPctLo}{34.6}
\newcommand{\TauObjMeanLeavesLowPctHi}{11.7}
\newcommand{\TauObjMeanLeavesLowPctLo}{6.4}
\newcommand{\TauObjMeanLeavesOffPctMax}{4.0}
\newcommand{\TauObjN}{500}
\newcommand{\TauObjSamples}{1{,}000{,}000}
\newcommand{\TauObjStrataQfiveCd}{0.611}
\newcommand{\TauObjStrataQfiveCdOff}{1.570}
\newcommand{\TauObjStrataQfiveFaces}{139{,}957}
\newcommand{\TauObjStrataQfiveTok}{1.373}
\newcommand{\TauObjStrataQoneCd}{0.977}
\newcommand{\TauObjStrataQoneCdOff}{1.085}
\newcommand{\TauObjStrataQoneFaces}{3{,}782}
\newcommand{\TauObjStrataQoneTok}{1.002}
\newcommand{\TauObjTokLowPctHi}{11.7}
\newcommand{\TauObjTokLowPctLo}{6.4}
\newcommand{\TauObjTokOffPctMax}{4.0}

\newcommand{\ScalBaseShareSixteenK}{15}
\newcommand{\ScalBaseShareTwoK}{68}
\newcommand{\ScalCategories}{100}
\newcommand{\ScalCrossMeanCdDiffMax}{0.04}
\newcommand{\ScalMRBaseTenEightKVsOvoxelCd}{0.43}
\newcommand{\ScalMREightKVsFourKTok}{1.66}
\newcommand{\ScalMRFourKVsTwoKTok}{1.42}
\newcommand{\ScalMRSixteenKVsEightKTok}{1.86}
\newcommand{\ScalMRSixteenKVsTwoKTok}{4.4}
\newcommand{\ScalMRTwoKVsOvTenTok}{0.35}
\newcommand{\ScalMRTwoKVsOvTenTris}{0.34}
\newcommand{\ScalMeanFOneMin}{0.9999}
\newcommand{\ScalMeanInternalSixteenK}{9.8}
\newcommand{\ScalMeanInternalTwoK}{4.2}
\newcommand{\ScalMeanTokFct}{10.27}
\newcommand{\ScalN}{496}
\newcommand{\ScalRefCleanN}{79}
\newcommand{\ScalRefNmPct}{22}
\newcommand{\ScalRefSiPct}{82}
\newcommand{\ScalSamples}{100{,}000}
\newcommand{\ScalSiDropAot}{0.32}
\newcommand{\ScalSiDropFct}{0.55}
\newcommand{\ScalSiDropOvoxel}{0.87}
\newcommand{\ScalTopShareSixteenK}{39}

\newcommand{\VaeCdPctDora}{35.0}
\newcommand{\VaeCdPctToys}{27.1}
\newcommand{\VaeDoraDistinct}{492}
\newcommand{\VaeDoraN}{481}
\newcommand{\VaeDoraPop}{1{,}850}
\newcommand{\VaeDoraSampled}{500}
\newcommand{\VaeFacesRatioTtwoHi}{3.8}
\newcommand{\VaeFacesRatioTtwoLo}{2.6}
\newcommand{\VaeMdPctDora}{52.0}
\newcommand{\VaeMdPctToys}{63.2}
\newcommand{\VaeSfRatioDora}{7}
\newcommand{\VaeSfRatioToys}{12}
\newcommand{\VaeToysCategories}{105}
\newcommand{\VaeToysN}{492}
\newcommand{\VaeToysPerCategory}{5}
\newcommand{\VaeToysSampled}{525}

\begin{abstract}
We propose Adaptive Octree Contouring (AOC), an adaptive octree representation of 3D meshes, together with a corresponding VAE.
Sparse voxel-based contouring methods as field-free representations have recently gained significant traction in 3D mesh representation and learning.
Field-based methods represent meshes as more generic neural fields, such as SDFs, UDFs and their variants.
These, however, do not remove the intrinsic cost of voxelization: the field is typically queried at (sparse) grid nodes, and the mesh is reconstructed by marching-cubes-type methods.
Field-free voxel representations instead store local surface and connectivity information directly in the voxel features, therefore, the mesh is recovered without iso-surface extraction.
However, most approaches still use a uniform grid in which every surface voxel is stored at the finest resolution, regardless of how much geometry it contains.
AOC is a field-free representation on an adaptive octree.
A cell is refined only where its surface consists of more than one patch or cannot be represented by one vertex within a threshold.
Each leaf stores a vertex, a normal and the orientation of its edge crossings, which is enough to rebuild the mesh in closed form by dual contouring across octree levels without a field.
AOC spans resolutions from 512³ to 16384³, beyond the 2048³ of uniform field-free methods achieving better accuracy with fewer active voxels.
We also propose an AOC-based VAE that uses the pretrained Trellis-2 core at the base resolution and adds octree encoding and decoding stages.
Currently, our VAE reconstructs meshes at up to 2048³ while preserving the original octree structure, with far fewer output mesh faces than other field-free methods.
\end{abstract}

\section{Introduction}
\label{sec:introduction}

\begin{figure*}[t]
  \centering
  \begin{subfigure}[b]{0.245\linewidth}\centering
    \includegraphics[width=\linewidth]{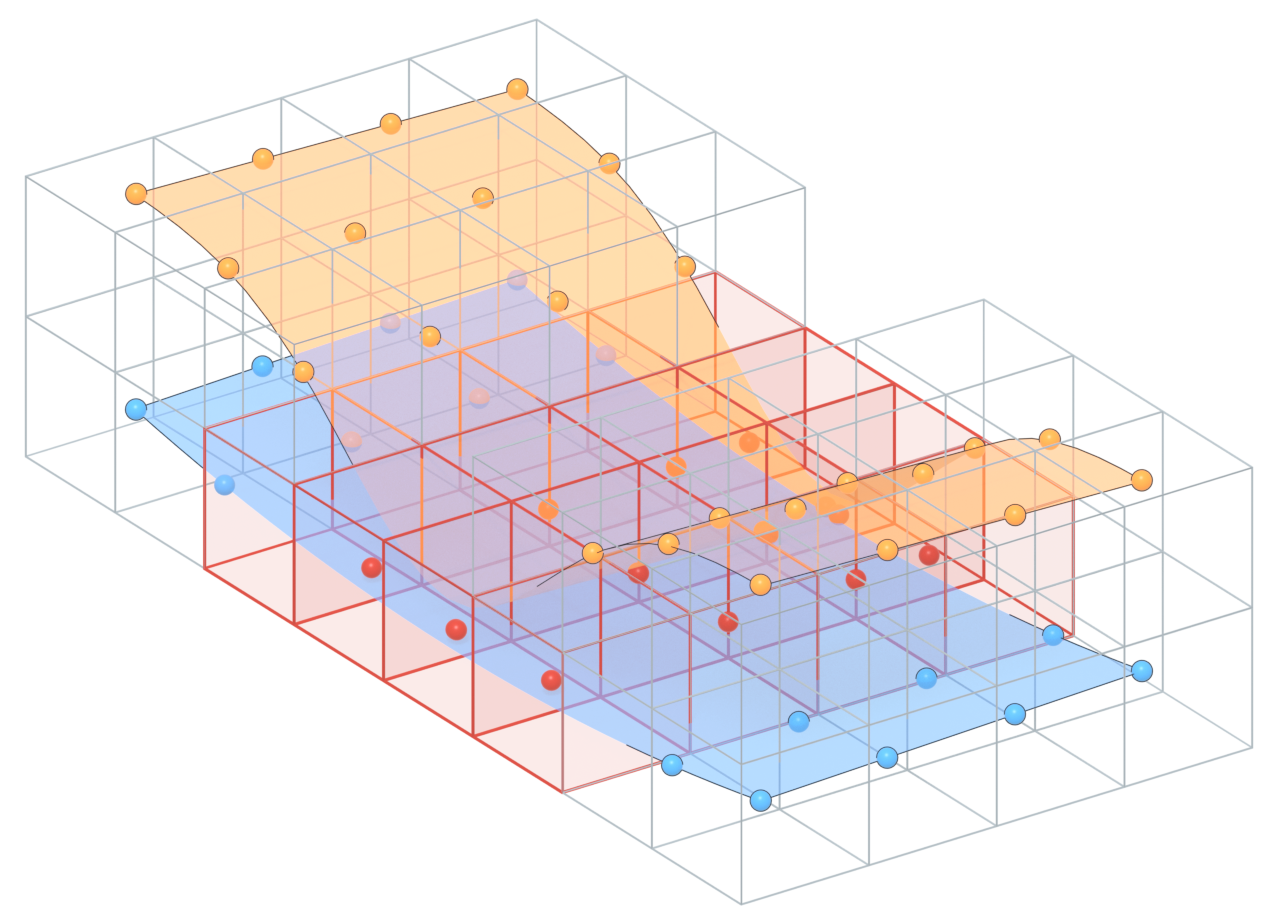}
    \caption{Uniform grid}\label{fig:aot-overview-a}
  \end{subfigure}\hfill
  \begin{subfigure}[b]{0.245\linewidth}\centering
    \includegraphics[width=\linewidth]{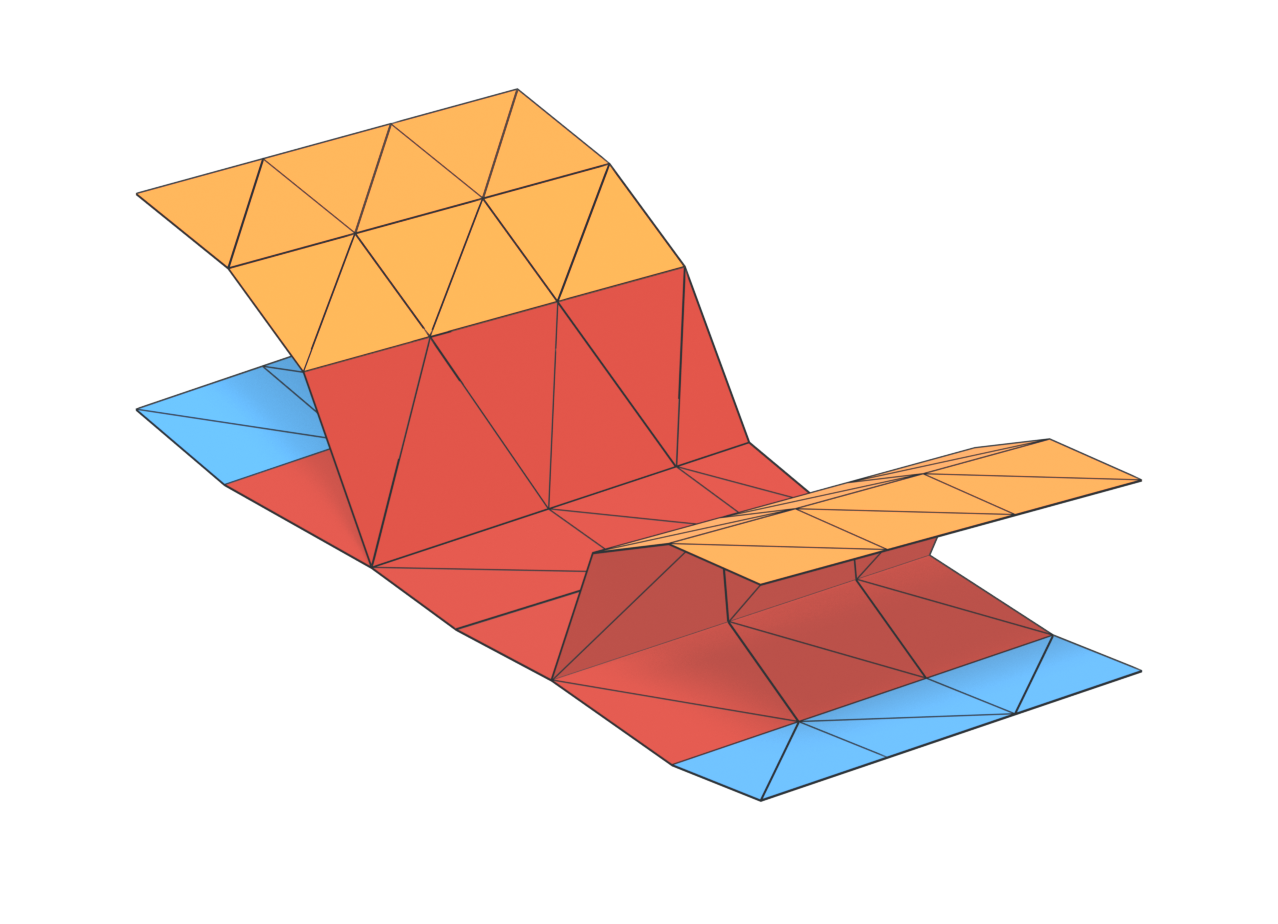}
    \caption{Uniform decoding}\label{fig:aot-overview-b}
  \end{subfigure}\hfill
  \begin{subfigure}[b]{0.245\linewidth}\centering
    \includegraphics[width=\linewidth]{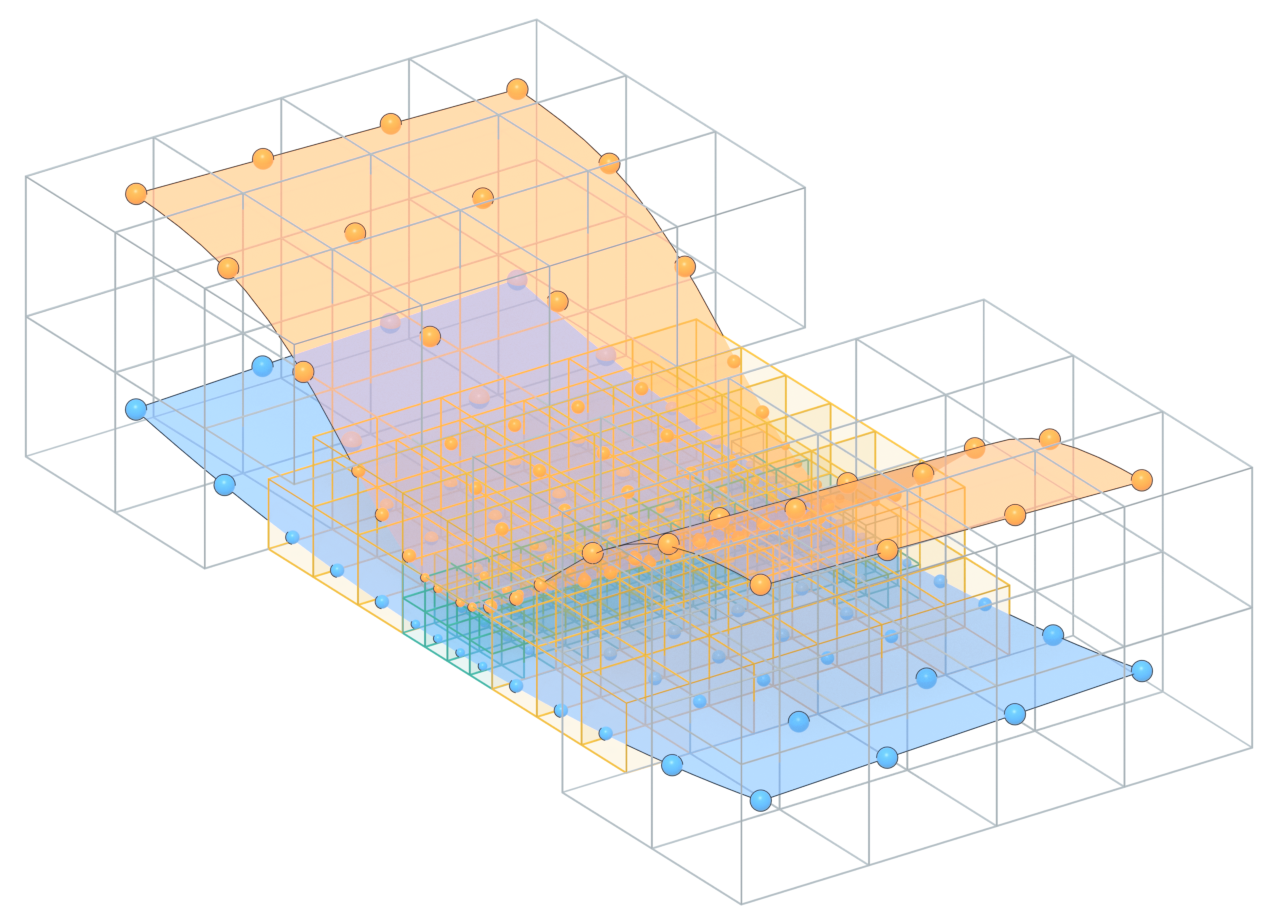}
    \caption{AOC leaves}\label{fig:aot-overview-c}
  \end{subfigure}\hfill
  \begin{subfigure}[b]{0.245\linewidth}\centering
    \includegraphics[width=\linewidth]{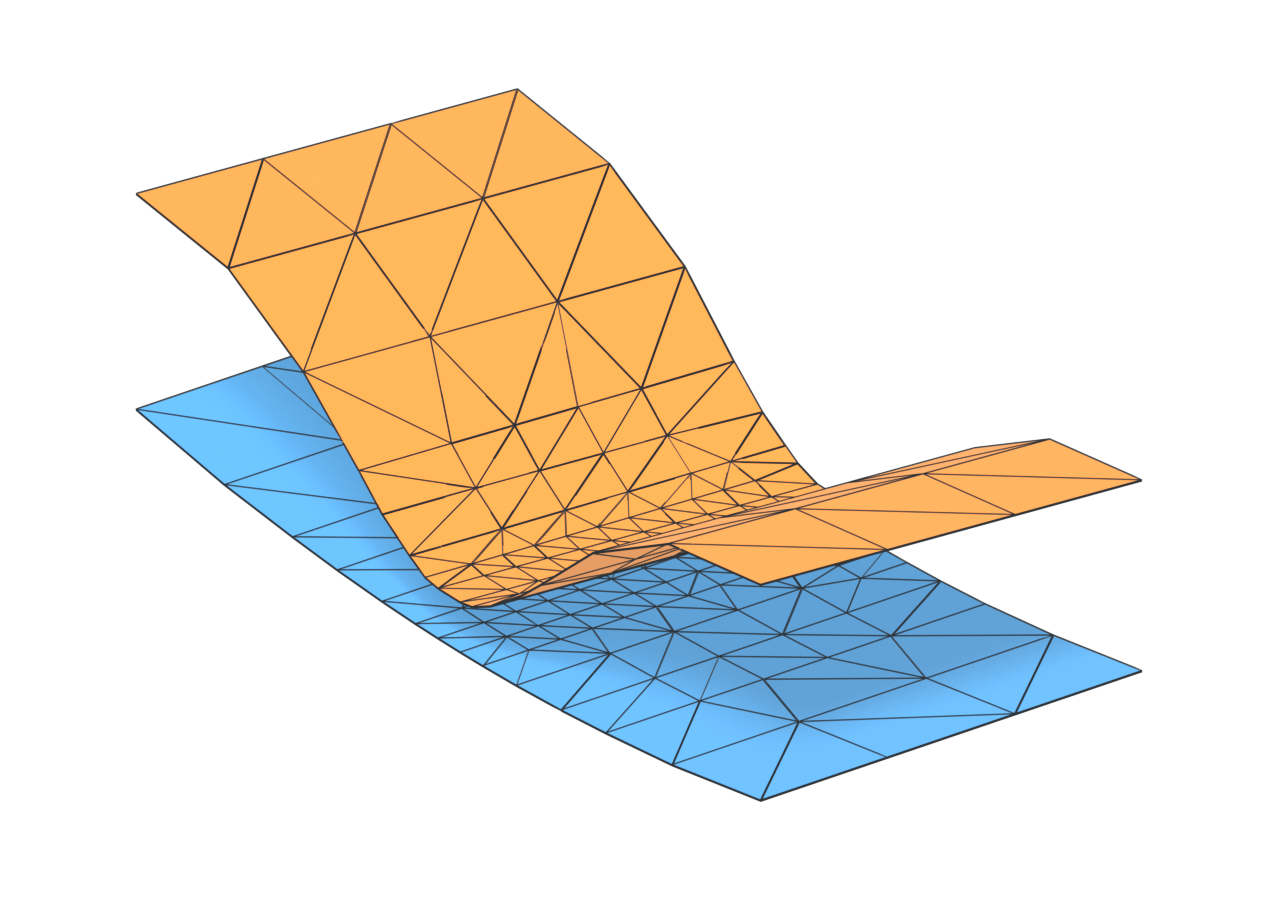}
    \caption{AOC decoding}\label{fig:aot-overview-d}
  \end{subfigure}
  \caption{\textbf{One anchor per cell cannot hold two nearby sheets.}
  Red marks the cells that both sheets cross.
  (a)~A uniform grid stores one anchor per cell; thus (b)~the decoded surface merges the sheets (red faces).
  (c)~AOC splits only the red cells, by one (yellow) or two (teal) levels, and (d)~decodes one sheet per leaf: 216 leaves against 56 and 852 uniform cells at the coarse and at the finest level.
  See \cref{sec:encoding}.}
  \label{fig:aot-overview}
\end{figure*}

The limitations of uniform voxel grids predate neural 3D models (\cref{fig:aot-overview}). Dual Contouring (DC)~\cite{ju2002dual} reported three: limited grid resolution, lost sharp edges, and flat regions tiled by many small polygons. DC recovers sharp features from Hermite data (edge intersections and normals) and reduces polygon count by QEF-driven simplification of a signed octree.
Contouring based approaches have recently gained significant traction in 3D models learning.
O-Voxel in Trellis-2~\cite{xiang2025trellis2} and Faithful Contouring (FCT)~\cite{luo2026faithful} fit a dual vertex and its edge crossings to the surface patch within each voxel.
As representations, they reach $1536^3$ and $2048^3$, respectively; their VAEs autoencode $1024^3$ grids.
Trellis-2's flow model can generate at $1024^3$ and, by reapplying its generator, even at~$1536^3$.

Even when scaling to higher resolutions, the limitations of a uniform grid can only be partially mitigated.
FCT at $2048^3$ stores \ScalMeanTokFct{} million tokens per Toys4K object on average.
However, there can still be many voxels in which two patches are represented by one vertex (\cref{fig:aot-overview}a--b).
Learned octree models, in turn, store no connectivity in their leaves: they decode a planar patch per leaf or an implicit field, and thus meshing requires patch repair or iso-surface extraction (watertight input)~\cite{wang2018adaptiveocnn,wang2022dualoctree,xiong2025octfusion,deng2025oat}.

In this paper, we develop a novel contouring method for an adaptive octree representation. This improves on the approaches in DC, O-Voxel, and FCT.
A mesh (approximation) is represented by an octree and a set of leaf tokens that encode the geometry of its leaves.
As in O-Voxel and FCT, each leaf token holds a vertex fitted by quadric error to the surface patch inside the leaf, plus connectivity data.
A cell is refined when it contains multiple surface patches or the fit error exceeds a fixed threshold.
On a uniform grid, three edge-crossing flags per voxel can suffice (O-Voxel); in a multi-resolution representation, however, leaf tokens need to store the signed crossings of all twelve edges, from which the decoder can rebuild oriented mesh faces.

\paragraph{Contributions.}
Our contributions in this paper are threefold.
(1) We introduce AOC with its learning-free encoder and closed-form decoder (\cref{sec:encoding,sec:decoding}).
(2) We propose the AOC-VAE, which autoencodes AOC representations with fine-resolution leaves at $2048^3$ by reusing the pretrained Trellis-2 trunk (\cref{sec:vae-method}). To our knowledge, this is the first octree VAE decoding by contouring at this resolution; flow-based generation is left to future work.
(3) We evaluate AOC up to $16384^3$ against O-Voxel and FCT and the AOC-VAE against Trellis-2 and SparseFlex (\cref{sec:experiments}).

\section{Related Work}
\label{sec:related-work}

\paragraph{Contouring.}
Generally, contouring methods approximate a surface with a mesh by placing one vertex in every grid cell the surface crosses and connecting vertices across crossed cell edges.
DC placed one quadric-error vertex per cell and contoured signed octrees, merging cells where one vertex suffices~\cite{ju2002dual,garland1997quadric}.
Later work made adaptive contouring feature-sensitive, crack-free, manifold, and intersection-free~\cite{schaefer2005dualmarchingcubes,ho2005cubicalmarchingsquares,schaefer2007manifold,ju2006intersectionfree} or differentiable~\cite{shen2023flexicubes}. Neural Marching Cubes and Neural Dual Contouring learned per-cell vertices and connectivity on a uniform grid~\cite{chen2021neuralmarchingcubes,chen2022neuraldual}.
O-Voxel and Faithful Contouring take the Hermite data from the mesh itself, store a closed-form dual vertex with edge flags~\cite{xiang2025trellis2} or anchors with a semi-axis code~\cite{luo2026faithful} per voxel, and connect anchors across intersected edges without a field or a manifold assumption.
Similarly, AOC keeps one anchor per octree leaf; however, each leaf token carries twelve ternary edge signs and leaf flags, thus decoding across mixed levels needs neither a scalar field nor a uniform grid.

\paragraph{Sparse-voxel shape VAEs.}
A sparse-voxel shape VAE compresses the sparse voxel tokens resulting from contouring into a coarser latent.
Convolutional and down- and up-sampling layers preserve the sparse spatial layout; however, the decoder must predict occupancy at each up-sampling step.
Trellis-2's VAE autoencoded $1024^3$ sparse tokens into a $64^3$ latent; SparseFlex and Sparc3D reached $1024^3$ with self-pruning upsamplers and iso-surface extraction~\cite{he2025sparseflex,li2025sparc3d}.
The Faithful Contouring VAE compressed FCT from $1024^3$ to $128^3$~\cite{luo2026faithful}.
LoG3D decoded uniform blocks of an unsigned distance field, the same block set it received, with Marching Cubes~\cite{lorensen1987marching} at $2048^3$~\cite{yang2025log3d}; ChunkVAE compressed a narrow-band signed distance field in chunks up to $1536^3$ and names watertight input as a limitation~\cite{zhang2026chunkvae}.
SuperVoxelGPT grouped the voxels of the Trellis-2 VAE into supervoxels through plug-in layers and kept its $1024^3$ O-Voxel output~\cite{li2026supervoxelgpt}.
Each of these models fixes the resolution, whereas our AOC-VAE learns to predict a leaf flag that decides the depth of every cell from its geometry.
It autoencodes leaves at mixed resolutions from $512^3$ to $2048^3$.

\paragraph{Vector-set latents.}
A vector-set latent describes a shape by a fixed number of latent vectors, obtained by cross-attention from points sampled on the surface.
This decouples the budget from voxel scaling at the price of an implicit decoder that must be queried to recover a mesh.
3DShape2VecSet introduced the design, which CLAY, Hunyuan3D 2.0, Dora, and TripoSG scaled up~\cite{zhang2023vecset,zhang2024clay,zhao2025hunyuan3d2,chen2025dora,li2025triposg}.
Adaptivity enters at the encoder, which samples more points on edges and corners~\cite{zhao2025hunyuan3d2,chen2025dora}, while the decoder is an implicit function followed by iso-surface extraction. Hunyuan3D 2.0 uses up to 3,072 latent vectors and Dora 1,280.
A vector set is already a latent without spatial layout; the AOC-VAE keeps the sparse voxel layout of its Trellis-2 trunk and emits the mesh directly.

\paragraph{Octrees in learned 3D models.}
An octree adds resolution only where the surface requires it.
A learned model must therefore also predict for each octree cell whether it is empty, a leaf, or to be subdivided.
O-CNN and Octree Generating Networks brought octrees to 3D convolution and generation~\cite{wang2017ocnn,tatarchenko2017ogn}, and Adaptive O-CNN stopped subdividing where one plane fits the surface well enough, with a decoder that predicts the status of every octant~\cite{wang2018adaptiveocnn}.
Later octree autoencoders split on occupancy or normal variance, predict subdivision in the decoder, and fuse per-node implicit functions before Marching Cubes, from watertight input at most $1024^3$~\cite{tang2021octfield,wang2022dualoctree,xiong2025octfusion,wei2025octgpt}, or decode a distance field over a full hierarchy~\cite{ren2024xcube}.
OAT split on quadric error to depth six, but its VAE decoder is given the tree and meshes an occupancy field by Marching Cubes~\cite{deng2025oat}.
None of these models emits a mesh directly at adaptive depth. Their splits follow occupancy or a fit error, but the leaves carry planes, latents, or implicit functions rather than connectivity, so a mesh appears only after patch repair or iso-surface extraction, mostly from watertight inputs.
Concurrent with our work, VoxLution generates indoor scenes autoregressively, refining voxel occupancy down to one finest voxel size rather than stopping at adaptive leaves~\cite{gao2026voxlution}.
AOC leaf tokens carry their connectivity as edge signs, therefore, the mesh is contoured in closed form across levels, from non-watertight input, at up to $16384^3$.
The AOC-VAE decoder predicts the tree and the signs together, thus its free-running output is already a mesh.

\section{Method}
\label{sec:method}

AOC maps a triangulated surface to fixed-width leaf tokens on a sparse adaptive octree, and maps the leaf tokens back to a mesh without an implicit field (\cref{fig:aot-overview}).
\Cref{sec:encoding} builds the leaf tokens (\cref{alg:aot-encode-full}, \crefrange{app:aot-normalization}{app:aot-serialization}), \cref{sec:decoding} decodes them (\cref{alg:aot-decode-full}, \cref{app:aot-decoding}), and \cref{sec:vae-method} compresses them.

\subsection{Encoding: Mesh to Adaptive Leaf Tokens}
\label{sec:encoding}

\paragraph{Cells.}
The mesh is centered and uniformly scaled into the cube $[-s/2,s/2]^3$, $s\in\mathbb R_{>0}$, with $s=1$ in all experiments.
A cell $c$ has a level $\ell_c\in\{\ell_0,\ldots,\ell_{\max}\}$, an integer coordinate $\bm k_c\in\{0,\ldots,2^{\ell_c}-1\}^3$, a width $h_c=s\,2^{-\ell_c}$, and the box $\Omega_c=h_c(\bm k_c+[0,1]^3)-\tfrac s2\bm 1$.
Let $\mathcal I_c$ index the triangles that intersect $\Omega_c$; triangle $i$ has a vertex $\bm p_i\in\mathbb R^3$, a unit normal $\bm\nu_i\in\mathbb R^3$ oriented by its vertex winding, and an area $w_i\in\mathbb R_{\geq0}$.

\ifdefined\aotPairBox\else\newsavebox\aotPairBox\fi
\ifdefined\aotPairBodyH\else\newlength\aotPairBodyH\fi
\ifdefined\aotPairUnit\else\newlength\aotPairUnit\fi
\setlength\aotPairUnit{1.31cm}
\providecommand\aotPairRight{}
\renewcommand\aotPairRight{%
  \begin{subfigure}[b]{0.327\linewidth}\centering
    \begin{tikzpicture}
      \node[anchor=south west,inner sep=0] (im) at (0,0) {\includegraphics[width=\linewidth]{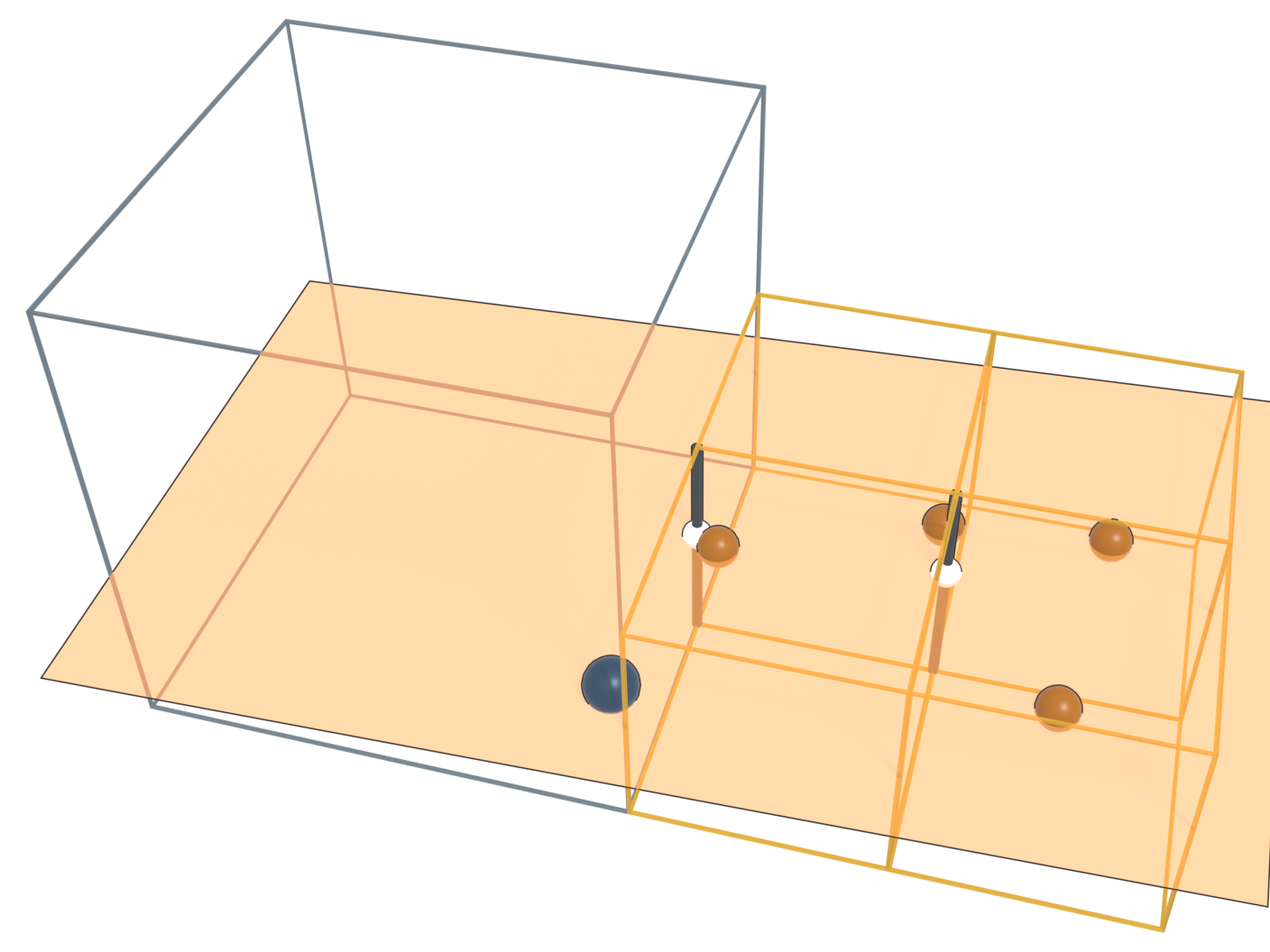}};
      \begin{scope}[x={(im.south east)},y={(im.north west)},font=\scriptsize,inner sep=0.6pt,fill=white,fill opacity=0.75,text opacity=1]
        \node[anchor=base,fill] at (0.420,0.252) {$\bm{y}_c$};
      \end{scope}
    \end{tikzpicture}
    \caption{Coarse and fine leaves}\label{fig:aot-mechanisms-a}
  \end{subfigure}\hfill
  \begin{subfigure}[b]{0.327\linewidth}\centering
    \begin{tikzpicture}
      \node[anchor=south west,inner sep=0] (im) at (0,0) {\includegraphics[width=\linewidth]{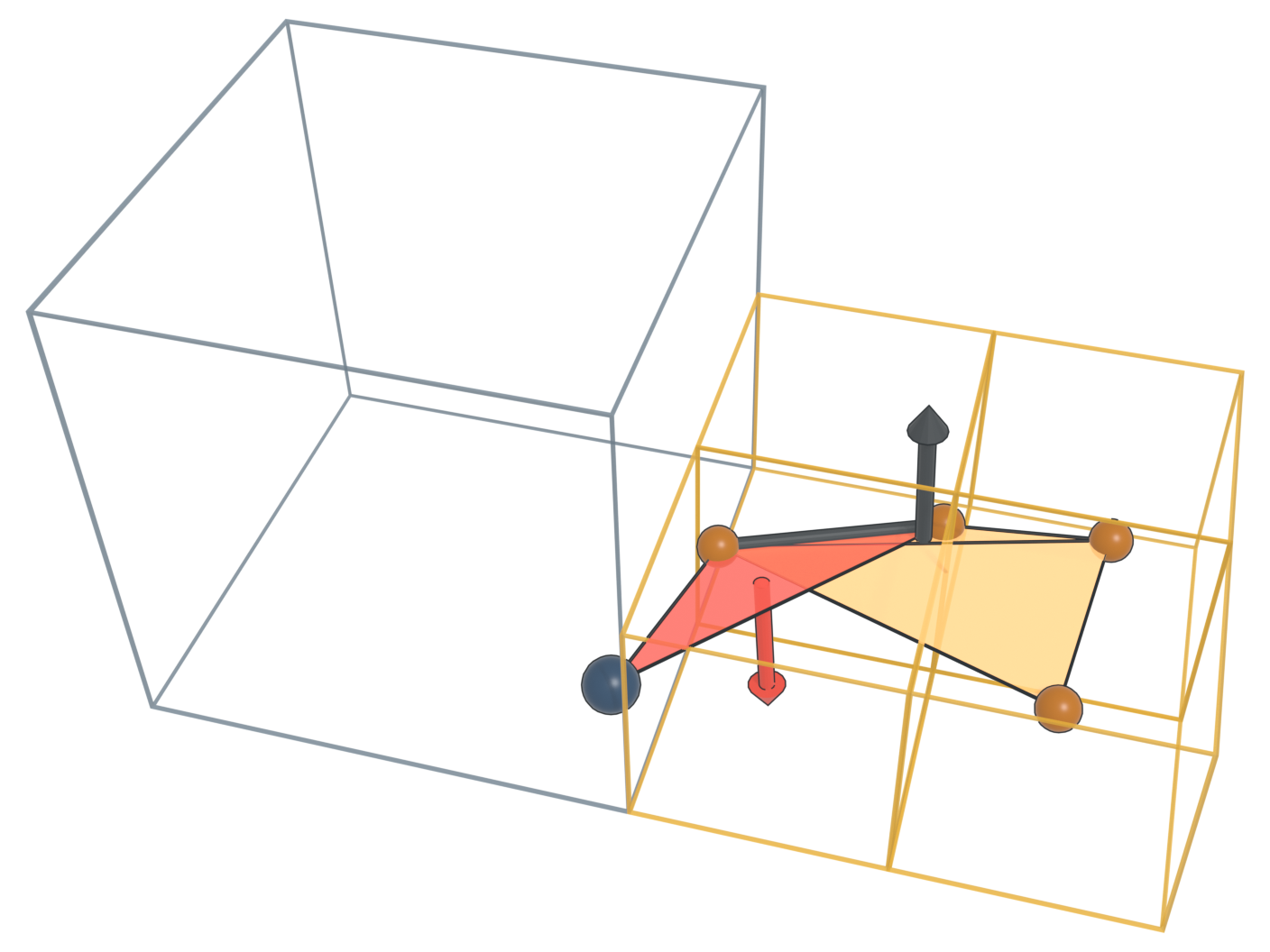}};
      \begin{scope}[x={(im.south east)},y={(im.north west)},font=\scriptsize,inner sep=0.6pt,fill=white,fill opacity=0.75,text opacity=1]
        \node[anchor=base,fill] at (0.539,0.462) {$\bm{y}_1$};
        \node[anchor=base,fill] at (0.761,0.367) {$\bm{y}_2$};
        \node[anchor=base,fill] at (0.420,0.252) {$\bm{y}_c$};
      \end{scope}
    \end{tikzpicture}
    \caption{Folded triangle}\label{fig:aot-mechanisms-b}
  \end{subfigure}\hfill
  \begin{subfigure}[b]{0.327\linewidth}\centering
    \begin{tikzpicture}
      \node[anchor=south west,inner sep=0] (im) at (0,0) {\includegraphics[width=\linewidth]{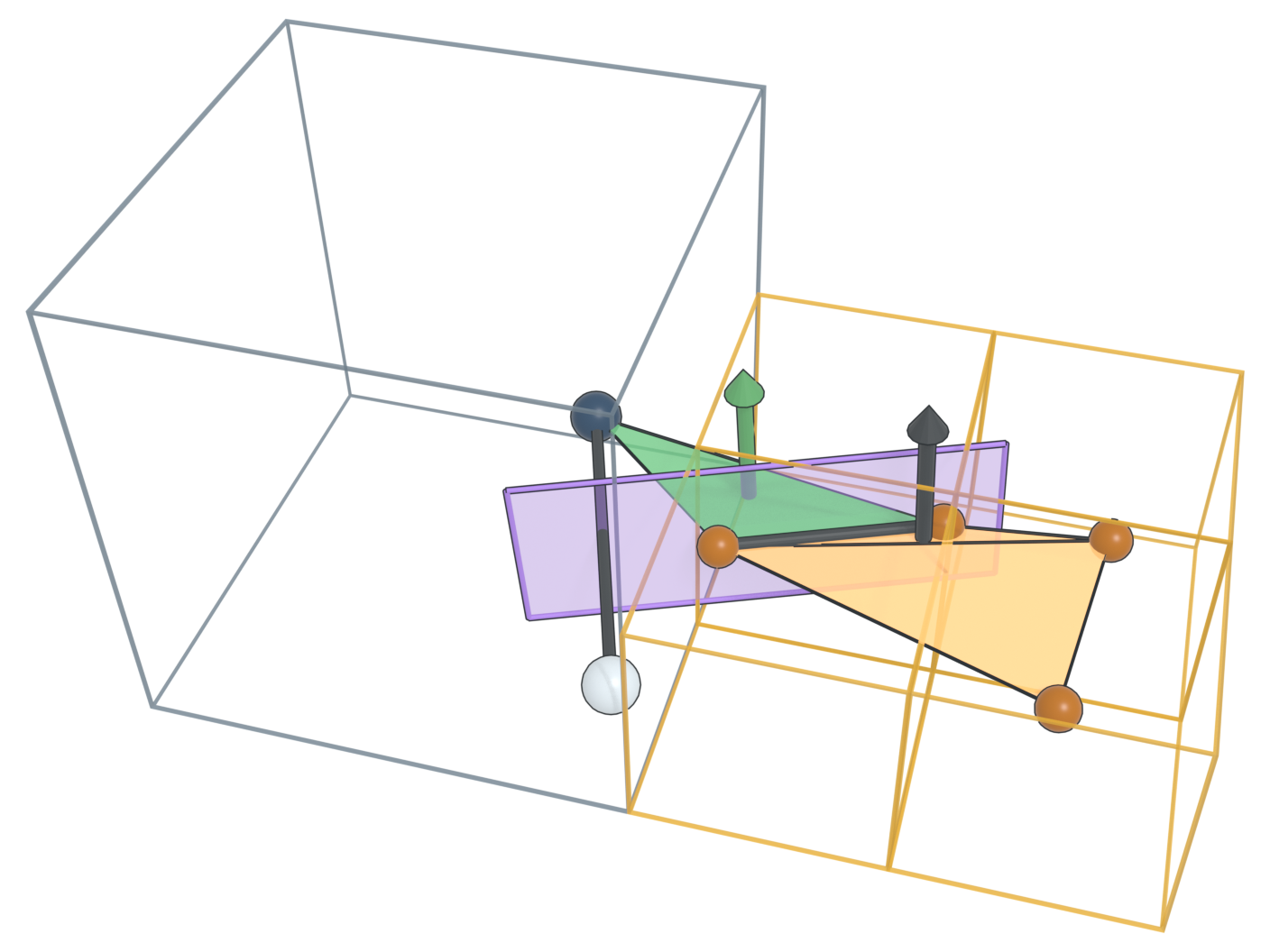}};
      \begin{scope}[x={(im.south east)},y={(im.north west)},font=\scriptsize,inner sep=0.6pt,fill=white,fill opacity=0.75,text opacity=1]
        \node[anchor=base,fill] at (0.557,0.300) {$\bm{y}_1$};
        \node[anchor=base,fill] at (0.761,0.367) {$\bm{y}_2$};
        \node[anchor=base,fill] at (0.408,0.579) {$\bm{y}_c$};
      \end{scope}
    \end{tikzpicture}
    \caption{After the piercing pass}\label{fig:aot-mechanisms-c}
  \end{subfigure}
  \par\smallskip
  \begin{subfigure}[b]{0.327\linewidth}\centering
    \includegraphics[width=\linewidth]{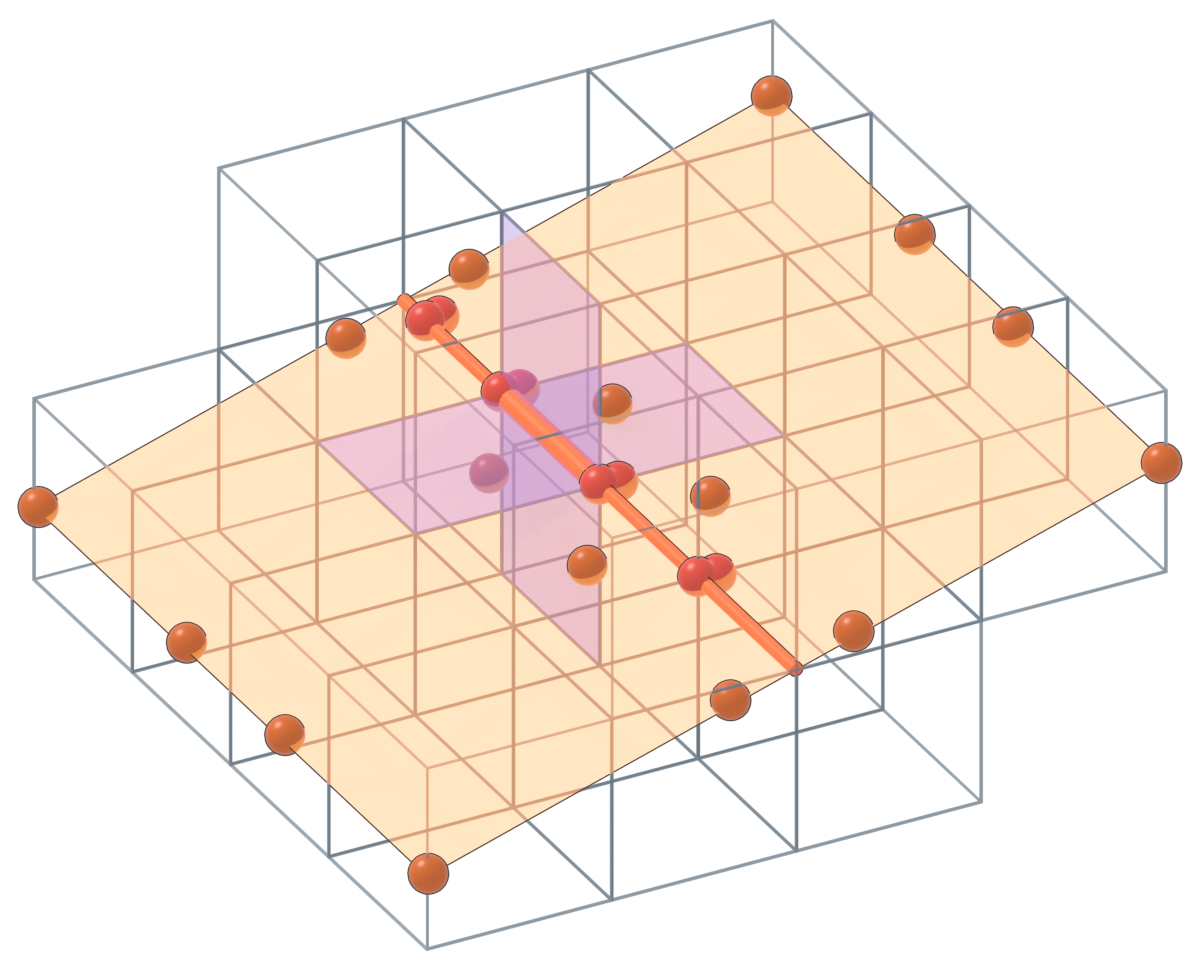}
    \caption{Surface along grid edges}\label{fig:aot-mechanisms-d}
  \end{subfigure}\hfill
  \begin{subfigure}[b]{0.327\linewidth}\centering
    \includegraphics[width=\linewidth]{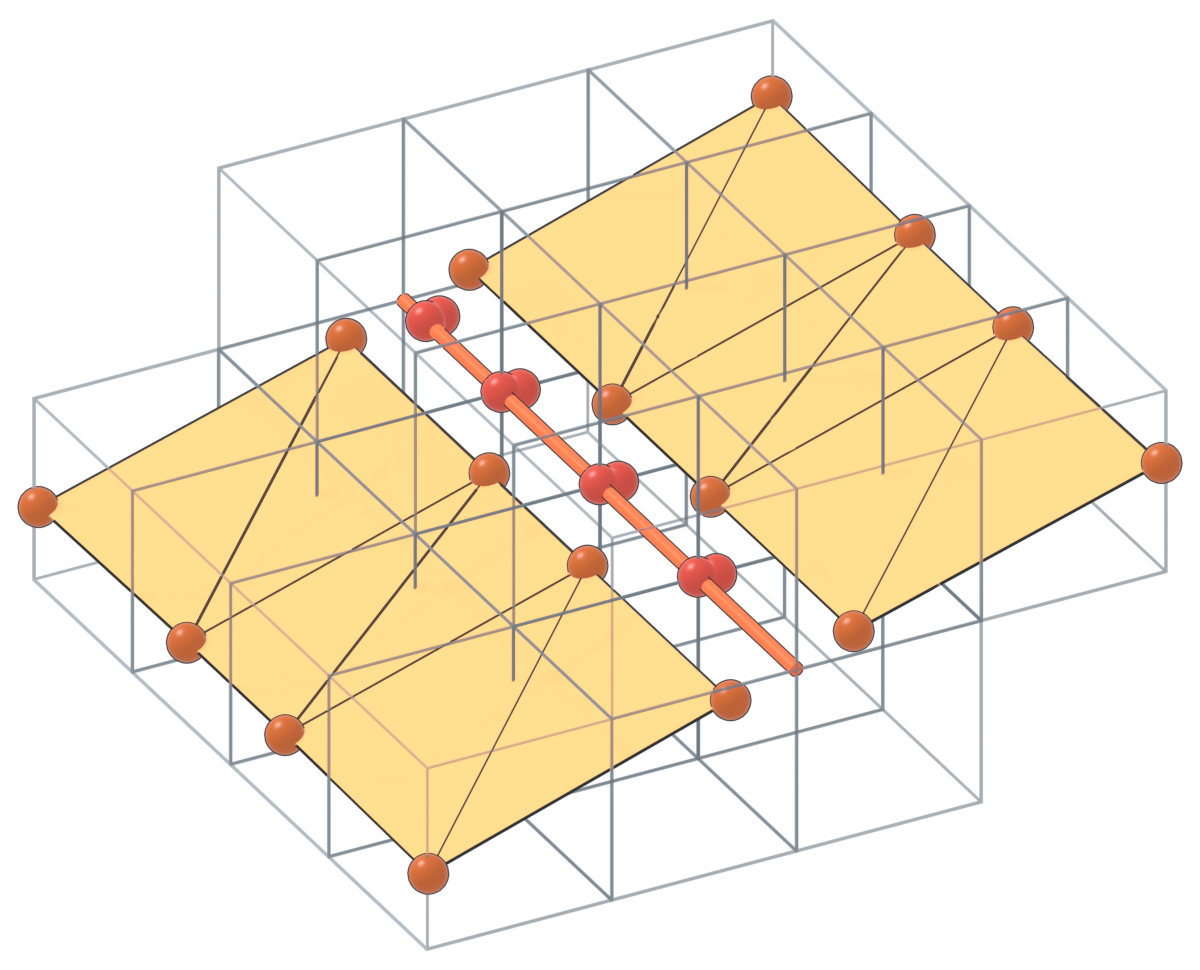}
    \caption{Without baking}\label{fig:aot-mechanisms-e}
  \end{subfigure}\hfill
  \begin{subfigure}[b]{0.327\linewidth}\centering
    \includegraphics[width=\linewidth]{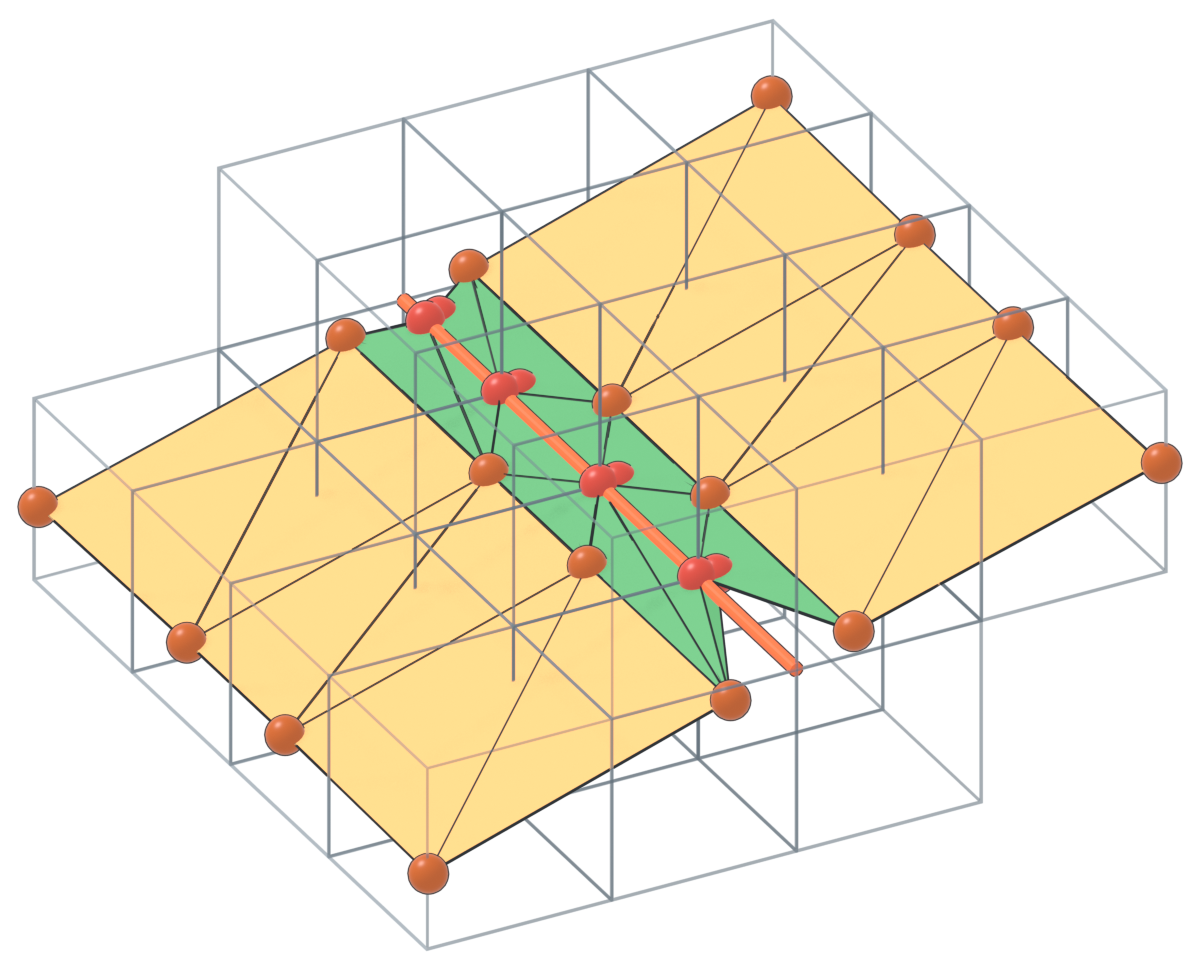}
    \caption{With baking}\label{fig:aot-mechanisms-f}
  \end{subfigure}%
}
\begin{figure*}[t]
  \centering
  \sbox\aotPairBox{\begin{minipage}[b]{0.55\textwidth}\centering\aotPairRight\end{minipage}}%
  \setlength\aotPairBodyH{\ht\aotPairBox}%
  \setcounter{subfigure}{0}%
  \begin{minipage}[t]{0.41\textwidth}
  \centering
  \begin{minipage}[b][\aotPairBodyH][s]{\linewidth}
  \centering
  \begin{subfigure}[b]{1.8\aotPairUnit}\centering
    \begin{tikzpicture}[aot diagram,x=\aotPairUnit,y=\aotPairUnit]
      \useasboundingbox (0,0) rectangle (1.8,1.8);
      \fill[aotBlue!4] (0,0) rectangle (1.8,1.8);
      \draw[aot grid] (0,0) rectangle (1.8,1.8);
      \draw[aot split] (0.9,0)--(0.9,1.8) (0,0.9)--(1.8,0.9);
      \draw[aot surface] (0,0.35)--(1.8,0.70);
      \draw[aot surface,draw=aotOrange] (0,1.02)--(1.8,1.37);
    \end{tikzpicture}
    \caption{$K_c=2$}\label{fig:aot-subdivision-a}
  \end{subfigure}\hfill
  \begin{subfigure}[b]{1.8\aotPairUnit}\centering
    \begin{tikzpicture}[aot diagram,x=\aotPairUnit,y=\aotPairUnit]
      \useasboundingbox (0,0) rectangle (1.8,1.8);
      \fill[aotBlue!4] (0,0) rectangle (1.8,1.8);
      \draw[aot grid] (0,0) rectangle (1.8,1.8);
      \draw[aot split] (0.9,0)--(0.9,1.8) (0,0.9)--(1.8,0.9);
      \begin{scope}
        \clip (0,0) rectangle (1.8,1.8);
        \draw[aotGrid,densely dotted]
          ($(0,0.20)!-1.5!(0.70,0.26)$)--($(0,0.20)!2.6!(0.70,0.26)$)
          ($(0.70,0.26)!-2!(1.15,0.55)$)--($(0.70,0.26)!3!(1.15,0.55)$)
          ($(1.15,0.55)!-2!(1.40,1.05)$)--($(1.15,0.55)!3!(1.40,1.05)$)
          ($(1.40,1.05)!-2!(1.46,1.80)$)--($(1.40,1.05)!2!(1.46,1.80)$);
      \end{scope}
      \draw[aot surface] (0,0.20)--(0.70,0.26)--(1.15,0.55)--(1.40,1.05)--(1.46,1.80);
      \draw[aotOrange,line width=0.9pt]
        (1.224,0.429)--(1.235,0.306) (1.224,0.429)--(1.148,0.548)
        (1.224,0.429)--(1.117,0.483) (1.224,0.429)--(1.350,0.419);
      \fill[aotGreen] (1.224,0.429) circle (1.7pt);
      \node[anchor=north west,text=aotGreen,inner sep=1pt] at (1.27,0.36) {$\bm{x}_c^\star$};
    \end{tikzpicture}
    \caption{$r_c>\tau$}\label{fig:aot-subdivision-b}
  \end{subfigure}
  \par\vfill
  \begin{subfigure}[b]{1.8\aotPairUnit}\centering
    \begin{tikzpicture}[aot diagram,x=\aotPairUnit,y=\aotPairUnit]
      \useasboundingbox (0,0) rectangle (1.8,1.8);
      \fill[aotBlue!4] (0,0) rectangle (1.8,1.8);
      \draw[aot grid] (0,0) rectangle (1.8,1.8);
      \draw[aot surface] (0,0.45)--(0.9,1.2)--(1.8,0.45);
      \fill[aotGreen] (0.9,1.2) circle (1.7pt);
      \node[anchor=south west,text=aotGreen,inner sep=1pt] at (0.95,1.22) {$\bm{x}_c^\star$};
    \end{tikzpicture}
    \caption{$r_c=0$}\label{fig:aot-subdivision-c}
  \end{subfigure}\hfill
  \begin{subfigure}[b]{2.7\aotPairUnit}\centering
    \begin{tikzpicture}[aot diagram,x=\aotPairUnit,y=\aotPairUnit]
      \useasboundingbox (0,0) rectangle (2.7,1.8);
      \fill[aotBlue!8] (0,0) rectangle (1.8,1.8);
      \fill[aotOrange!10] (1.8,0) rectangle (2.7,1.8);
      \draw[aot grid] (0,0) rectangle (1.8,1.8);
      \draw[aot grid] (1.8,0) rectangle (2.7,1.8) (1.8,0.9)--(2.7,0.9);
      \node at (0.9,0.9) {$\ell$};
      \node at (2.25,0.45) {$\ell+1$};
      \node at (2.25,1.35) {$\ell+1$};
    \end{tikzpicture}
    \caption{Balance}\label{fig:aot-subdivision-d}
  \end{subfigure}
  \end{minipage}
  \caption{\textbf{Refinement tests and face balance.}
  Cell sections; dashes mark the split.
  (a)~Two sheets joined only outside the cell.
  (b)~Curved patch: distances (orange) from $\bm{x}_c^\star$ to the triangle planes (dotted) give \mbox{$r_c=0.07>\tau$}.
  (c)~Crease: the planes meet at $\bm{x}_c^\star$, so $r_c=0$.
  (d)~Face neighbors differ by at most one level.}
  \label{fig:aot-subdivision}
  \end{minipage}\hfill
  \begin{minipage}[t]{0.55\textwidth}
  \centering
  \begin{minipage}[b]{\linewidth}\centering\aotPairRight\end{minipage}
  \caption{\textbf{The two encode-time corrections.}
  Boxes are leaves, spheres anchors; red: defect, green: repair.
  (a--c)~The coarse anchor $\bm{y}_c$ lies past the fine anchors $\bm{y}_1,\bm{y}_2$ and folds the transition triangle; piercing moves it behind the purple plane (\cref{app:aot-piercing}).
  (d--f)~A sheet along grid edges (orange) grazes the red-anchored leaves; baking bridges the edge where it touches all four faces (purple, \cref{app:aot-baking}).
  Anchors in (a--c) are illustrative.}
  \label{fig:aot-mechanisms}
  \end{minipage}
\end{figure*}

\paragraph{Subdivision and octree formation.}
Encoding starts from a coarse voxelization.
An exact triangle--box test finds the cells at the base level $\ell_0$ that the surface passes through (\cref{app:aot-normalization}).
Each of these cells gives the decoded mesh one vertex, its anchor (\cref{sec:decoding}).
One anchor is enough only when the surface inside the cell is a single surface patch that one vertex can represent.
Otherwise one vertex cannot show the detail, so the cell is split into eight children.
Children that the surface does not pass through are dropped, and the other children are tested again, level by level up to $\ell_{\max}$.
Two tests decide whether a cell is split (\cref{fig:aot-subdivision}).

The first test checks the topology inside the cell.
Two triangles belong to the same patch if they share a mesh edge that passes through the cell, and $K_c$ counts the disconnected patches.
With $K_c>1$, the cell holds patches that are not connected within the cell, such as nearby sheets or the layers of a fold.
One anchor would merge them, so the cell is split (\cref{fig:aot-overview}a--b, \cref{fig:aot-subdivision}a).
Unlike enhanced-cell dual contouring~\cite{zhang2004enhancedcell}, we refine rather than store several vertices.

The second test checks the shape of the surface defined by $\mathcal I_c$, which can still be too curved for one anchor.
It uses the quadric error function (QEF) of the triangle planes and its normalized residual,
\begin{align*}
 E_c(\bm x)=\sum_{i\in\mathcal I_c}w_i\big(\bm\nu_i^\top(\bm x-\bm p_i)\big)^2,
 \qquad
 r_c^2=\frac{E_c(\bm x_c^\star)}{h_c^2\sum_{i\in\mathcal I_c}w_i},
\end{align*}
where $\bm x_c^\star$ minimizes $E_c$.
Thus $r_c$ is the area-weighted root-mean-square distance from the best-fitting point $\bm x_c^\star$ to the planes, in cell widths (\cref{app:aot-refinement}).
On a flat patch, a sharp crease, or a corner, all planes meet in one point, so $r_c=0$ and the cell stays coarse (\cref{fig:aot-subdivision}c).
A curved patch has no such point, so $r_c>0$, and the cell is refined until one point fits it (\cref{fig:aot-subdivision}b).
Together, a cell is split when
\begin{align}
 \ell_c<\ell_{\max}\quad\text{and}\quad\big(K_c>1\ \text{or}\ r_c>\tau\big),
 \label{eq:split}
\end{align}
with the threshold $\tau=0.05$ unless stated otherwise (see \cref{app:tau-objaverse}).
Unlike the planar-patch split of Adaptive O-CNN~\cite{wang2018adaptiveocnn} and the quadric-error split of OAT~\cite{deng2025oat}, AOC adds the topology test and measures the residual in cell widths, so $\tau$ does not depend on the object's size.

\paragraph{Face balance.}
A pass then splits coarse leaves, coarsest first, until leaves that share a face differ by at most one level (\cref{fig:aot-subdivision}d, \cref{app:aot-refinement}).
A split creates all eight children, and children without surface remain as empty leaves. We mark these empty leaves to ensure the face balance.
The decoder needs this balance: its transition triangles bridge a face only across one level (\cref{fig:aot-transitions}c).

\paragraph{Leaf tokens.}
The leaves are the cells of the octree that are not split any further, after refinement and face balancing (\cref{fig:aot-leaf-token}, left).
Every leaf stores a leaf token of 20 values $\bm t_c=[b_c,\bm a_c,\bm n_c,\bm\phi_c,u_c]$ (\cref{fig:aot-leaf-token}).
The leaf flag $b_c$ marks the cell as a leaf and is the VAE's stop target (\cref{sec:vae-method}).
The anchor $\bm a_c\in[0,1]^3$ is the vertex of the leaf in the decoded mesh.
It is stored relative to the cell, and $\bm y_c$ denotes its position in the mesh.
Similar to O-Voxel~\cite{xiang2025trellis2}, the anchor minimizes an enhanced QEF: the plane terms of the surface patches with weak pulls toward the edge crossings and open mesh boundaries, constrained to the cell (\cref{eq:anchor}, \cref{app:aot-features}).
The normal $\bm n_c$ is the area-weighted mean normal of the surface patches.
The edge signs $\bm\phi_c$ hold one value $\phi_{ce}$ for each of the twelve cell edges $e$.
An edge gets $+1$ if the surface crosses it with the normal pointing along the edge, $-1$ if the normal points against it, and $0$ if the surface does not cross it (\cref{fig:aot-leaf-token}, \cref{app:aot-features}).
The signs come from the triangle winding alone.
Hence the encoder needs no inside/outside labels and no watertight input.
The decoder uses the signs to orient its faces (\cref{sec:decoding}).
The unresolved flag $u_c$ marks the rare leaves that still hold several surface patches at $\ell_{\max}$ or a fold after the piercing pass below.

\ifdefined\aotPairBox\else\newsavebox\aotPairBox\fi
\ifdefined\aotPairBodyH\else\newlength\aotPairBodyH\fi
\ifdefined\aotLeafBox\else\newsavebox\aotLeafBox\fi
\providecommand\aotTransRight{}
\renewcommand\aotTransRight{%
  \begin{subfigure}[b]{0.327\linewidth}\centering
    \includegraphics[width=\linewidth]{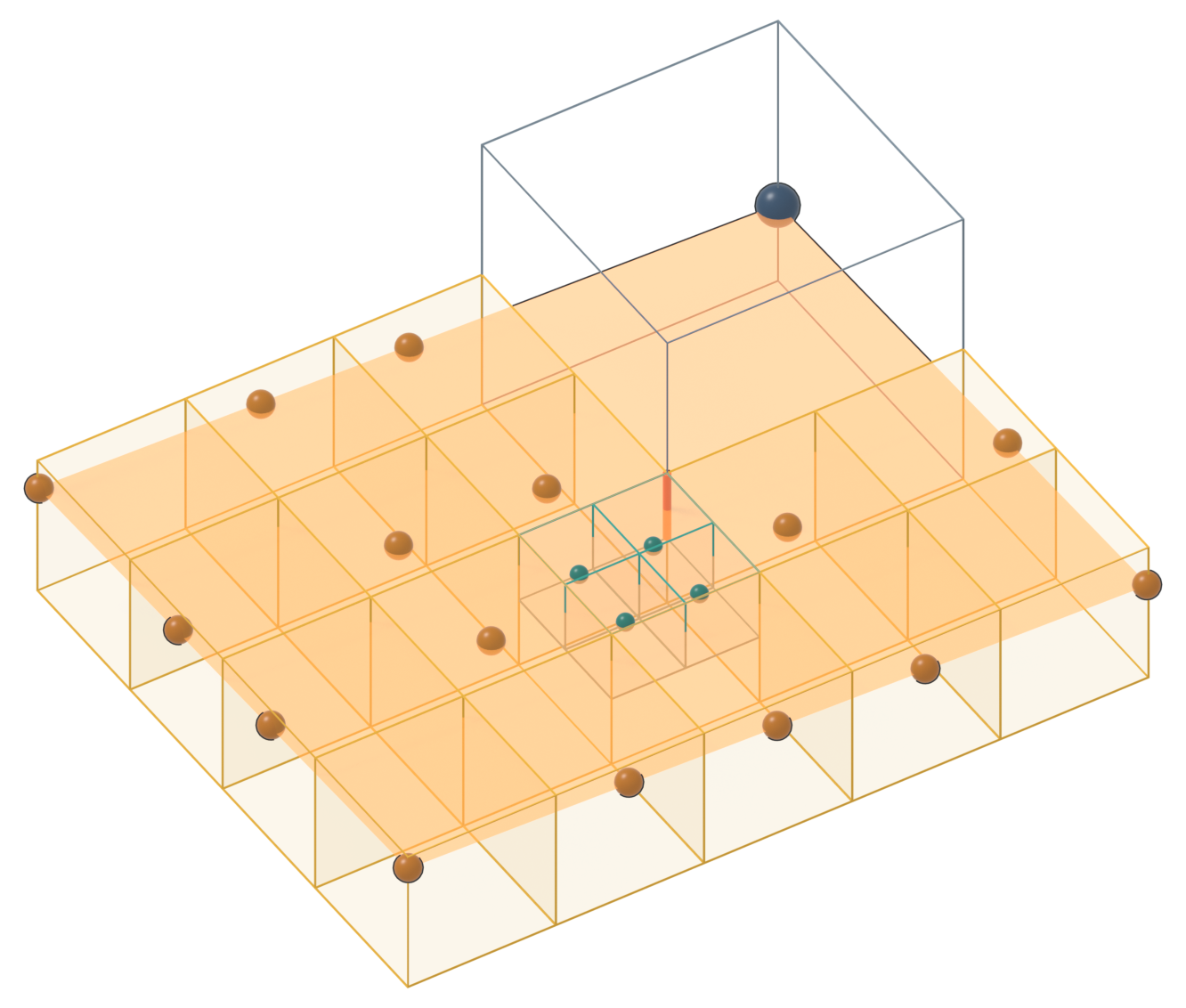}
    \caption{Leaves at three levels}\label{fig:aot-transitions-a}
  \end{subfigure}\hfill
  \begin{subfigure}[b]{0.327\linewidth}\centering
    \includegraphics[width=\linewidth]{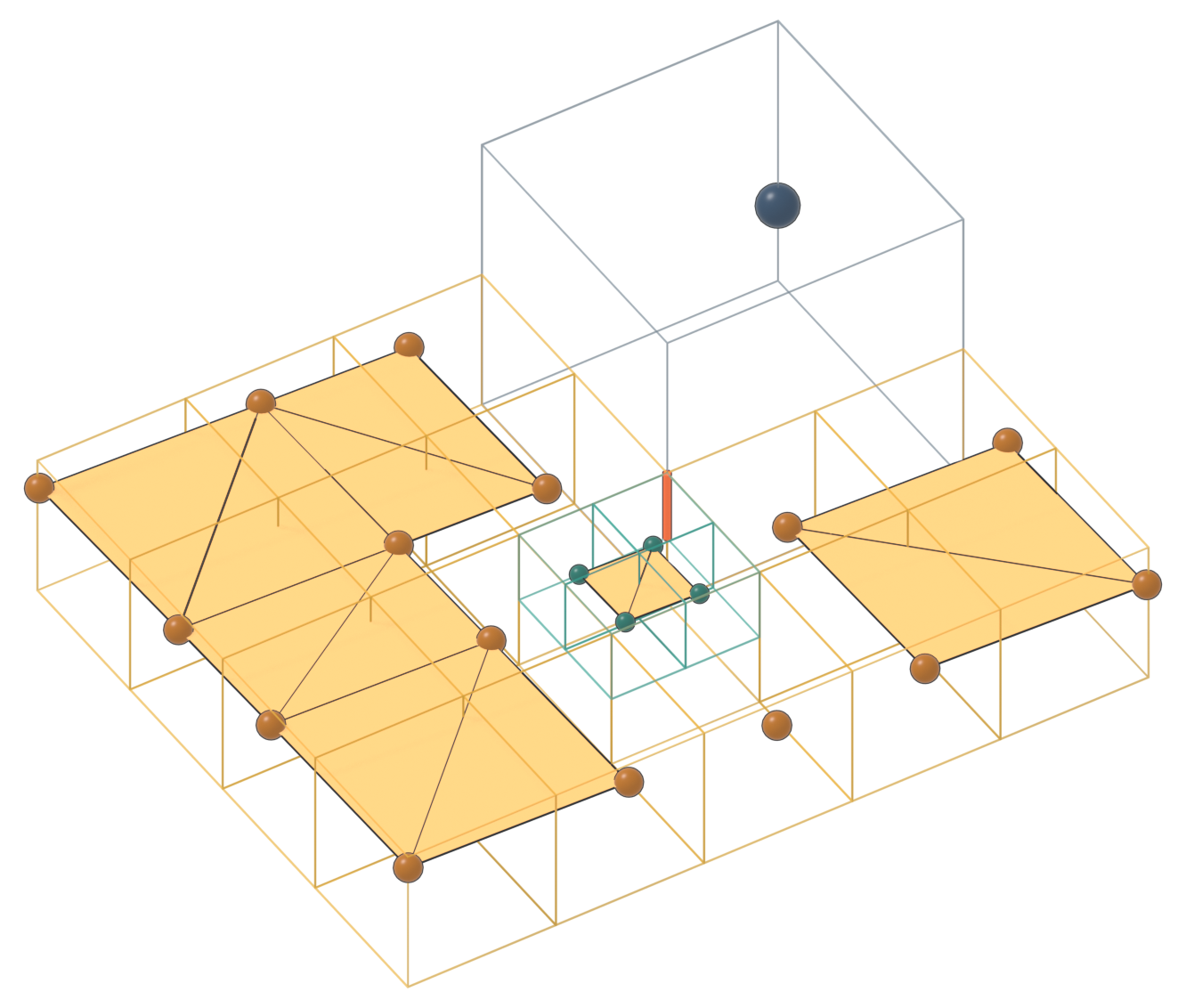}
    \caption{Same-level gathering}\label{fig:aot-transitions-b}
  \end{subfigure}\hfill
  \begin{subfigure}[b]{0.327\linewidth}\centering
    \includegraphics[width=\linewidth]{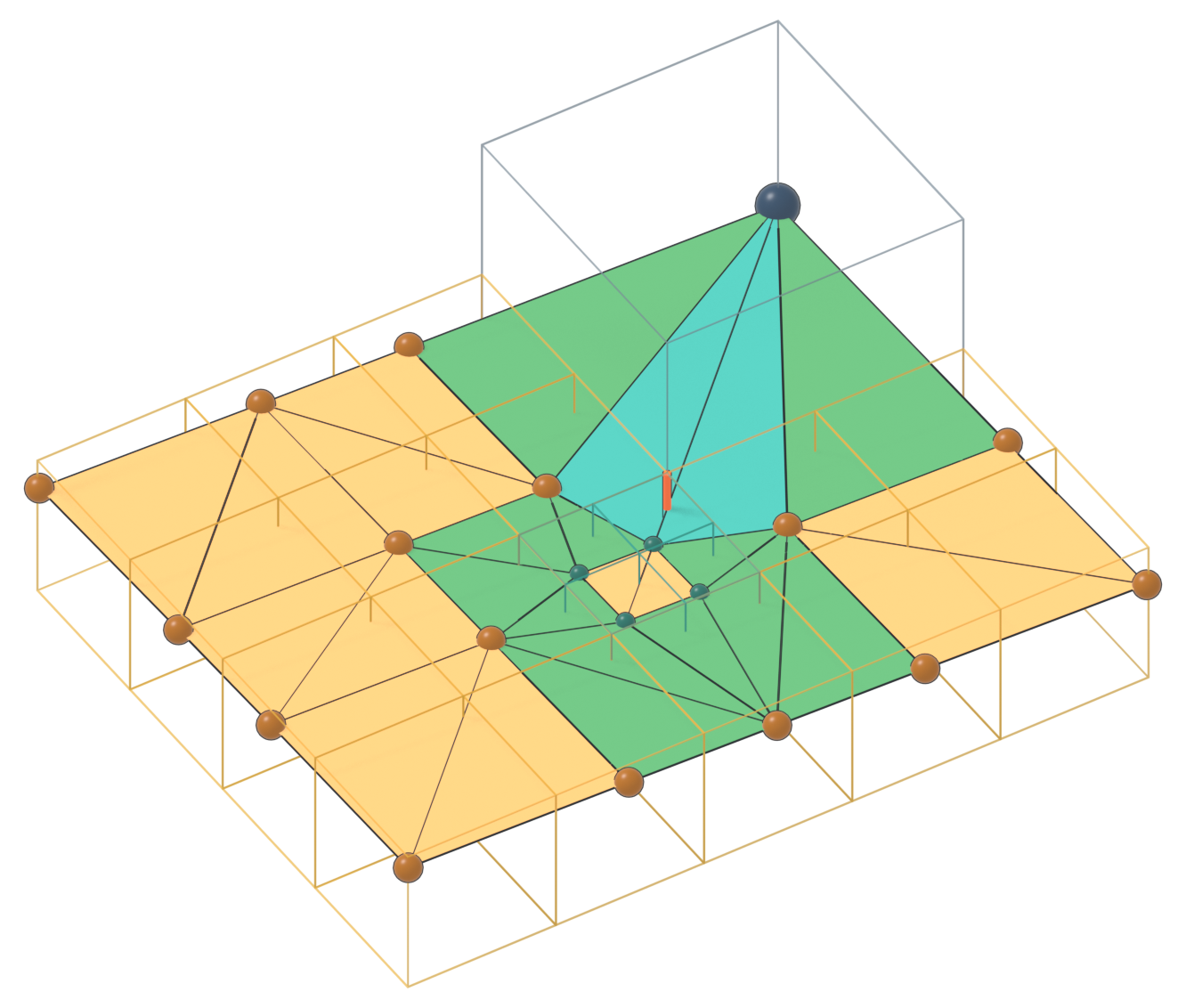}
    \caption{Walk-up gathering}\label{fig:aot-transitions-c}
  \end{subfigure}%
}
\begin{figure*}[t]
  \centering
  \sbox\aotPairBox{\begin{minipage}[b]{0.52\textwidth}\centering\aotTransRight\end{minipage}}%
  \setlength\aotPairBodyH{\ht\aotPairBox}%
  \setcounter{subfigure}{0}%
  \begin{minipage}[t]{0.46\textwidth}
  \centering
  \sbox\aotLeafBox{\resizebox{\linewidth}{!}{\input{fig/generated/aot_leaf_token_body}}}%
  \ifdim\ht\aotLeafBox>\aotPairBodyH
    \sbox\aotLeafBox{\resizebox{!}{\aotPairBodyH}{\input{fig/generated/aot_leaf_token_body}}}%
  \fi
  \begin{minipage}[b][\aotPairBodyH][c]{\linewidth}
  \centering\usebox\aotLeafBox
  \end{minipage}
  \caption{\textbf{Leaves and their tokens.}
  Left: the octree of one base cell, from $\ell_0$ to $\ell_{\max}$; dashed links skip intermediate levels.
  Internal nodes (gray) are split, and only balancing splits (orange) keep empty children; all leaves carry tokens.
  Right: the token of leaf $c$.
  The surface (blue mesh) crosses $\Omega_c$, and the dashed plane passes through $\bm a_c$ with normal $\bm n_c$.
  Crossed edges store the normal's sign along them: $+1$ (orange) or $-1$ (teal).}
  \label{fig:aot-leaf-token}
  \end{minipage}\hfill
  \begin{minipage}[t]{0.52\textwidth}
  \centering
  \begin{minipage}[b]{\linewidth}\centering\aotTransRight\end{minipage}
  \caption{\textbf{Dual faces across level transitions.}
  Legend as in \cref{fig:aot-mechanisms}; navy, gold, and teal mark coarse to fine.
  (a)~The coarse leaf meets gold leaves across faces and teal leaves only along one edge (orange).
  (b)~Gathering at the edge's level alone leaves cracks at every level change; (c)~walking up to the covering leaf closes them (green: one level step, teal: two).
  See \cref{sec:decoding}.}
  \label{fig:aot-transitions}
  \end{minipage}
\end{figure*}

\paragraph{Encode-time corrections.}
Two configurations need a correction before the leaf tokens are stored (\cref{fig:aot-mechanisms}).
At a hybrid junction, where a coarse leaf borders fine ones, the coarse anchor sometimes lies past the fine anchors, and the transition triangle between them folds over and self-intersects (\cref{fig:aot-mechanisms}a--b); the piercing pass moves the coarse anchor back to remove the fold (\cref{fig:aot-mechanisms}c, \cref{app:aot-piercing}).
A grazing leaf, whose edge the surface runs along instead of crossing, gets a zero sign on that edge; hence the decoded sheet has a hole there (\cref{fig:aot-mechanisms}d--e).
Flux baking sets that edge's sign on purpose, to close the hole (\cref{fig:aot-mechanisms}f, \cref{app:aot-baking}).
Both change only the leaf tokens.

\paragraph{Representation.}
The encoder's output is the set $\mathcal S=\{(\bm k_c,\ell_c,\bm t_c)\}_{c\in\mathcal V}$ over the leaves $\mathcal V$, marked empty leaves included for face balancing, sorted by level and coordinate (\cref{alg:aot-encode-full}, \cref{app:aot-serialization}).
Since the coordinate and level of each leaf determine the internal cells of the octree, only the leaves are stored, and each leaf is one token, as each active cell is in O-Voxel and FCT.

\subsection{Decoding: From Leaf Tokens to a Mesh}
\label{sec:decoding}

\paragraph{Cross-level dual polygons.}
Each leaf provides one vertex of the mesh, placed at its anchor's absolute position $\bm y_c$.
The decoder then builds one face for every active edge, an edge whose sign is nonzero because the surface crosses it.
Neighboring leaves share edges, so each edge is handled once.
First, the decoder gathers the four cells that share the edge at the edge's level.
Where all four are leaves, their anchors form a quad.
Where the level changes, some of these cells do not exist, and gathering at the edge's level alone would leave cracks (\cref{fig:aot-transitions}b).
For each missing cell, the decoder walks up the octree to the larger leaf that covers it and takes that leaf's anchor instead (\cref{fig:aot-transitions}c, \cref{app:aot-decoding}).
When two cells lead to the same larger leaf, three distinct anchors remain and form a transition triangle; with fewer than three, no face is made.
Finally, the edge's sign orients the face, so that its normal points the way the surface crosses the edge.
Since all faces at a leaf share its vertex, coarse and fine leaves join without stitching or special transition cells.

\paragraph{Triangulation.}
Each quad is split into two triangles along the diagonal that does not fold, and degenerate triangles are dropped (\cref{app:aot-decoding}).
The result is an indexed mesh with one vertex per leaf, differentiable in the anchors, which the VAE uses (\cref{sec:vae-method}).

\paragraph{Algorithms in brief.}
Encoding (\cref{alg:aot-encode-full}, \crefrange{app:aot-normalization}{app:aot-serialization}) normalizes the mesh into the cube, seeds the base cells that the surface intersects, and refines each cell by~\cref{eq:split} until one anchor fits it or it reaches $\ell_{\max}$, then balances the faces.
For every leaf it clips the triangles to the cell and fits the anchor, the normal, and the twelve edge signs; the piercing pass and flux baking then correct the hybrid junctions and the grazing leaves, and the leaf tokens are written sorted by level and coordinate.
Decoding (\cref{alg:aot-decode-full}, \cref{app:aot-decoding}) collects the active edges of the leaves, gathers the leaves around each edge by level and walk-up, orients the resulting polygon by its sign, and triangulates it along the diagonal that does not fold.
Both run without a field and without any learned component, and the decoder runs in closed form: the encoder needs no watertight input, and the decoder needs only the leaf addresses and tokens.

\subsection{Adaptive Octree VAE}
\label{sec:vae-method}

\begin{figure*}[t]
  \centering
  \begin{tikzpicture}
    \node[anchor=south west,inner sep=0,outer sep=0] (im) at (0,0) {\includegraphics[width=\textwidth]{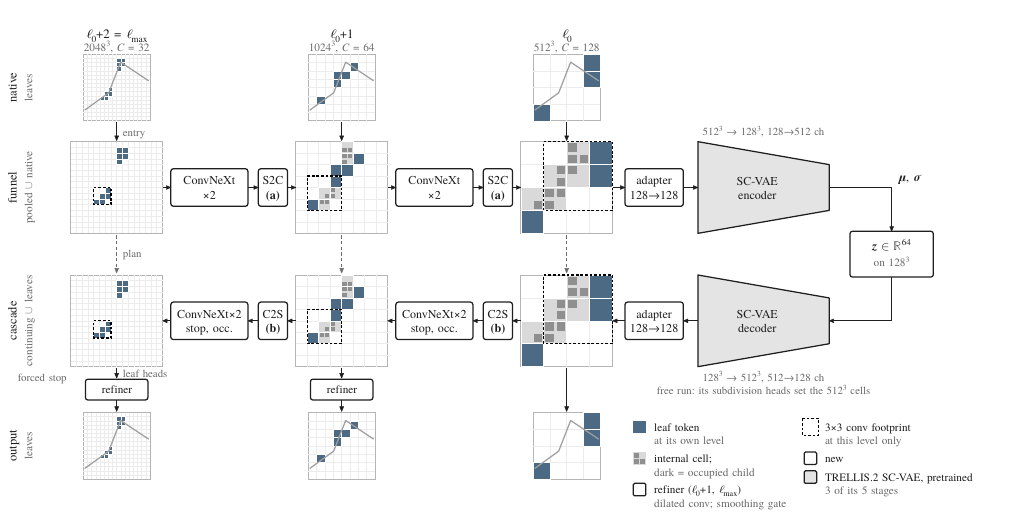}};
    \begin{scope}[x={(im.south east)},y={(im.north west)}]
      \fill[white] (0.6312,0) rectangle (0.7775,0.0274);
      \node[anchor=base west,inner sep=0,text=black!58] at (0.6326,0.0099) {\fontsize{5.4}{6}\selectfont dilated conv; smoother network};
    \end{scope}
  \end{tikzpicture}
  \caption{\textbf{The AOC-VAE.}
  The diagram illustrates the data flow of the architecture of \cref{sec:vae-method} in a 2D analogy.
  Dashed arrows mark the structure plan used in teacher forcing.
  The detailed blocks are shown in \cref{fig:aot-vae-blocks}.}
  \label{fig:aot-vae}
\end{figure*}

The AOC-VAE compresses the leaf tokens of $\mathcal S$ into a sparse latent grid and decodes them back to leaf tokens, which the decoder of \cref{sec:decoding} turns into a mesh (\cref{fig:aot-vae}).
Its trunk is the sparse-convolutional shape VAE of Trellis-2~\cite{xiang2025trellis2}, used directly: three of its five stages, from $512^3$ down to $128^3$.
They start from the released weights and are fine-tuned; the ingest funnel and the refinement cascade, which process the multi-resolution levels, are added around this trunk.

\paragraph{Architecture.}
Both the encoder and the decoder operate on a structure plan, computed from the cell coordinates alone, which specifies which cells exist at each level.
At level $\ell$ the plan lists the internal cells and the leaves, the occupied octants $\bm m_c\in\{0,1\}^8$ of each internal cell, and the leaf flag $b_c$ of \cref{sec:encoding}, which serves as the stop target.
Teacher forcing therefore reduces to a gather; no matching between predicted and true cells is needed.

The ingest funnel folds the leaves, one octave per block, into the trunk's $512^3$ input.
From the finest level down, two sparse convolutional blocks mix the features, and Trellis-2's space-to-channel (S2C) block pools the eight children of each cell into one parent.
The pooled parents are then joined with the native leaves of the next coarser level, and the process repeats.
At $\ell_0$ the union is exactly the set of occupied $512^3$ cells; hence a new linear adapter can connect the funnel to the trunk's pretrained stages (\cref{app:vae-arch}).

The trunk compresses the input through its stages, with 128, 256, and 512 channels.
A new linear layer then outputs a Gaussian latent's mean and standard deviation for every occupied cell $v$ of the $128^3$ grid.

The refinement cascade mirrors the funnel: level by level it predicts which cells stop and which split, and it predicts a leaf token for every leaf.
The decoder trunk first returns to $512^3$ and keeps Trellis-2's subdivision heads, so in free run the trunk itself chooses the $512^3$ cells.
A stop head then emits a logit $\hat b_c\in\mathbb R$ for every cell, and an occupancy head emits $\hat{\bm m}_c\in\mathbb R^8$ for the cells that split.
Linear leaf heads, one set per level, predict for every leaf its anchor $\hat{\bm a}_c$, its normal $\hat{\bm n}_c$, and its twelve edge signs $\hat{\bm\phi}_c$.
The cells that split pass their features to their children through Trellis-2's channel-to-space (C2S) block, so a child starts as its octant slice of the parent (\cref{app:vae-arch}).
On the two finest levels, a refiner per level, a dilated sparse convolutional network, corrects the anchors and signs after the heads (\cref{fig:aot-vae}).
The refiners were trained after the base model on its own free-running structure, so that misplaced leaves receive zero signs (\cref{app:vae-training}).
Like the refiners, a smoother network, trained on their output, then makes the anchors of the two finest levels coherent (\cref{app:vae-arch}).
\paragraph{Training.}
The objective combines Trellis-2's render, subdivision, and KL losses~\cite{kingma2014vae} and their weights with per-level classification and regression terms on the AOC tokens (objective, weights, and schedule in \cref{app:vae-training}).
The model was trained on 100,160 Objaverse-XL objects with at most 4.4M leaf tokens and internal cells each, 8 objects per step, for 65k steps, and once more with the same schedule after the latent was narrowed to 64 channels (\cref{app:vae-training}).
The first pass took 58 hours of wall-clock time on 8 A100-80GB~GPUs.

\section{Experiments}
\label{sec:experiments}

\newcommand{\AOTScalingToysRows}{%
  AOC 512/2048 & 0.90 & 1.76 & 0.253 & 1.050 & 3.658 & 0.63 & 6.6 \\%
  AOC 512/4096 & 1.27 & 2.38 & 0.206 & 0.857 & 2.501 & 0.49 & 4.7 \\%
  AOC 512/8192 & 2.12 & 3.78 & 0.191 & 0.785 & 2.123 & 0.41 & 4.0 \\%
  AOC 512/16384 & 3.95 & 6.78 & 0.197 & 0.774 & 2.055 & 0.38 & 3.8 \\%
  \midrule%
  AOC 1024/4096 & 3.05 & 6.03 & 0.076 & 0.319 & 1.156 & 0.34 & 2.8 \\%
  AOC 1024/8192 & 3.88 & 7.44 & \textbf{0.062} & 0.262 & \textbf{0.779} & \textbf{0.27} & \textbf{2.1} \\%
  \midrule%
  O-Voxel 1024$^\dagger$ & 2.56 & 5.13 & 0.339 & 1.754 & 6.275 & 0.64 & 110.8 \\%
  O-Voxel 1536 & 5.77 & 11.56 & 0.145 & 0.650 & 2.856 & 0.41 & 96.3 \\%
  FCT 1024$^\dagger$ & 2.56 & 5.13 & 0.376 & 1.284 & 13.456 & 0.57 & 56.1 \\%
  FCT 2048 & 10.27 & 20.57 & 0.182 & \textbf{0.221} & 9.171 & 0.28 & 30.9 \\%
}

\begin{figure*}[t]
  \centering
  \begin{minipage}[t]{0.555\textwidth}
    \vspace{0pt}
    \captionof{table}{\textbf{Quantitative comparison of the representations across resolutions} on Toys4K.
    Tris.: triangles of the output mesh; CD, HD95, HD99: Chamfer and 95th/99th-percentile Hausdorff distances between the output and the reference mesh, in units of the longest bounding-box side.
    SI: self-intersecting share of the output area; bold: best per column; $^\dagger$from an earlier run on the same meshes.
    See \cref{sec:scaling} and \cref{app:scaling-toys4k}.}
    \label{tab:scaling-toys4k}
    \centering
    \footnotesize
    \setlength{\tabcolsep}{3pt}
    \begin{tabular}{@{}lrrrrrrr@{}}
      \toprule
      Setting & Tokens & Tris. & CD $\downarrow$ & HD95 $\downarrow$ & HD99 $\downarrow$ & ND $\downarrow$ & SI $\downarrow$ \\
      & ($10^6$) & ($10^6$) & ($10^{-5}$) & ($10^{-5}$) & ($10^{-5}$) & ($^\circ$) & ($10^{-5}$) \\
      \midrule
      \AOTScalingToysRows
      \bottomrule
    \end{tabular}
  \end{minipage}\hfill
  \begin{minipage}[t]{0.415\textwidth}
    \vspace{0pt}
    \centering
    \includegraphics[width=\linewidth]{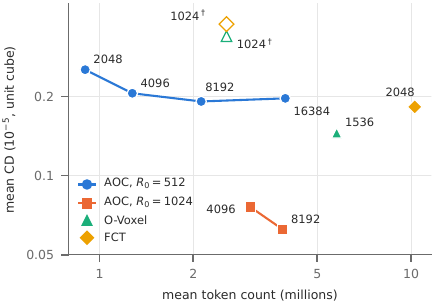}
    \captionof{figure}{\textbf{Mean token count against mean CD} for the settings of \cref{tab:scaling-toys4k}, both on logarithmic axes.
    Labels give the maximum resolution for AOC and the grid resolution for O-Voxel and FCT; lines join the AOC settings with the same base resolution.
    $^\dagger$As in \cref{tab:scaling-toys4k}.}
    \label{fig:scaling-toys4k-front}
  \end{minipage}
\end{figure*}

\newcommand{\qcTile}[2]{\includegraphics[width=0.078\textwidth]{fig/qualitative/tiles/#1/#2.jpg}}
\newcommand{\qcGroup}[1]{%
  \qcTile{#1}{reference_c1_full} & \qcTile{#1}{reference_c2_zoom} & \qcTile{#1}{reference_c3_closeup_edges} &
  \qcTile{#1}{ovoxel_1536_c3_closeup_edges} & \qcTile{#1}{fct_2048_c3_closeup_edges} & \qcTile{#1}{aot_1024-8192_c3_closeup_edges}}
\newcommand{\qcRow}[2]{\qcGroup{#1} & \qcGroup{#2} \\}
\newcommand{\qcH}[1]{{\tiny #1}}
\newcommand{\qcHead}[2]{%
  \qcH{#1} & \qcH{Zoom} & \qcH{Reference} & \qcH{O-Voxel $1536^3$} & \qcH{FCT $2048^3$} & \qcH{AOC 1024/8192} &
  \qcH{#2} & \qcH{Zoom} & \qcH{Reference} & \qcH{O-Voxel $1536^3$} & \qcH{FCT $2048^3$} & \qcH{AOC 1024/8192} \\}
\begin{figure*}[t]
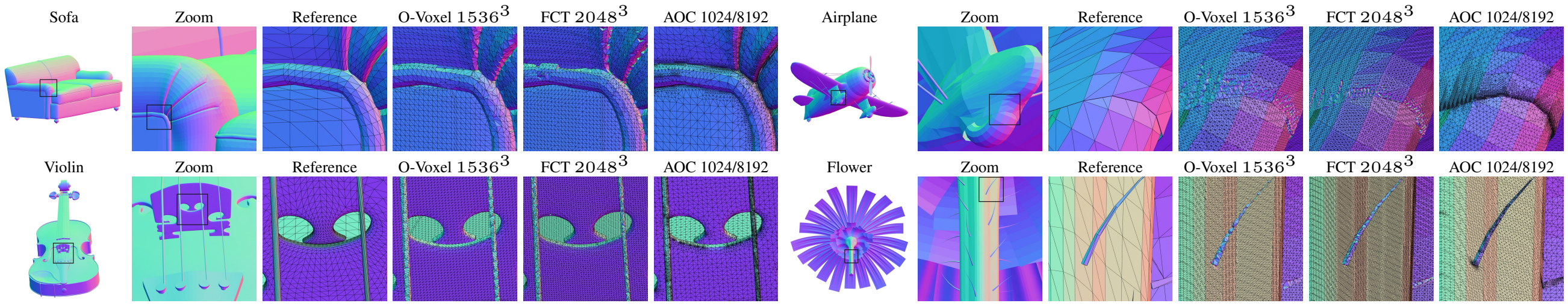

  \centering\scriptsize
  \setlength{\tabcolsep}{1pt}\renewcommand{\arraystretch}{0.6}
  \begin{tabular}{@{}cccccc@{\hspace{3pt}}cccccc@{}}
    \qcHead{Sofa}{Airplane}
    \qcRow{sofa_028}{airplane_028}
    \qcHead{Violin}{Flower}
    \qcRow{violin_007}{flower_007}
  \end{tabular}
  \caption{\textbf{AOC places detail where it is needed.}
  Per object: the reference and its zoom (boxes mark the next view), then close-ups with all triangle edges of the reference, O-Voxel $1536^3$, FCT $2048^3$, and AOC 1024/8192.
  In the zooms, the octree refines only along the fine detail, and its tiny triangles preserve what uniform O-Voxel and FCT lose even at their highest resolution.
  All settings are in \cref{app:qual-representations}.}
  \label{fig:qual-closeups}
\end{figure*}

We evaluated how accurately AOC represents meshes as its maximum resolution increases, compared to O-Voxel and FCT (\cref{sec:scaling}), and how accurately the AOC-VAE reconstructs them, compared to Trellis-2 and SparseFlex (\cref{sec:vae-evaluation}).
Each AOC setting is named by two resolutions: AOC 512/2048, for example, has the base resolution $R_0=2^{\ell_0}=512$ and the maximum resolution $R_{\max}=2^{\ell_{\max}}=2048$.

\subsection{Experimental Setup and Protocol}
\label{sec:eval-protocol}

\paragraph{Datasets.}
To evaluate the representation, we sampled \ScalN{} objects from the Toys4K~\cite{stojanov2021toys4k} evaluation set used in Trellis-2~\cite{xiang2025trellis2}, up to 5 from each of \ScalCategories{} categories.
We also studied the effect of $\tau$ on \TauObjN{} Objaverse-XL~\cite{deitke2023objaversexl} objects.
For the VAE, we sampled \VaeToysPerCategory{} Toys4K objects from each of its \VaeToysCategories{} categories, \VaeToysSampled{} in all, and \VaeDoraSampled{} entries of Dora-bench~\cite{chen2025dora} from its \VaeDoraPop{} ABO~\cite{collins2022abo}, GSO~\cite{downs2022gso}, and Meta objects, stratified by source and complexity level (\VaeDoraDistinct{} distinct).
Neither benchmark is among our training sources.
The Dora-bench meshes are watertight, thus they only test closed surfaces.

\paragraph{Baselines.}
We varied the resolution of the representations: AOC ran from 512/2048 up to 512/16384 and at 1024/4096 and 1024/8192, O-Voxel~\cite{xiang2025trellis2} at $1024^3$ and $1536^3$, and FCT~\cite{luo2026faithful} at $1024^3$ and $2048^3$.
We compared the AOC-VAE, at 512/2048 with a $128^3$ latent, with the released Trellis-2 shape VAE and SparseFlex~\cite{he2025sparseflex} at $1024^3$, the latter with decoder pruning off and on ($\dagger$).
We chose these two models because other shape VAEs either trail them by a wide margin in published evaluations~\cite{xiang2025trellis2,zhang2026chunkvae}, such as Dora~\cite{chen2025dora}, Trellis~\cite{xiang2025trellis}, and Direct3D-S2~\cite{wu2025direct3ds2}, or have no released weights, such as FCT and ChunkVAE~\cite{zhang2026chunkvae}.

\paragraph{Protocol and metrics.}
Every method used the same data pre-processing pipeline with meshes centered at their bounding-box midpoint and scaled uniformly to a longest side of $0.99999$ in the unit cube $[-0.5,0.5]^3$ (\cref{app:aot-normalization}).
All outputs are decoded without repair or post-processing; the VAEs decode the latent mean in free run, predicting the octree themselves.
We sampled \ScalSamples{} points per surface, uniformly by area, for the representations and $1,000,000$ for the VAEs.
We report CD, HD95, and HD99 for accuracy and the normal deviation (ND) and self-intersecting area (SI) for surface quality (\cref{app:scaling-toys4k}). For the VAEs we also report MD, MD-F1, and the F-score at $5\times10^{-4}$, following Trellis-2 (\cref{app:vae-evaluation}).
We count one token per AOC leaf and per O-Voxel or FCT cell.
All metrics are averaged over the objects that every compared method reconstructed.
\Cref{app:experiments} describes the hardware and the objects covered by each study.
Other papers use other normalizations and distances, thus their numbers are neither directly comparable with ours nor with each other.

\newcommand{\AOTVaeMainRows}{%
  SparseFlex~\cite{he2025sparseflex} & 1024 & $256^3$ & 219.4 & 5.45 & 14.42 & 317.02 & 86.7 & 94.18 & 199.4 & 283.0 & 6.73 & 7.81 & 193.83 & 94.1 & 98.15 & 71.8 \\%
  SparseFlex$^\dagger$ & 1024 & $256^3$ & 219.4 & 5.20 & 13.89 & 771.57 & 86.6 & 95.60 & 266.3 & 283.0 & 6.56 & 8.84 & 489.85 & 93.2 & 98.55 & 112.0 \\%
  Trellis-2~\cite{xiang2025trellis2} & 1024 & $64^3$ & 9.2 & 5.34 & \underline{1.57} & \underline{2.81} & \underline{97.4} & \underline{99.68} & \underline{15.0} & 11.9 & 6.66 & \underline{1.64} & \underline{1.00} & \underline{98.0} & \textbf{100.00} & \underline{10.6} \\%
  \midrule%
  AOC-VAE (ours) & 512/2048 & $128^3$ & 39.1 & 2.03 & \textbf{1.14} & \textbf{1.04} & \textbf{98.6} & \textbf{99.95} & \textbf{9.2} & 50.9 & 1.74 & \textbf{1.06} & \textbf{0.48} & \textbf{99.3} & \underline{99.99} & \textbf{7.3} \\%
}
\newcommand{\AOTVaeToysFullRows}{%
  SparseFlex~\cite{he2025sparseflex} & 1024 & $256^3$ & 14.423 & 317.023 & 86.71 & 94.183 & 199.42 \\%
  SparseFlex$^\dagger$ & 1024 & $256^3$ & 13.894 & 771.574 & 86.62 & 95.595 & 266.35 \\%
  Trellis-2~\cite{xiang2025trellis2} & 1024 & $64^3$ & 1.565 & 2.811 & 97.40 & 99.684 & 15.02 \\%
  \midrule%
  AOC-VAE (ours) & 512/2048 & $128^3$ & \textbf{1.141} & \textbf{1.036} & \textbf{98.61} & \textbf{99.955} & \textbf{9.23} \\%
}
\newcommand{\AOTVaeDoraFullRows}{%
  SparseFlex~\cite{he2025sparseflex} & 1024 & $256^3$ & 7.812 & 193.826 & 94.11 & 98.152 & 71.84 \\%
  SparseFlex$^\dagger$ & 1024 & $256^3$ & 8.845 & 489.854 & 93.22 & 98.549 & 112.00 \\%
  Trellis-2~\cite{xiang2025trellis2} & 1024 & $64^3$ & 1.637 & 0.996 & 98.01 & \textbf{99.996} & 10.63 \\%
  \midrule%
  AOC-VAE (ours) & 512/2048 & $128^3$ & \textbf{1.064} & \textbf{0.477} & \textbf{99.33} & 99.994 & \textbf{7.28} \\%
}

\begin{table}[t]
  \caption{\textbf{VAE reconstruction on Toys4K and Dora-bench.}
  CD, HD99: Chamfer and 99th-percentile Hausdorff distances between the decoded and the reference mesh, in units of the longest bounding-box side.
  Res.: output grid; Latent: sparse latent grid; $^\dagger$decoder pruning on; bold: best.
  See \cref{sec:vae-evaluation}.}
  \label{tab:vae-recon}
  \scriptsize
  \centering
  \setlength{\tabcolsep}{2.2pt}
  \begin{tabular}{@{}lccrrrrr@{}}
    \toprule
    Method & Res. & Latent & CD $\downarrow$ & MD $\downarrow$ & MD-F1 $\uparrow$ & F $\uparrow$ & HD99 $\downarrow$ \\
    & & & ($10^{-5}$) & ($10^{-9}$) & (\%) & (\%) & ($10^{-5}$) \\
    \midrule
    \multicolumn{8}{@{}l}{\emph{Toys4K}} \\
    \AOTVaeToysFullRows
    \midrule
    \multicolumn{8}{@{}l}{\emph{Dora-bench}} \\
    \AOTVaeDoraFullRows
    \bottomrule
  \end{tabular}
\end{table}

\newcommand{\qvTile}[2]{\includegraphics[width=0.0955\textwidth]{fig/qualitative_vae/#1/#2.jpg}}
\newcommand{\qvGroup}[1]{%
  \qvTile{#1}{reference__whole} & \qvTile{#1}{reference__zoom} & \qvTile{#1}{ours_c64__zoom} &
  \qvTile{#1}{t2_1k__zoom} & \qvTile{#1}{sf_1k__zoom}}
\newcommand{\qvRow}[2]{\qvGroup{#1} & \qvGroup{#2} \\}
\newcommand{\qvH}[1]{{\tiny #1}}
\newcommand{\qvHead}[2]{%
  \qvH{#1} & \qvH{Reference} & \qvH{AOC-VAE} & \qvH{Trellis-2} & \qvH{SparseFlex} &
  \qvH{#2} & \qvH{Reference} & \qvH{AOC-VAE} & \qvH{Trellis-2} & \qvH{SparseFlex} \\}
\begin{figure*}[t]
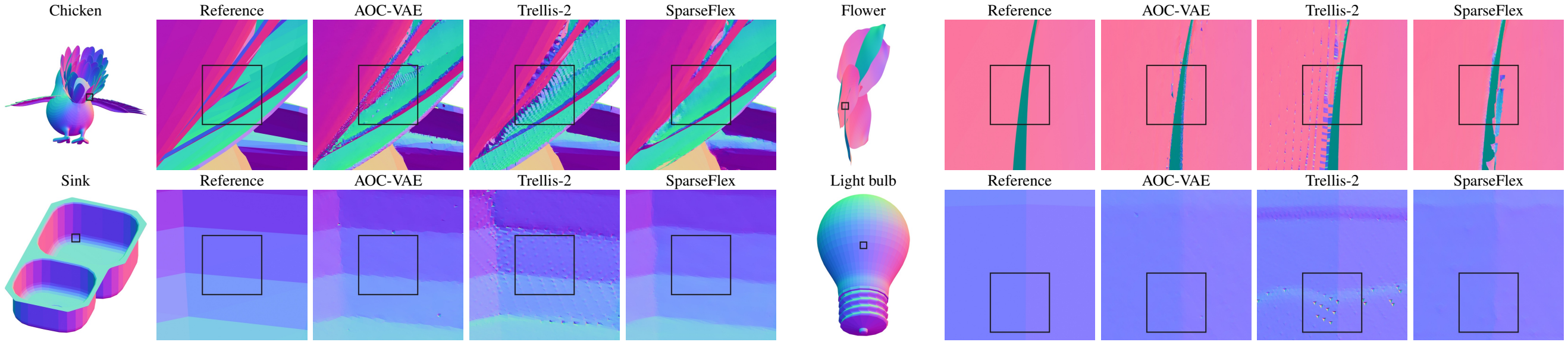

  \centering\scriptsize
  \setlength{\tabcolsep}{1pt}\renewcommand{\arraystretch}{0.6}
  \begin{tabular}{@{}ccccc@{\hspace{4pt}}ccccc@{}}
    \qvHead{Chicken}{Flower}
    \qvRow{chicken_018}{flower_011}
    \qvHead{Sink}{Light bulb}
    \qvRow{sink_020}{light_bulb_009}
  \end{tabular}
  \caption{\textbf{Qualitative VAE reconstructions.}
  The visual comparison shows AOC-VAE preserves fine details better than Trellis-2 and SparseFlex at $1024^3$. The artifacts visible in the bulb object rendering are likely due to Trellis-2 merging multiple surfaces as in \cref{fig:aot-overview}. SparseFlex appears to be smooth on bulb but it is worse on flower in terms of detail. Our approach avoids both.}
  \label{fig:qual-vae-closeups}
\end{figure*}

\subsection{Scaling and Comparison of Representations}
\label{sec:scaling}

\Cref{fig:qual-closeups} compares the best setting of each representation on four Toys4K objects, and \cref{app:qual-representations} shows every setting on them.
O-Voxel and FCT triangulate every region at one cell size and still break thin or sharp parts: pleats come out ragged, a junction grows spikes, strings bead, and hair-thin leaves fall into fragments.
AOC reduces these artifacts drastically at every resolution as we can see in \cref{fig:qual-sofa-airplane,fig:qual-violin-flower}.
It spends its depth only along the thin and sharp parts while flat and smooth regions stay at the coarser level.

The quantitative results in \cref{tab:scaling-toys4k} support this observation.
At matched resolution, AOC 512/2048 reconstructs the Toys4K objects more accurately than O-Voxel and FCT at $1024^3$ in CD, HD95, and HD99, with \ScalMRTwoKVsOvTenTok{} times their tokens and \ScalMRTwoKVsOvTenTris{} times their output faces.
It also has far fewer self-intersections, with an order of magnitude less self-intersecting area than O-Voxel and FCT.
Its normal deviation is level with O-Voxel's and close to FCT's.

AOC's real potential shows when the max resolution is increased, which no other representation affords at this cost.
From 512/2048 to 512/16384, and from 1024/4096 to 1024/8192, HD99, normal deviation, and self-intersecting area improved at every step, and AOC 1024/8192 reached \ScalMRBaseTenEightKVsOvoxelCd{} times the CD of O-Voxel 1536 and about a third of that of FCT 2048, with the lowest HD99 and normal deviation of all settings (\cref{tab:scaling-toys4k,fig:scaling-toys4k-front}).
Grid tokens grow quadratically with resolution, so an eightfold finer grid, from $2048^3$ to $16384^3$, needs $64$ times the tokens, whereas AOC needed only \ScalMRSixteenKVsTwoKTok{} times.
Hence AOC 1024/8192 is the most accurate setting and still smaller than O-Voxel 1536 and FCT 2048 in tokens and faces.
Scaling also improves the surface topology by reducing the self-intersecting area: for AOC it shrank to \ScalSiDropAot{} of its value from 512/2048 to 1024/8192, against \ScalSiDropOvoxel{} for O-Voxel from $1024^3$ to $1536^3$ and \ScalSiDropFct{} for FCT from $1024^3$ to $2048^3$.
Accuracy, surface quality, and size thus all favor AOC, and the margin widens with increase in resolution.

\paragraph{Ablation.}
\label{sec:tau-study}
We evaluated the subdivision threshold $\tau$ on \TauObjN{} Objaverse-XL objects at AOC 512/2048 to 512/8192 (\cref{app:tau-objaverse}): disabling the residual test of \cref{eq:split} raised the mean CD by \TauObjMeanCdOffPctLo\% to \TauObjMeanCdOffPctHi\% while saving at most \TauObjMeanLeavesOffPctMax\% of tokens, and tightening $\tau$ from $0.05$ to $0.00625$ lowered CD by a further \TauObjMeanCdLowPctLo\% to \TauObjMeanCdLowPctHi\% for \TauObjMeanLeavesLowPctLo\% to \TauObjMeanLeavesLowPctHi\% more tokens.
All other experiments keep the default $\tau=0.05$, so their results are conservative.

\subsection{Comparison of VAE Reconstructions}
\label{sec:vae-evaluation}

Quantitative and qualitative results of the VAE reconstruction are given in \cref{tab:vae-recon,fig:qual-vae-closeups,app:qual-vae}.
The AOC-VAE keeps the $16\times$ spatial compression of the Trellis-2 VAE but applies it to leaves of up to $2048^3$ instead of a $1024^3$ grid. Therefore our latent resolution is $128^3$.
Compared to Trellis-2, the stronger baseline, the AOC-VAE lowers CD by \VaeCdPctToys\% on Toys4K and \VaeCdPctDora\% on Dora-bench and MD by \VaeMdPctToys\% and \VaeMdPctDora\%.
It leads both baselines in every metric of \cref{tab:vae-recon} except the F-score on Dora-bench, which is saturated for Trellis-2 and the AOC-VAE alike.
It does so with far lighter output meshes: Trellis-2 needs \VaeFacesRatioTtwoLo{} to \VaeFacesRatioTtwoHi{} times as many faces (\cref{tab:vae-full}).
Where Trellis-2 deviates most from the input, its grid leaves sawtooth ridges, pits, and spikes on thin and smooth parts, whereas the AOC-VAE stays close to the input (\cref{fig:qual-vae-closeups}).
On visual inspection, the AOC-VAE seems to reconstruct inner surfaces better than Trellis-2 (\cref{fig:qual-vae-bulb}), this might explain its lead in the metrics.
Like Trellis-2 could use same VAE for their $1536^3$ resolution, we also scale AOC-VAE further to AOC 1024/4096 without any extra training (\cref{app:vae-scaling}).

\section{Conclusion}
\label{sec:conclusion}

We have presented AOC, a field-free contouring method on an adaptive octree that splits a cell only where it holds several surface patches or one anchor cannot fit its surface.
This multi-resolution approach is highly scalable because it has a better token economy in flat regions than uniform-grid representations and thus allows a more detailed representation at the same token budget.
We have also shown that AOC is learnable: the AOC-VAE reconstructs meshes at least as accurately as state-of-the-art uniform-grid VAEs, with considerably lighter meshes.

\paragraph{Limitations and future work.}
AOC-VAE reconstructions are visually faithful but still contain holes and wrongly connected triangles.
This is particularly visible in faces between leaves of different sizes, where the method is inherently more sensitive to decoding errors.
As future work, we plan to reduce these errors and to train flow-based generation on the AOC-VAE's latent features.
\label{sec:content-end}

\section*{LLM Usage Statement}
We used Claude (Anthropic), mainly through Claude Code, and ChatGPT (OpenAI) for the writing, the code, and the figures of this work.
The research questions, the method and its design choices, the design of the experiments, and the conclusions are the authors' own.
LLMs generated drafts of the text, including the related work and the captions, from the authors' notes, code, and results, and the authors revised these drafts throughout and approved every sentence.
LLMs summarized the cited papers from their full text, and the authors checked every statement about a cited paper against that paper.
LLMs generated drafts of the code, including the AOC codec, the AOC-VAE and its training pipeline, the evaluation code, and the scripts that build the tables and figures, from the authors' specifications, and the authors substantially modified, debugged, and tested it.
The method schematics were rendered by LLM-written scripts from geometry computed with the codec's rules, and the authors reviewed and corrected every figure.
The authors ran all experiments, and every reported number comes from the evaluation code, not from an LLM.
No data were generated or labeled with an LLM.
The authors take full responsibility for the content of this paper.

{
    \small
    \bibliographystyle{ieeenat_fullname}
    \bibliography{main}
}

\clearpage
\appendix
\crefalias{section}{appendix}
\crefalias{subsection}{appendix}
\section{Codec Details}
\label{app:codec}

This appendix holds the secondary rules, numerics, and constants of the codec of \cref{sec:encoding,sec:decoding}, the anchor objective of \cref{eq:anchor}, \cref{fig:aot-connectivity}, and its main known failure case.

\subsection{Notation}
\label{app:aot-notation}

\Cref{tab:aot-notation} lists the symbols of \cref{sec:encoding,sec:decoding}.

\begin{table*}[t]
  \small
  \centering
  \caption{\textbf{Notation of the codec.} Symbols of \cref{sec:encoding,sec:decoding} and this appendix.}
  \label{tab:aot-notation}
  \begin{tabular}{@{}l p{0.50\textwidth} l@{}}
    \toprule
    Symbol & Meaning & Domain \\
    \midrule
    $s$ & side of the normalization cube $[-s/2,s/2]^3$ & $\mathbb R_{>0}$ \\
    $c$ & an octree cell; $\mathcal V$ the leaves, $\mathcal V_\ell$ those at level $\ell$ & --- \\
    $\ell_c,\ \ell_0,\ \ell_{\max}$ & level of $c$; base and maximum level & $\mathbb N$ \\
    $\bm k_c$ & integer cell coordinate & $\{0,\ldots,2^{\ell_c}-1\}^3$ \\
    $h_c$ & cell width, $s\,2^{-\ell_c}$ & $\mathbb R_{>0}$ \\
    $\Omega_c,\ \Omega_c^{\varepsilon}$ & cell box $h_c(\bm k_c+[0,1]^3)-\tfrac s2\bm 1$; box shrunk by $\varepsilon h_c$ on every side & $\subset\mathbb R^3$ \\
    $\mathcal I_c$ & triangles intersecting $\Omega_c$ & index set \\
    $\bm p_i,\ \bm\nu_i,\ w_i$ & a vertex, the unit normal (by winding), and the area of triangle $i$ & $\mathbb R^3,\ \mathbb R^3,\ \mathbb R_{\geq0}$ \\
    $K_c$ & number of surface patches in $c$ & $\mathbb N$ \\
    $E_c,\ \bm x_c^\star$ & plane-fit QEF (\cref{sec:encoding}); a minimizer of $E_c$ & $\mathbb R^3\to\mathbb R_{\geq0}$;\ $\mathbb R^3$ \\
    $r_c,\ \tau$ & normalized residual; subdivision threshold~\eqref{eq:split} & $\mathbb R_{\geq0},\ \mathbb R_{>0}$ \\
    $\bm t_c$ & leaf token $[b_c,\bm a_c,\bm n_c,\bm\phi_c,u_c]$ & $\mathbb R^{20}$ \\
    $b_c$ & leaf flag; 1 for stored leaf tokens, the VAE's stop target & $\{0,1\}$ \\
    $\bm a_c,\ \varepsilon$ & cell-local anchor, inside $[\varepsilon,1-\varepsilon]^3$ for surface leaves; anchor margin & $[0,1]^3$; $\varepsilon=5\cdot10^{-3}$ \\
    $\bm y_c$ & anchor in world coordinates, $h_c(\bm k_c+\bm a_c)-\tfrac s2\bm 1$ & $\Omega_c$ \\
    $\bm n_c$ & stored normal; unit, or $\bm 0$ for leaves without surface or with cancelling triangle normals & $\|\bm n_c\|_2\in\{0,1\}$ \\
    $\bm\phi_c,\ \phi_{ce}$ & edge signs; sign of edge $e\in\{1,\ldots,12\}$ (\cref{sec:encoding}, \cref{app:aot-features}) & $\{-1,0,1\}^{12}$, $\{-1,0,1\}$ \\
    $\kappa_e,\ \mathcal X_{ce}$ & axis of edge $e$; triangles crossing the open edge & $\{1,2,3\}$; $\subseteq\mathcal I_c$ \\
    $u_c$ & unresolved flag & $\{0,1\}$ \\
    $\bm p_{ci},\ w_{ci}$ & centroid and area of triangle $i$ clipped to $\Omega_c$ & $\mathbb R^3,\ \mathbb R_{\geq0}$ \\
    $\mathcal I_c^{+}$ & triangles of the anchor and normal: $w_{ci}\geq10^{-10}$, only the largest patch if $K_c>1$ at $\ell_{\max}$ & $\subseteq\mathcal I_c$ \\
    $\mathcal Q_c$ & points where cell edges cross the triangles of $\mathcal I_c^{+}$ & $\subset\mathbb R^3$ \\
    $\mathcal B_c;\ \bm d_j,\ \bm o_j$ & open-boundary edges $j$ of $\mathcal I_c^{+}$ clipped to $\Omega_c$; unit direction, midpoint & $\mathbb R^3$ \\
    $\lambda,\ \lambda_{\mathrm b}$ & mass-point and boundary weights~\eqref{eq:anchor} & $10^{-3},\ 0.2$ \\
    $\bm H_c,\ \bm G_c$ & residual matrix $\sum_{i\in\mathcal I_c}w_i\bm\nu_i\bm\nu_i^\top$; matrix of the anchor system~\eqref{eq:anchor} & $\mathbb R^{3\times3}$ \\
    $\xi$ & position of a crossing along an edge, from its lower corner & $(0,1)$ \\
    $\pi_e$ & winding parity of edge $e$: $+1$ if the cyclic order of its cells runs counterclockwise viewed from the positive end of the axis~\eqref{eq:winding} & $\{-1,+1\}$ \\
    $\bm y_1,\ \bm y_2,\ \bm y_3$ & at a fold: the fine anchors of the shared dual edge and the apex of the other triangle & $\mathbb R^3$ \\
    $\bm\gamma$ & normal of a decoded face (triangle cross product or Newell normal of a polygon); unit where stated & $\mathbb R^3$ \\
    $\delta,\ h_{\mathrm f}$ & fold clearance $0.1\,h_{\mathrm f}$; width of the finest corner leaf at a fold & $\mathbb R_{>0}$ \\
    $\mathcal S$ & representation $\{(\bm k_c,\ell_c,\bm t_c)\}_{c\in\mathcal V}$ & --- \\
    \bottomrule
  \end{tabular}
\end{table*}

\subsection{Normalization and Base Cells}
\label{app:aot-normalization}

The mesh's bounding box is centered at the origin, and the mesh is scaled uniformly so that its longest side spans $0.99999\,s$, with $s=1$.
For the experiments, vertices were merged at precision $10^{-6}$, faces of area at most $10^{-10}$ and duplicate faces with the same winding were removed, and duplicates with opposite winding were kept.
Objaverse-XL scenes were first evaluated in Blender 4.5.1 at frame~1 with world transforms, modifiers, instances, triangulation, and reflected-winding correction applied.
Base-level cells are found in two passes.
\begin{enumerate}
 \item \emph{Exact test.} For each triangle, the cells overlapping its bounding box are tested with the exact 13-axis separating-axis triangle--box test.
 \item \emph{Tangent recovery.} Cells that the bounding-volume hierarchy reports but the exact test rejects are tested again against the box inflated by $0.05\,h_c$; this keeps cells whose wall the surface touches on both sides, and their triangles join $\mathcal I_c$.
\end{enumerate}
At levels finer than $\ell_0$, a cell's triangle list is the list of its base cell, filtered by the exact test against the cell.

\subsection{Refinement and Face Balance}
\label{app:aot-refinement}

\paragraph{Surface patches.}
Two triangles of $\mathcal I_c$ are connected when they share at least two vertex indices, i.e., a mesh edge, and the segment between the shared vertices intersects $\Omega_c$.
Surface patches are counted by label propagation.
A triangle without a local connection forms its own patch, so a contact at a single vertex (a pinch) counts as disconnected.
The test relies on vertex indices, so vertices are merged before encoding.

\paragraph{Residual.}
For a point $\bm x\in\mathbb R^3$, the quadric error function (QEF) of the triangle planes and the normalized residual are
\begin{align*}
 E_c(\bm x)=\sum_{i\in\mathcal I_c}w_i\big(\bm\nu_i^\top(\bm x-\bm p_i)\big)^2,
 \qquad
 r_c^2=\frac{E_c(\bm x_c^\star)}{h_c^2\sum_{i\in\mathcal I_c}w_i},
\end{align*}
where $\bm\nu_i^\top(\bm x-\bm p_i)$ is the signed distance from $\bm x$ to the plane of triangle $i$ and $\bm x_c^\star$ minimizes $E_c$.
The residual $r_c$ of \cref{sec:encoding} uses whole, unclipped triangle planes, weighted by full triangle area; the implementation solves it in coordinates relative to the cell center.
The minimizer $\bm x_c^\star$ is computed from the Tikhonov-regularized matrix $\bm H_c+10^{-6}\operatorname{tr}(\bm H_c)\,\bm I$, where $\bm H_c=\sum_{i\in\mathcal I_c}w_i\bm\nu_i\bm\nu_i^\top\in\mathbb R^{3\times3}$, and the unregularized $E_c$ is evaluated at that point.
Cells with fewer than two triangles have $r_c=0$.

\paragraph{Face balance.}
A leaf violates balance when the cell across one of its faces is covered by a leaf at least two levels coarser.
For each violation, the whole chain of covering cells is split; the closure is computed to a fixpoint and applied from coarse to fine.
A split creates all eight children, including empty ones.
Children created by balancing are re-tested with the topology test but not with the residual.
Edge- and vertex-adjacent leaves are not balanced, so leaves that meet only along an edge may differ by more than one level; the decoder's walk-up resolves them (\cref{app:aot-decoding}).

\subsection{Leaf Features}
\label{app:aot-features}

\paragraph{Clipping.}
Each triangle of $\mathcal I_c$ is clipped to $\Omega_c$ (Sutherland--Hodgman), giving a clipped triangle with centroid $\bm p_{ci}\in\mathbb R^3$ and area $w_{ci}\in\mathbb R_{\geq0}$.
Clipped triangles with $w_{ci}<10^{-10}$ are dropped.
Before clipping, source triangles whose edge cross product has a norm below $10^{-8}$, i.e., an area below $5\cdot10^{-9}$, are dropped as well.
The remaining triangles form $\mathcal I_c^{+}\subseteq\mathcal I_c$, which the anchor and normal use; the edge signs below use all triangles of $\mathcal I_c$.

\paragraph{Anchor.}
The anchor minimizes a bounded QEF in world coordinates over the cell shrunk by $\varepsilon h_c$, $\Omega_c^{\varepsilon}=h_c(\bm k_c+[\varepsilon,1-\varepsilon]^3)-\tfrac s2\bm 1$:
\begin{align}
 \bm y_c=\mathop{\mathrm{arg\,min}}_{\bm x\in\Omega_c^{\varepsilon}}\;&\sum_{i\in\mathcal I_c^{+}}\big(\bm\nu_i^\top(\bm x-\bm p_i)\big)^2+\lambda\sum_{\bm q\in\mathcal Q_c}\|\bm x-\bm q\|_2^2\nonumber\\
 &+\lambda_{\mathrm b}\sum_{j\in\mathcal B_c}\big\|(\bm I-\bm d_j\bm d_j^\top)(\bm x-\bm o_j)\big\|_2^2,
 \label{eq:anchor}
\end{align}
with $\lambda=10^{-3}$ and $\lambda_{\mathrm b}=0.2$.
The plane term has one row per clipped triangle and is not area-weighted.
Any point in the plane of triangle $i$ gives the same term; the implementation uses $\bm p_{ci}$.
The mass points $\mathcal Q_c$ are the intersections of the 12 cell edges with the triangles of $\mathcal I_c^{+}$; if there are none, $\mathcal Q_c$ holds the area-weighted mean of the clipped centroids $\bm p_{ci}$, with weights $w_{ci}$.
The term equals $\lambda|\mathcal Q_c|\,\|\bm x-\bar{\bm q}_c\|_2^2$ plus a constant, where $\bar{\bm q}_c$ is the mean of $\mathcal Q_c$.
The boundary edges $\mathcal B_c$ are the edges of triangles in $\mathcal I_c^{+}$ that no other mesh triangle uses, clipped to $\Omega_c$, each with unit direction $\bm d_j$ and midpoint $\bm o_j$; the term is the squared distance from $\bm x$ to the line through $\bm o_j$ along $\bm d_j$, and it vanishes on closed meshes.
\Cref{eq:anchor} places the anchor, and the residual $r_c$ only decides refinement.

\paragraph{Bounded solve.}
The objective is a strictly convex quadratic over the box $\Omega_c^{\varepsilon}$, since $\lambda>0$ and $\mathcal Q_c$ is never empty.
The system is assembled in single precision, and its minimum is found exactly in double precision by enumerating 27 candidates: the unconstrained solution, the 2D solutions on the 6 faces, the 1D solutions on the 12 edges, and the 8 corners.
The feasible candidate with the lowest energy is kept.
As in the released O-Voxel conversion code~\cite{xiang2025trellis2}, the minimum is found by this enumeration; unlike it, the box is shrunk by $\varepsilon h_c$ and the minimum is found in double rather than single precision.

\paragraph{Normal, zero-area and unresolved leaves.}
The normal is the area-weighted mean of the triangle normals, scaled to unit length,
\begin{align*}
 \bm n_c=\frac{\sum_{i\in\mathcal I_c^{+}}w_{ci}\bm\nu_i}{\big\|\sum_{i\in\mathcal I_c^{+}}w_{ci}\bm\nu_i\big\|_2}.
\end{align*}
If the norm in the denominator is below $10^{-8}$, the normal is set to $\bm 0$.
A zero-area leaf has candidate triangles but an empty $\mathcal I_c^{+}$; its triangles are re-clipped against the cell inflated by $0.05\,h_c$ on every side, the anchor is the vertex centroid of the polygon with the most vertices, clamped to $[\varepsilon,1-\varepsilon]^3$, and the normal is that triangle's normal.
If $K_c>1$ at $\ell_{\max}$, $\mathcal I_c^{+}$ keeps only the surface patch with the largest clipped area, and $u_c=1$.
Empty leaves, created by balancing, store $\bm a_c=\bm n_c=\bm 0$ and $\bm\phi_c=\bm 0$; so do the rare zero-area leaves for which the fallback finds no polygon.

\paragraph{Edge signs.}
Let $\kappa_e\in\{1,2,3\}$ be the axis of edge $e$ and $\mathcal X_{ce}\subseteq\mathcal I_c$ the triangles that cross the open edge, endpoints excluded.
The edge sign is the net crossing direction along the axis,
\begin{align*}
 \phi_{ce}=\operatorname{sgn}\Big(\sum_{i\in\mathcal X_{ce}}\operatorname{sgn}(\nu_{i,\kappa_e})\Big),
\end{align*}
where $\nu_{i,\kappa}$ is the $\kappa$-th entry of $\bm\nu_i$; edges run from their lower to their upper corner, so $\phi_{ce}=+1$ when the crossing triangles face along the edge.
A triangle $i$ crosses edge $e$ at the fraction $\xi\in(0,1)$ of the edge from its lower corner when $10^{-9}<\xi<1-10^{-9}$, the point lies inside the triangle (barycentric tolerance $10^{-9}$), and the triangle is not near-parallel to the edge, $|\nu_{i,\kappa_e}|\geq10^{-6}$.
Edges follow the Marching Cubes edge order, and $\pi_e$ is fixed per edge by the cyclic order of its four cells.
When the sum is zero but crossings exist, the crossing with the smallest $\xi$ decides.

\newcommand{\aotring}{%
  \fill[aotBlue!4] (0,0) rectangle (2,2);
  \draw[aot grid,step=1] (0,0) grid (2,2);}
\newcommand{\aotquad}{(0.45,0.42) -- (1.60,0.50) -- (1.62,1.58) -- (0.42,1.55) -- cycle}
\newcommand{\aotanchors}{%
  \foreach \p in {(0.45,0.42), (1.60,0.50), (1.62,1.58), (0.42,1.55)}
    \fill[aotGreen] \p circle (1.8pt);}
\begin{figure}[t]
  \centering
  \begin{subfigure}[b]{0.32\linewidth}\centering
    \begin{tikzpicture}[aot diagram,x=1cm,y=1cm]
      \aotring
      \fill[aotGreen!14] \aotquad;
      \draw[aot dual] \aotquad;
      \aotanchors
      \draw[aot flow] (1.30,1.00) arc[start angle=0,end angle=290,radius=0.30];
      \fill[aotOrange] (1,1) circle (2.4pt);
    \end{tikzpicture}
    \caption{$\phi_{ce}=+1$}\label{fig:aot-connectivity-a}
  \end{subfigure}\hfill
  \begin{subfigure}[b]{0.32\linewidth}\centering
    \begin{tikzpicture}[aot diagram,x=1cm,y=1cm]
      \aotring
      \fill[aotGreen!14] \aotquad;
      \draw[aot dual] \aotquad;
      \aotanchors
      \draw[aot flow] (1.30,1.00) arc[start angle=0,end angle=-290,radius=0.30];
      \fill[aotOrange] (1,1) circle (2.4pt);
    \end{tikzpicture}
    \caption{$\phi_{ce}=-1$}\label{fig:aot-connectivity-b}
  \end{subfigure}\hfill
  \begin{subfigure}[b]{0.32\linewidth}\centering
    \begin{tikzpicture}[aot diagram,x=1cm,y=1cm]
      \aotring
      \aotanchors
      \draw[aot surface] (0.05,1.62)--(1.95,0.38);
      \fill[aotOrange] (1,1) circle (2.4pt);
      \node[font=\bfseries\small,text=aotRed] at (1.42,1.28) {?};
    \end{tikzpicture}
    \caption{$\phi_{ce}=0$}\label{fig:aot-connectivity-c}
  \end{subfigure}
  \caption{\textbf{Signed dual connectivity.}
  View along a cell edge $e$ (orange) with its four incident leaves and their anchors (green).
  (a)~For $\phi_{ce}=+1$ the anchors form a quad whose winding (arrow) gives a normal along the crossing direction.
  (b)~For $\phi_{ce}=-1$ the same anchors are wound the other way by~\cref{eq:winding}.
  (c)~For $\phi_{ce}=0$ no face is emitted.
  The edge is either empty or touched by a surface that runs along it (blue), an ambiguity that flux baking resolves (\cref{fig:aot-mechanisms}).
  See \cref{sec:decoding}.}
  \label{fig:aot-connectivity}
\end{figure}
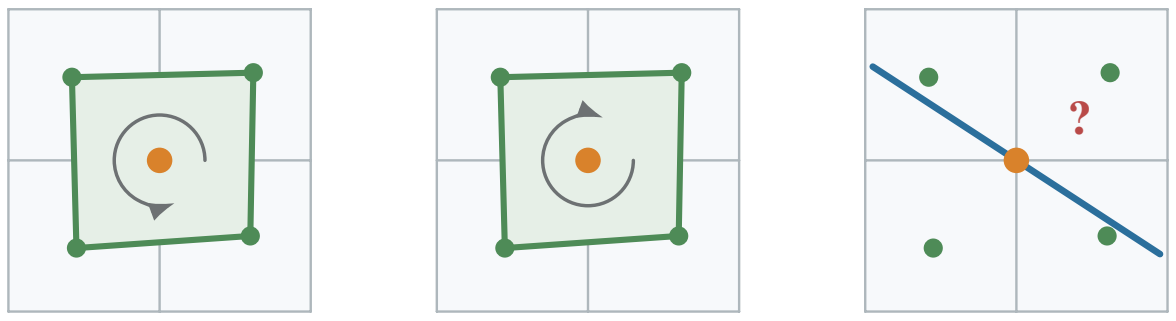

\subsection{Piercing Pass}
\label{app:aot-piercing}

\paragraph{Replay.}
The encoder builds the dual polygons of all active edges as the decoder does (\cref{app:aot-decoding}): canonical edges, cross-level lookup, deduplication.
It then triangulates them with the decoder's diagonal choice, without the fin rule of \cref{app:aot-decoding}.

\paragraph{Fold test.}
A shared dual edge $\overline{\bm y_1\bm y_2}$ between two dual triangles $A$ and $B$ with unit normals $\bm\gamma_A,\bm\gamma_B\in\mathbb R^3$ is a raw fold if $\bm\gamma_A^\top\bm\gamma_B<-10^{-9}$ (\cref{fig:aot-mechanisms}a--c).
It counts as a fold only if, in addition, $\bm\gamma_A^\top\bar{\bm n}_A<0$ or $\bm\gamma_B^\top\bar{\bm n}_B<0$, where $\bar{\bm n}_A$ is the mean stored normal of the corners of the polygon of $A$.
This crease gate keeps legitimate sharp creases across coarse--fine junctions.

\paragraph{Movers.}
In a transition triangle whose two finer corners share a level, the third, coarser corner moves; a coarse corner that is an apex of the fold is preferred.

\paragraph{Constraints.}
Let the mover be the anchor $\bm y_c$ of the coarse leaf $c$, and $\bm y_3$ the apex of the other triangle at the fold edge $\overline{\bm y_1\bm y_2}$.
The fold row requires the new anchor $\bm x\in\mathbb R^3$ to lie beyond the plane through $\bm y_1$ and $\bm y_2$ that is perpendicular to the other triangle, on the side away from $\bm y_3$ (\cref{fig:aot-mechanisms}c): $\bm g^\top\bm x\geq\bm g^\top\bm y_1+\delta$, where $\bm g\in\mathbb R^3$ is the unit vector in the plane of $(\bm y_1,\bm y_2,\bm y_3)$, perpendicular to $\overline{\bm y_1\bm y_2}$ and pointing away from $\bm y_3$, and $\delta=0.1\,h_{\mathrm f}$ with $h_{\mathrm f}$ the width of the finest leaf among the corners of the two polygons.
Each currently unfolded dual edge at the mover gives a clean row of the same form that keeps the mover on its current side, with margin $0.02\,h_{\mathrm f}$, or its current distance if that is smaller.

\paragraph{Solver.}
Each mover is moved as little as possible while satisfying its rows, where a move is measured with the quadratic form of \cref{eq:anchor} rather than by its length: the new anchor solves
\begin{align*}
 \min_{\bm x\in\Omega_c^{\varepsilon}}\ (\bm x-\bm y_c)^\top\bm G_c\,(\bm x-\bm y_c)
\end{align*}
subject to the fold and clean rows of the mover, where
\begin{align*}
 \bm G_c=\sum_{i\in\mathcal I_c^{+}}\bm\nu_i\bm\nu_i^\top+\lambda|\mathcal Q_c|\,\bm I+\lambda_{\mathrm b}\sum_{j\in\mathcal B_c}(\bm I-\bm d_j\bm d_j^\top)\in\mathbb R^{3\times3}
\end{align*}
is the matrix of \cref{eq:anchor}.
This cost is the squared Mahalanobis distance of a Gaussian centered at the anchor with covariance $\bm G_c^{-1}$; it grows quickly along the fitted normal and slowly along the surface, so the mover slides along its fitted surface instead of leaving it.
The problem is solved approximately by 60 rounds of cyclic projections onto the rows, each step scaled by an over-relaxation factor of 1.5, with a clamp to $\Omega_c^{\varepsilon}$ in every round.
For a violated row $\bm g^\top\bm x\geq\rho$, the projection is the cheapest step onto the row in this metric,
\begin{align*}
 \bm x\leftarrow\bm x+\frac{\rho-\bm g^\top\bm x}{\bm g^\top\bm G_c^{-1}\bm g}\,\bm G_c^{-1}\bm g.
\end{align*}
Movers that still violate a row are solved again from the same starting point with Euclidean projections, $\bm G_c$ replaced by $\bm I$ and an over-relaxation factor of 1.8; zero-area leaves, which have no $\bm G_c$, always use them.
The result is pulled back to the smallest step along the found direction that satisfies all rows.
All movers of a sweep are solved at once, against the anchors of the previous sweep.

\paragraph{Caps and acceptance.}
The displacement from the original anchor is split along the dominant singular direction of $\bm G_c$, i.e., the fitted normal, and the plane orthogonal to it; the normal component is capped at $0.5\,h_{\mathrm f}$ and the in-plane component at $1.0\,h_{\mathrm f}$.
A capped move is accepted only if it satisfies every clean row and clears each fold row by at least $\delta/4$.
A mover whose fold rows need a move longer than $1.5\,h_{\mathrm f}$, the sum of both caps, is not attempted, and a mover whose own leaf carries a crease, i.e., whose candidate-triangle normals have a minimum dot of less than $0.85$ with their area-weighted mean, stays fixed.
At most 3 sweeps run, fewer when no fold remains or a sweep makes no progress.
A final guard then ensures that the pass only removes folds: a move that resolved none of the folds at its leaf is undone, the moved corners of any fold that was not present before the pass are undone, and if such a fold still remains, all moves are undone.
Folds that remain set $u_c=1$ on the coarsest corners of the two polygons.

\subsection{Flux Baking}
\label{app:aot-baking}

Surfaces tangent to a grid edge arise wherever faces lie on grid planes or edges, which becomes more common as cells shrink.

\paragraph{Candidates.}
Candidates are canonical edges with a zero sign, of leaves that are either active (at least one nonzero edge sign) or contain surface (nonzero normal).
The decoder's internal-cell gate and canonical deduplication (\cref{app:aot-decoding}) apply, and edges whose key is already active are skipped, so no face is emitted twice.

\paragraph{Four-face test.}
The four cells around edge $e$ at its level form a ring, and each consecutive pair shares a square face of side $h_c$ that contains $e$.
The edge fires if source triangles intersect all four closed squares (\cref{fig:aot-mechanisms}d--f).

\paragraph{Orientation and sign.}
The leaves around a fired edge are gathered and deduplicated as in the decoder; at least three are required.
Let $\bm\gamma_e\in\mathbb R^3$ be the Newell normal of the anchor polygon in decoder order, and $\bm n_c$ the stored normal of the representative leaf.
The polygon is reversed when $\bm\gamma_e^\top\bm n_c<0$.
The baked value is $\phi_{ce}=\pi_e$ without reversal and $-\pi_e$ with it, so~\cref{eq:winding} reproduces this orientation.
Baking runs after the piercing pass, and each run logs the numbers of candidate, fired, baked, and reversed edges.

\subsection{Serialization}
\label{app:aot-serialization}

The representation is the set of leaves.
Each leaf row stores $\bm k_c$ as three int32, $\ell_c$ as int8, and $\bm t_c$ as twenty float32, i.e., 93 bytes per leaf.
Rows are sorted by level, then lexicographically by $\bm k_c$, and the normalization center and scale are stored with them.
Morton codes are recomputed at load time and are not stored.
\begin{algorithm}[!t]
  \caption{AOC encoding: from a mesh to adaptive leaf tokens.}
  \label{alg:aot-encode-full}
  \footnotesize
  \begin{algorithmic}[1]
    \Require Triangle mesh $\mathcal M$; levels $\ell_0,\ell_{\max}$; threshold $\tau$
    \Ensure Sorted sparse representation $\mathcal S$
    \State Normalize $\mathcal M$ into $[-s/2,s/2]^3$; build a BVH
    \State $\mathcal W\gets$ base cells at $\ell_0$ intersecting $\mathcal M$ \Comment{exact test + tangent recovery}
    \While{$\mathcal W\neq\emptyset$} \Comment{level by level}
      \State pop $c$; compute $K_c$ and $r_c$ (\cref{sec:encoding})
      \If{$\ell_c<\ell_{\max}$ and ($K_c>1$ or $r_c>\tau$)}
        \State mark $c$ internal; push children that intersect $\mathcal M$
      \Else
        \State mark $c$ leaf
      \EndIf
    \EndWhile
    \State Enforce face 2:1 balance; re-test new children with $K_c$ only
    \ForAll{leaves $c$ with $\mathcal I_c\neq\emptyset$} \Comment{empty leaves store $\bm 0$}
      \State $\mathcal I_c^{+}\gets$ clipped triangles, $w_{ci}\geq10^{-10}$ \Comment{$\emptyset$: zero-area anchor}
      \If{$K_c>1$ (at $\ell_{\max}$)} $\mathcal I_c^{+}\gets$ largest patch; $u_c\gets1$ \EndIf
      \State $\bm y_c\gets$ bounded QEF of \cref{eq:anchor}; $\bm n_c\gets$ normalized $\sum_{i\in\mathcal I_c^{+}}w_{ci}\bm\nu_i$
      \State $\bm\phi_c\gets$ edge signs over all of $\mathcal I_c$ (\cref{sec:encoding})
    \EndFor
    \State Piercing pass: move coarse corners of folded transition triangles; $u_c\gets1$ at remaining folds (\cref{app:aot-piercing})
    \State Flux baking: set the signs of zero-sign edges whose four faces are all touched (\cref{app:aot-baking})
    \State \Return $\mathcal S\gets$ leaf rows $(\bm k_c,\ell_c,\bm t_c)$ sorted by level, then coordinate
  \end{algorithmic}
\end{algorithm}

Internal cells are implied by the leaf addresses; the decoder rebuilds all of them, without features, and the VAE's structure plan derives them in the same way (\cref{sec:vae-method}).

\subsection{Decoding}
\label{app:aot-decoding}

\begin{algorithm}[!t]
  \caption{AOC decoding: from leaf tokens to a mesh.}
  \label{alg:aot-decode-full}
  \footnotesize
  \begin{algorithmic}[1]
    \Require Representation $\mathcal S$
    \Ensure Indexed triangle mesh $(\mathcal Y,\mathcal F)$
    \State $\mathcal Y\gets\{\bm y_c:\ c\in\mathcal V\}$; $\mathcal F\gets\emptyset$
    \State $\mathcal E\gets$ pairs $(c,e)$ with $\phi_{ce}\neq0$, keyed by (lower corner, axis, level)
    \State drop keys whose incident same-level cell is subdivided; keep the lowest-index row per key
    \ForAll{$(c,e)\in\mathcal E$}
      \State $\mathcal N\gets$ leaves around $e$ at level $\ell_c$, else at or above (walk-up)
      \State remove duplicate leaves from $\mathcal N$
      \If{$|\mathcal N|\geq3$}
        \State order $\mathcal N$ cyclically around $e$; reverse if $\phi_{ce}\pi_e<0$
        \State split quads along the non-folding diagonal (one fin: other diagonal if clean; two fins: drop); drop degenerate triangles
        \State add the triangles to $\mathcal F$
      \EndIf
    \EndFor
    \State \Return $(\mathcal Y,\mathcal F)$
  \end{algorithmic}
\end{algorithm}

\paragraph{Active edges.}
Each active edge is keyed by the Morton code of its lower corner, its axis, and its level.
The edge is discarded if any of the three same-level cells around it exists and is internal, because the finer leaves then own the edge.
Per key, the row with the lowest index is kept.

\paragraph{Lookup.}
For each of the three ring neighbors of the representative leaf, the decoder searches for, in order, a leaf at the same level, otherwise the parent leaf one level up, otherwise a general walk-up to the covering leaf; one step suffices across faces, while edge neighbors may need more (\cref{fig:aot-transitions}).
Cells outside the grid, or resolving to an internal cell, are missing.
After removing duplicate leaves, 4 give a quad, 3 a triangle, and fewer no face.

\paragraph{Winding.}
The cells around an active edge $e$ of the representative leaf $c$ are taken in a fixed cyclic order: $c$, its face neighbor, its diagonal neighbor, and its other face neighbor.
The parity $\pi_e\in\{-1,+1\}$ is $+1$ if this order runs counterclockwise when viewed from the positive end of the edge axis, and $-1$ otherwise; it depends only on the position of $e$ in the cell.
The polygon is reversed when
\begin{align}
 \phi_{ce}\,\pi_e<0,
 \label{eq:winding}
\end{align}
so that its normal points the way the surface crosses the edge: along the edge axis for $\phi_{ce}=+1$ and against it for $\phi_{ce}=-1$ (\cref{sec:decoding}, \cref{fig:aot-connectivity}).

\paragraph{Triangulation.}
Let $\bm\gamma\in\mathbb R^3$ be the cross product of two edges of a triangle; the triangle is degenerate if $\|\bm\gamma\|_2<10^{-10}$.
Each quad is split along the diagonal whose two triangles have the larger dot product of their unit normals, so a diagonal that does not fold, i.e., one with a non-negative dot product, is chosen whenever one exists.
A diagonal that gives a degenerate triangle is not used, and a quad whose two diagonals both give one is dropped.
Fins are triangles that are both thin, with the squared longest side above $50\,\|\bm\gamma\|_2$, i.e., 100 times the area, and misaligned, $|\cos\angle(\bm\gamma,\bm n_c)|<0.3$ with respect to the stored normal of the representative leaf.
A quad with one fin switches to the other diagonal if that diagonal does not fold and yields neither a fin nor a degenerate triangle, and otherwise keeps the fin; a quad with two fins is dropped.
Triangles from three corners are dropped only when degenerate.

\paragraph{Output.}
The output is an indexed mesh with one vertex per leaf row.
Vertex positions are differentiable in the anchors; discrete decisions are detached.
No vertex welding is needed.

\subsection{Implementation and Determinism}
\label{app:aot-implementation}

Encoding and decoding run as batched PyTorch GPU kernels: clipping, QEF assembly, the 27-candidate solve, the edge signs, the four-face test, and lookups.
Triangle lists are stored as flat offset arrays, spatial lookups use Morton codes, and base cells are found with a GPU bounding-volume hierarchy.
The topology test uses integer arithmetic plus a float32 slab test, and the triangle--box test returns the float64 result.
The residual uses float64, whose CPU and GPU results differ only in the order of summation; clipping and the anchor system use float32, and the 27-candidate solve uses float64 (\cref{app:aot-features}).
GPU accumulation of floats (areas, normals, QEF sums) is not deterministic by contract; two separate runs of AOC 512/2048 on the \ScalN{} Toys4K objects of \cref{sec:scaling} gave identical leaf counts and a median Chamfer-distance ratio of 1.000.
When GPU memory runs out, the piercing pass falls back to the CPU, and baking retries on the GPU with smaller blocks of edges.

\subsection{Constants}
\label{app:aot-constants}

\Cref{tab:aot-constants} collects the main constants of the codec.

\begin{table}[t]
  \footnotesize
  \centering
  \caption{\textbf{Constants of the codec.} Where each is used.}
  \label{tab:aot-constants}
  \begin{tabular}{lll}
    \toprule
    Constant & Value & Where \\
    \midrule
    fill factor of the longest axis & $0.99999$ &~\ref{app:aot-normalization} \\
    tangent-recovery inflation & $0.05\,h_c$ &~\ref{app:aot-normalization} \\
    subdivision threshold $\tau$ & $0.05$ (default) &~\eqref{eq:split} \\
    residual Tikhonov factor & $10^{-6}\operatorname{tr}(\bm H_c)$ &~\ref{app:aot-refinement} \\
    anchor margin $\varepsilon$ & $5\cdot10^{-3}$ &~\eqref{eq:anchor} \\
    mass-point weight $\lambda$ & $10^{-3}$ &~\eqref{eq:anchor} \\
    boundary weight $\lambda_{\mathrm b}$ & $0.2$ &~\eqref{eq:anchor} \\
    minimum clipped area & $10^{-10}$ &~\ref{app:aot-features} \\
    zero-area inflation & $0.05\,h_c$ &~\ref{app:aot-features} \\
    signs: segment tolerance / parallel test & $10^{-9}$ / $10^{-6}$ &~\ref{app:aot-features} \\
    piercing: fold / clean margin & $0.1\,h_{\mathrm f}$ / $0.02\,h_{\mathrm f}$ &~\ref{app:aot-piercing} \\
    piercing: cap normal / in-plane & $0.5\,h_{\mathrm f}$ / $1.0\,h_{\mathrm f}$ &~\ref{app:aot-piercing} \\
    piercing: sweeps / projection rounds & $3$ / $60$ &~\ref{app:aot-piercing} \\
    piercing: crease-protection dot & $0.85$ &~\ref{app:aot-piercing} \\
    decoder: degenerate $\|\bm\gamma\|_2$ & $10^{-10}$ &~\ref{app:aot-decoding} \\
    decoder: fin aspect / fin cosine & $100$ / $0.3$ &~\ref{app:aot-decoding} \\
    \bottomrule
  \end{tabular}
\end{table}

\subsection{Known Limitations}
\label{app:aot-limitations}

The main known failure case of the codec is an unresolved leaf ($u_c=1$) at $\ell_{\max}$ that still holds several surface patches.
Its anchor and normal use only the dominant patch, but its edge signs are computed from all triangles, so the leaf can report crossings of a patch it does not represent, and the decoder may connect it to that patch.
Since edges are shared by neighboring leaves, filtering the signs of one leaf alone does not remove these false connections.

\section{Funnel, Cascade, and Plan Arithmetic}
\label{app:vae-arch}

\begin{figure*}[t]
  \centering
  \includegraphics[width=\textwidth]{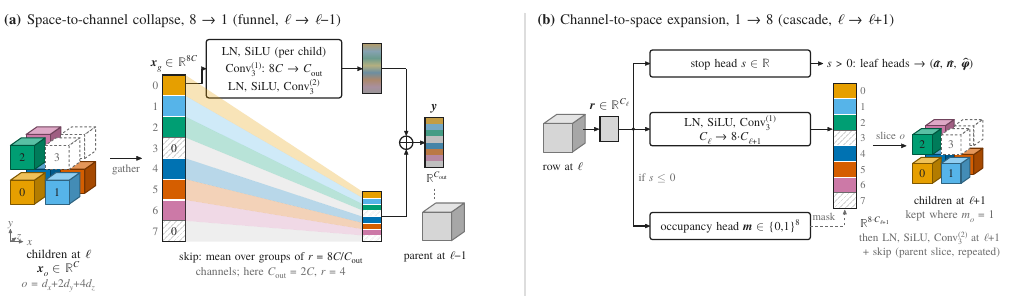}
  \caption{\textbf{Collapse and expansion blocks of the AOC-VAE.}
  (a) Space-to-channel collapse in the funnel: the eight children of a parent, in octant order $o=d_x+2d_y+4d_z$, are gathered into $8C$ channels, with absent children as zeros; a learned path (layer normalization, SiLU, two $3^3$ sparse convolutions) is added to a parameter-free skip that averages groups of $r=8C/C_{\mathrm{out}}$ channels.
  (b) Channel-to-space expansion in the cascade: a row at level $\ell$ feeds a stop head, an occupancy head, and a $3^3$ convolution to $8C_{\ell+1}$ channels; children are kept where the occupancy mask is set, take their octant slice, and pass through a second convolution at level $\ell+1$ plus the repeated parent slice as skip.
  The symbols in the panels are local to this figure: $\bm x_o$, $\bm x_g$, $\bm y$, and $\bm r$ are feature vectors, $s$ is the stop logit $\hat b_c$, and $\bm m$ is the occupancy mask.
  In free run, $s>0$ and $\bm m=\mathbf 1[\hat{\bm m}_c>0]$ decide; under teacher forcing, the plan's $b_c$ and $\bm m_c$ decide instead (\cref{app:vae-arch}).
  Hatched slots are absent children.
  See \cref{sec:vae-method}.}
  \label{fig:aot-vae-blocks}
\end{figure*}

This appendix gives the layer-level detail behind \cref{sec:vae-method}.
Unless stated otherwise (\cref{app:vae-scaling}), the AOC-VAE operates at 512/2048 (\cref{sec:experiments}), i.e., $\ell_0=9$, $\ell_0+1=10$, and $\ell_{\max}=11$.
\Cref{fig:aot-vae} shows the data flow, and \cref{fig:aot-vae-blocks} shows the collapse and expansion blocks.

\paragraph{Structure plan.}
The children of a cell are indexed by the octant code $o=d_x+2d_y+4d_z$, where $d_x,d_y,d_z\in\{0,1\}$ give the child's position along each axis.
This is the same child order as in the trunk's space-to-channel blocks.
At level $\ell$, the rows are $\mathcal R_\ell=\mathcal P_\ell\sqcup\mathcal V_\ell$, where $\mathcal P_\ell$ are the internal cells and $\mathcal V_\ell$ the leaves.
In the funnel, $\mathcal P_\ell$ are the parents pooled from level $\ell+1$ and $\mathcal V_\ell$ the native leaves of level $\ell$.
For each internal cell, the plan stores the occupancy mask $\bm m_c\in\{0,1\}^8$ of its children, and for each row the stop target $b_c$, which is 1 for the leaves.
Internal cells come first and leaves second, which is the order in which the cascade processes the rows.
For each level, the plan also stores the parent coordinates and the gather from children to parents, which the funnel uses to pool and the cascade uses to expand.
The plan is computed from the leaves alone, and three conditions are checked: all leaf levels lie between $\ell_0$ and $\ell_{\max}$, no cell is both a pooled parent and a leaf, and every pooled parent is an internal cell of the encoder's octree.

\paragraph{Entry stack.}
The entry stack maps the leaf tokens of each level to the feature width of that level (\cref{fig:aot-vae}, entry).
It reads all 20 channels of the token, with 0.5 subtracted from the anchor so that the cell center is at zero.
A dictionary shared by all levels (linear $20\to128$, SiLU, linear $128\to128$) maps the token to 128 channels, and a learned vector per level is added.
Where the level width is not 128, a linear layer projects the result to that width.
A residual adapter per level (linear, SiLU, linear) follows; its second layer is zero-initialized, so the adapter starts as the identity.
The level widths are $C_\ell=32$, $64$, and $128$ at $\ell=11$, $10$, and $9$.
At $\ell=9$ and $10$, these are Trellis-2's widths at $512^3$ and $1024^3$, and $C_{11}$ continues their halving by one level.

\paragraph{Collapse block.}
Each funnel level $\ell$, from $\ell_{\max}$ down to $\ell_0+1$, has three steps, with $C=C_\ell$:
\begin{itemize}[leftmargin=*,nosep]
\item \emph{two sparse ConvNeXt blocks}~\cite{liu2022convnext}, Trellis-2's block used unchanged~\cite{xiang2025trellis2};
\item \emph{collapse}, a variant of Trellis-2's space-to-channel block~\cite{xiang2025trellis2} that pools the eight children of each parent into one row (\cref{fig:aot-vae-blocks}a); it concatenates the children first and then applies its first convolution, $8C\to2C$, at the parent, whereas Trellis-2 applies it to each child before concatenating;
\item \emph{union}, which stacks the pooled parents and the native leaves of level $\ell-1$, embedded by the entry stack, as the rows of level $\ell-1$; this step has no parameters.
\end{itemize}
The output of level $\ell$ has $2C=C_{\ell-1}$ channels and feeds level $\ell-1$.

\paragraph{Trunk slicing.}
We write a trunk stage on the $512^3$ grid with 128 channels as (R:$512^3$\nobreakdash-C:128), and likewise for the other stages.
Trellis-2 trained its shape VAE at $256^3$ and then at $512^3$.
Because the network is fully sparse-convolutional, Trellis-2 applies it to larger inputs without modification.
Its encoder has five stages, with downsampling factors 1, 2, 4, 8, and 16 relative to the input.
We list them at the $1024^3$ setting of Trellis-2's main results, where the last stage outputs a 32-channel latent on the $64^3$ grid; at the $512^3$ training setting, every grid is half as fine:
\begin{itemize}[leftmargin=*,nosep]
 \item (R:$1024^3$\nobreakdash-C:64), no ConvNeXt blocks, only the input layer and its space-to-channel block: dropped.
 \item (R:$512^3$\nobreakdash-C:128), 4 ConvNeXt blocks: kept.
 \item (R:$256^3$\nobreakdash-C:256), 8 blocks: kept.
 \item (R:$128^3$\nobreakdash-C:512), 16 blocks: kept.
 \item (R:$64^3$\nobreakdash-C:1024), 4 blocks, then the latent layer: dropped.
\end{itemize}
The three kept stages start from the released weights.
They run at the grid sizes listed above, twice their training resolution, as in Trellis-2's own use at $1024^3$.
The decoder mirrors them with (R:$128^3$\nobreakdash-C:512) and 16 blocks, (R:$256^3$\nobreakdash-C:256) and 8, and (R:$512^3$\nobreakdash-C:128) and 4.
It keeps Trellis-2's subdivision heads at its two upsampling steps.
Four new linear layers connect the kept stages to the rest of the model:
\begin{itemize}[leftmargin=*,nosep]
 \item the input adapter, $128\to128$, from the funnel's (R:$512^3$\nobreakdash-C:128) output to the first kept stage;
 \item the latent head, $512\to2\times64$, from the last kept stage to the mean and standard deviation of the latent, the latter predicted as a log-variance;
 \item the decoder's first layer, $64\to512$, from the latent to its (R:$128^3$\nobreakdash-C:512) stage;
 \item the output adapter, $128\to128$, from the decoder's (R:$512^3$\nobreakdash-C:128) stage to the cascade.
\end{itemize}
The latent is therefore (R:$128^3$\nobreakdash-C:64): its grid is 4 times coarser than the $512^3$ base level and 16 times coarser than the $2048^3$ output.

\paragraph{Expansion block.}
At $\ell_0$, two sparse ConvNeXt blocks and the stop and occupancy heads act on the trunk's output.
Each transition from level $\ell$ to $\ell+1$ then has three steps, as in \cref{fig:aot-vae}:
\begin{itemize}[leftmargin=*,nosep]
\item \emph{expansion}, Trellis-2's channel-to-space block~\cite{xiang2025trellis2}, which creates the children of the rows that continue and halves the width to $C_{\ell+1}=C_\ell/2$ (\cref{fig:aot-vae-blocks}b); it computes as in Trellis-2, but the children come from the plan under teacher forcing and from the stop and occupancy heads in free run, whereas Trellis-2 predicts them with a subdivision head inside the block;
\item \emph{two sparse ConvNeXt blocks}~\cite{liu2022convnext}, Trellis-2's block used unchanged~\cite{xiang2025trellis2};
\item \emph{heads}, below $\ell_{\max}$: the stop head, a linear layer that emits a logit $\hat b_c\in\mathbb R$ for every row, and the occupancy head, a linear layer that emits $\hat{\bm m}_c\in\mathbb R^8$, which is used for the rows that continue.
\end{itemize}
At $\ell_{\max}$ there are no stop and occupancy heads, and every row stops.
As in Trellis-2, the last convolution of the expansion starts at zero, so at initialization each child starts as its octant slice of the parent features.

\paragraph{Leaf heads.}
Each level has its own linear heads for the anchor, the normal, and the edge signs.
The leaf heads act on each row separately; neighboring context enters through the mixing blocks of each level and, on the two finest levels, through the refiners.
The anchor is $\hat{\bm a}_c=2\operatorname{sigmoid}(\bm\zeta_c)-0.5$, computed from logits $\bm\zeta_c\in\mathbb R^3$.
Its range $(-0.5,1.5)^3$ extends half a cell beyond each wall, so the sigmoid does not saturate for targets at or near a cell wall, as in Trellis-2.
The normal is the head output normalized to unit length.
The edge signs are a gated ternary, $\hat{\bm\phi}_c=\mathbf 1[\hat{\bm\alpha}_c>0]\odot\operatorname{sgn}(\hat{\bm\beta}_c)$: the activity logits $\hat{\bm\alpha}_c\in\mathbb R^{12}$ decide which edges are crossed, and the sign logits $\hat{\bm\beta}_c\in\mathbb R^{12}$ give the direction.

\paragraph{Inference.}
At inference, the decoder runs in free run from the latent mean.
The trunk no longer receives the encoder's cell structure, so its own subdivision heads choose the $512^3$ cells.
At each cascade level, a row stops if $\hat b_c>0$; otherwise it opens each octant $o\in\{0,\ldots,7\}$ with $\hat m_{co}>0$, and a row that opens no octant becomes a leaf.
During the free run, the cascade keeps the codec's 2:1 face balance, as the encoder does (\cref{sec:encoding}).
A coarse leaf next to much finer leaves is split, and its children take the plane through its anchor with its normal.
The emitted leaves carry $b_c=1$ and $u_c=0$: the model reconstructs the anchors, normals, and edge signs of the leaves, but not the unresolved flag.

\paragraph{Refiner.}
The refiners are branches of the decoder on the two finest levels, $\ell_0+1$ and $\ell_{\max}$, that correct the anchors and edge signs predicted by the leaf heads of their level.
In the final model they run in every forward pass, in training and at inference; the base model was trained without them (\cref{app:vae-training}).
Each refined level has its own network with the same architecture, so that the many $\ell_{\max}$ cells do not dominate the training of $\ell_0+1$.
For every row of its level, the network reads the level's mixed features and the first-pass head outputs: the centered anchor, the unit normal, the 12 activity probabilities, and the 12 signs as values in $(-1,1)$.
It also reads, for each of the six faces, whether a leaf one level coarser covers the neighboring cell and where that leaf's vertex lies, in the cell's units.
This coarse context lets the refined level line up with the vertices of the coarser level, which stay fixed while this level is refined.
A linear layer maps these inputs to 64 channels, followed by six dilated sparse ConvNeXt blocks of width 64.
Each block applies a dilated $3^3$ sparse convolution, layer normalization, and an MLP $64\to256\to64$ with SiLU, and adds the result to its input; the second MLP layer is zero-initialized.
The dilations of the six blocks are 1, 2, 4, 8, 2, and 1.
Together, they reach $\pm18$ cells, enough to see the staircase of occupied cells that fixes an anchor's position within its cell.
Each network has 0.87M parameters.
A zero-initialized linear layer outputs corrections to the 3 anchor logits, the 12 activity logits, and the 12 sign logits, so at initialization the model behaves exactly as without the refiner.
Levels are refined coarse to fine: $\ell_0+1$ with $\ell_0$ fixed as its context, then $\ell_{\max}$ with the refined $\ell_0+1$ as its context.

\paragraph{Smoother network.}
The smoother network is the last branch of the decoder; in the final model it runs in every forward pass after the refiners and makes the anchors of the two finest levels coherent across neighboring leaves.
For each anchor of these levels, it predicts how much of a candidate move to apply; the candidate move is computed from the predicted anchors around it, and $\ell_0$ anchors stay fixed.
The candidate move is obtained by bilateral filtering of the face normals~\cite{zheng2011bilateral} followed by updates of the anchor along its vertex normal~\cite{sun2007denoising} (a Gaussian weight of width 0.06 on normal differences; 10 and 20 passes); these filters set the direction and extent of each move, and the network learns where to smooth and how much of the move to apply.
The fraction is predicted from six cues per anchor, all computed from the predicted anchors and normals, so that it cannot key on particular objects: the largest angle between the leaf's predicted normal and those of its same-level face neighbors, the same maximum over two rings of neighbors, the largest angle between the smoothed face normals around the anchor and their mean, the logarithm of the candidate move in cells, the number of same-level face neighbors divided by six, and the anchor's level relative to $\ell_{\max}$.
The cues are standardized with fixed means and standard deviations and passed through an MLP $6\to32\to32\to1$ with SiLU activations; the fraction is the sigmoid of its output times a learned global factor initialized at 1.
The moved anchors are the anchors of the reconstruction: they enter the anchor, coherence, and image losses, and the smoother network is trained to move anchors only where this reduces the error (\cref{app:vae-training}).

\section{Training Details}
\label{app:vae-training}

\paragraph{Objective.}
Training uses teacher forcing: the plan supplies the true cells at every level, the encoder samples the latent from its posterior, and every head is compared with its target in a single pass.
The loss of \cref{sec:vae-method}, used in stages 1 and 2 below, is
\begin{align}
 \mathcal L
 &=\frac12\sum_{\ell\in\{\ell_0,\ell_0+1\}}\big(\lambda_{\mathrm{stop}}\,\omega_{\mathrm{stop}}^{\ell}\,\mathcal L_{\mathrm{stop}}^{\ell}+\lambda_{\mathrm{occ}}\,\omega_{\mathrm{occ}}^{\ell}\,\mathcal L_{\mathrm{occ}}^{\ell}\big)
 \nonumber\\
 &\quad+\frac13\sum_{\ell=\ell_0}^{\ell_{\max}}\big(\lambda_{\mathrm{anc}}\,\omega_{\mathrm{anc}}^{\ell}\,\mathcal L_{\mathrm{anc}}^{\ell}+\lambda_{\mathrm{nrm}}\,\omega_{\mathrm{nrm}}^{\ell}\,\mathcal L_{\mathrm{nrm}}^{\ell}
 \nonumber\\
 &\qquad\qquad\quad+\lambda_{\mathrm{act}}\,\omega_{\mathrm{act}}^{\ell}\,\mathcal L_{\mathrm{act}}^{\ell}+\lambda_{\mathrm{sgn}}\,\omega_{\mathrm{sgn}}^{\ell}\,\mathcal L_{\mathrm{sgn}}^{\ell}\big)
 \nonumber\\
 &\quad+\lambda_{\mathrm{sub}}\mathcal L_{\mathrm{sub}}+\lambda_{\mathrm{img}}\mathcal L_{\mathrm{img}}+\lambda_{\mathrm{coh}}\mathcal L_{\mathrm{coh}}+\lambda_{\mathrm{KL}}\mathcal L_{\mathrm{KL}}.
 \label{eq:vae-loss}
\end{align}
The first sum averages the stop and occupancy losses over the two levels that can open children, and the second sum averages the anchor, normal, activity, and sign losses over the three leaf levels.
The remaining four losses are the trunk's subdivision loss, the image loss, the coherence loss, and the KL term.
Each loss has a weight with the same subscript, e.g., $\lambda_{\mathrm{stop}}$ for $\mathcal L_{\mathrm{stop}}^{\ell}$, and each per-level loss also has a level multiplier, e.g., $\omega_{\mathrm{stop}}^{\ell}$, that raises the weight of the finer levels; \cref{tab:vae-loss} lists all of them.
The weights $\lambda_{\mathrm{sub}}$, $\lambda_{\mathrm{img}}$, and $\lambda_{\mathrm{KL}}$ are those of Trellis-2's released configuration.
The weights $\lambda_{\mathrm{stop}}$, $\lambda_{\mathrm{occ}}$, $\lambda_{\mathrm{nrm}}$, $\lambda_{\mathrm{act}}$, and $\lambda_{\mathrm{sgn}}$ take its flag weight, $0.1$, and $\lambda_{\mathrm{anc}}$ takes its vertex weight, $0.01$.
The weights $\lambda_{\mathrm{coh}}$ and $\lambda_{\mathrm{crop}}$ and the level multipliers are ours.
The factors $\tfrac12$ and $\tfrac13$ average over the two and three levels of the sums; the injected and audited sets below add entries to these means.

\begin{table}[t]
  \centering
  \caption{\textbf{Losses and weights of \cref{eq:vae-loss}.}
  Upper block: the six per-level losses, each a mean over the listed cells of level $\ell$ (\cref{app:vae-training}), with its weight and its level multipliers $\omega^{\ell}$, e.g., $\lambda_{\mathrm{stop}}$ and $\omega_{\mathrm{stop}}^{\ell}$ for $\mathcal L_{\mathrm{stop}}^{\ell}$.
  $\mathcal R_\ell$, $\mathcal P_\ell$, and $\mathcal V_\ell$ are the rows, internal cells, and leaves of level $\ell$ (\cref{app:vae-arch}), and $\mathcal V_\ell^{+}$ are the leaves of level $\ell$ with at least one nonzero edge sign.
  $\mathcal V_\ell^{\mathrm n}$, $\mathcal A_\ell$, and $\mathcal C$ are defined with the equations of the losses.
  Lower block: the losses outside the level sums.
  The weights follow Trellis-2 where it has a matching loss; $\lambda_{\mathrm{coh}}$, $\lambda_{\mathrm{crop}}$, and the level multipliers are ours.}
  \label{tab:vae-loss}
  \scriptsize
  \setlength{\tabcolsep}{1.6pt}
  \begin{tabular}{@{}lllcccc@{}}
    \toprule
    loss & per cell & over & weight & $\omega^{9}$ & $\omega^{10}$ & $\omega^{11}$ \\
    \midrule
    $\mathcal L_{\mathrm{stop}}^{\ell}$ & $\operatorname{BCE}(\hat b_c,b_c)$, balanced & $\mathcal R_\ell$, $\ell<\ell_{\max}$ & $\lambda_{\mathrm{stop}}=0.1$ & 1 & 1 & -- \\
    $\mathcal L_{\mathrm{occ}}^{\ell}$ & $\eta_\ell^{\,m_{co}}\operatorname{BCE}(\hat m_{co},m_{co})$ & $\mathcal P_\ell$, 8 octants & $\lambda_{\mathrm{occ}}=0.1$ & 1 & 1 & -- \\
    $\mathcal L_{\mathrm{anc}}^{\ell}$ & $\tfrac13\|\hat{\bm a}_c-\bm a_c\|_2^2$ & $\mathcal V_\ell^{+}$ & $\lambda_{\mathrm{anc}}=0.01$ & 32 & 32 & 128 \\
    $\mathcal L_{\mathrm{nrm}}^{\ell}$ & $1-\hat{\bm n}_c^{\top}\bm n_c$ & $\mathcal V_\ell^{\mathrm n}$ & $\lambda_{\mathrm{nrm}}=0.1$ & 1 & 3 & 8 \\
    $\mathcal L_{\mathrm{act}}^{\ell}$ & $\operatorname{BCE}(\hat\alpha_{ce},|\phi_{ce}|)$ & $\mathcal V_\ell$, 12 edges & $\lambda_{\mathrm{act}}=0.1$ & 1 & 3 & 6 \\
    $\mathcal L_{\mathrm{sgn}}^{\ell}$ & $\operatorname{BCE}(\hat\beta_{ce},\mathbf 1[\phi_{ce}>0])$ & $\mathcal A_\ell$ & $\lambda_{\mathrm{sgn}}=0.1$ & 1 & 3 & 6 \\
    \midrule
    loss & \multicolumn{2}{l}{definition} & weight & \multicolumn{3}{c}{where} \\
    \midrule
    $\mathcal L_{\mathrm{sub}}$ & \multicolumn{2}{p{0.40\columnwidth}}{mean BCE of the trunk's two subdivision heads} & $\lambda_{\mathrm{sub}}=0.1$ & \multicolumn{3}{c}{trunk} \\
    $\mathcal L_{\mathrm{img}}$ & \multicolumn{2}{p{0.40\columnwidth}}{mean absolute difference: silhouette 1, depth 10, normals 1; $+0.2$ SSIM~\cite{wang2004ssim}, $0.2$ LPIPS~\cite{zhang2018lpips}; crops with $\lambda_{\mathrm{crop}}=1$} & $\lambda_{\mathrm{img}}=1$ & \multicolumn{3}{c}{renders} \\
    $\mathcal L_{\mathrm{coh}}$ & \multicolumn{2}{p{0.40\columnwidth}}{$\big((\bm e_c-\bar{\bm e}_c)^{\top}\bm n_c\big)^2$, mean over $\mathcal C$} & $\lambda_{\mathrm{coh}}=0.3$ & \multicolumn{3}{c}{$\ell_{\max}$} \\
    $\mathcal L_{\mathrm{KL}}$ & \multicolumn{2}{p{0.40\columnwidth}}{Gaussian KL, mean over latent elements} & $\lambda_{\mathrm{KL}}=10^{-6}$ & \multicolumn{3}{c}{latent} \\
    \bottomrule
  \end{tabular}
\end{table}

\paragraph{Per-level losses.}
Let $\operatorname{BCE}(x,y)=-y\log\operatorname{sigmoid}(x)-(1-y)\log\big(1-\operatorname{sigmoid}(x)\big)$ be the binary cross-entropy of a logit $x$ with a target $y\in\{0,1\}$.
For a level $\ell$, with the rows $\mathcal R_\ell$, internal cells $\mathcal P_\ell$, leaves $\mathcal V_\ell$, and surface leaves $\mathcal V_\ell^{+}$ of \cref{tab:vae-loss}, the structure losses are
\begin{align*}
 \mathcal L_{\mathrm{stop}}^{\ell}&=\frac{1}{|\mathcal R_\ell|}\sum_{c\in\mathcal R_\ell}\frac{|\mathcal R_\ell|}{2|\mathcal R_\ell^{b_c}|}\operatorname{BCE}(\hat b_c,b_c),\\
 \mathcal L_{\mathrm{occ}}^{\ell}&=\frac{1}{8|\mathcal P_\ell|}\sum_{c\in\mathcal P_\ell}\sum_{o=0}^{7}\eta_\ell^{\,m_{co}}\operatorname{BCE}(\hat m_{co},m_{co}).
\end{align*}
Here $\mathcal R_\ell^{b}$ are the rows with stop target $b$, so the two classes have equal total weight.
This matters because leaves are the large majority at the base level, while the rare split class decides how deep the free run goes.
$\eta_\ell$ is the ratio of negative to positive occupancy targets at level $\ell$, at least 1, so a positive target has the weight $\eta_\ell$ and a negative one the weight 1.
The leaf losses are
\begin{align*}
 \mathcal L_{\mathrm{anc}}^{\ell}&=\frac{1}{3|\mathcal V_\ell^{+}|}\sum_{c\in\mathcal V_\ell^{+}}\|\hat{\bm a}_c-\bm a_c\|_2^2,\\
 \mathcal L_{\mathrm{nrm}}^{\ell}&=\frac{1}{|\mathcal V_\ell^{\mathrm n}|}\sum_{c\in\mathcal V_\ell^{\mathrm n}}\big(1-\hat{\bm n}_c^{\top}\bm n_c\big),\\
 \mathcal L_{\mathrm{act}}^{\ell}&=\frac{1}{12|\mathcal V_\ell|}\sum_{c\in\mathcal V_\ell}\sum_{e=1}^{12}\operatorname{BCE}\big(\hat\alpha_{ce},|\phi_{ce}|\big),\\
 \mathcal L_{\mathrm{sgn}}^{\ell}&=\frac{1}{|\mathcal A_\ell|}\sum_{(c,e)\in\mathcal A_\ell}\operatorname{BCE}\big(\hat\beta_{ce},\mathbf 1[\phi_{ce}>0]\big).
\end{align*}
$\mathcal V_\ell^{\mathrm n}$ are the leaves of $\mathcal V_\ell^{+}$ with $\bm n_c\neq\bm 0$, $\hat{\bm n}_c$ is the predicted normal scaled to unit length, and $\mathcal A_\ell$ are the active edges, the pairs $(c,e)$ with $c\in\mathcal V_\ell$ and $\phi_{ce}\neq0$.
The activity and sign logits $\hat\alpha_{ce}$ and $\hat\beta_{ce}$ are those of \cref{app:vae-arch}.

\paragraph{Image loss.}
The image loss compares renders of the teacher-forced mesh with renders of the reference mesh:
\begin{align*}
 \mathcal L_{\mathrm{img}}
 &=\overline{|\hat M-M|}+10\,\overline{|\hat D-D|}+\overline{|\hat N-N|}\\
 &\quad+0.2\big(1-\operatorname{SSIM}(\hat N,N)\big)+0.2\operatorname{LPIPS}(\hat N,N)\\
 &\quad+\lambda_{\mathrm{crop}}\mathcal L_{\mathrm{crop}}.
\end{align*}
$M$, $D$, and $N$ are the silhouette, depth, and normal renders of the reference, the hatted ones those of the teacher-forced mesh, and $\overline{|\cdot|}$ is the mean absolute difference over the pixels.
The weights and the use of SSIM~\cite{wang2004ssim} and LPIPS~\cite{zhang2018lpips} are Trellis-2's.
Renders are made at $4096^2$ pixels from random cameras, and SSIM and LPIPS are evaluated at $1024^2$.
$\mathcal L_{\mathrm{crop}}$ is the same loss without LPIPS on close-up crops, with $\lambda_{\mathrm{crop}}=1$ for each crop set: 32 crops of $512$ pixels that span 128 cells of $\ell_{\max}$, and 16 crops at $\ell_0+1$.
The teacher-forced mesh is decoded from the true tree and the true signs with the predicted anchors, through the indexed decoder, so the gradients reach only the anchors.
The structure and the signs are therefore learned by classification alone.

\paragraph{Coherence, subdivision, and KL.}
The coherence loss penalizes anchor errors that differ between neighboring leaves of the finest level; an error that the neighbors share is left to the anchor loss.
With the anchor error $\bm e_c=\hat{\bm a}_c-\bm a_c$ of a leaf $c$, it is
\begin{align*}
 \mathcal L_{\mathrm{coh}}=\frac{1}{|\mathcal C|}\sum_{c\in\mathcal C}\big((\bm e_c-\bar{\bm e}_c)^{\top}\bm n_c\big)^2,
\end{align*}
where $\mathcal C$ are the leaves of $\mathcal V_{\ell_{\max}}^{+}$ with at least three same-level face neighbors in $\mathcal V_{\ell_{\max}}^{+}$, and $\bar{\bm e}_c$ is the mean error of those neighbors.
It was used with $\lambda_{\mathrm{coh}}=0.3$ in all runs of stages 1 and 2.
The subdivision loss is the mean of the binary cross-entropies of the trunk's two subdivision heads, whereas Trellis-2 adds them.
The KL term is $\tfrac12$ times the mean of $\mu^2+\sigma^2-\log\sigma^2-1$ over all latent elements, where $\mu$ and $\sigma$ are the mean and standard deviation of an element under the posterior (\cref{fig:aot-vae}).

\newcommand{\PerObjRepRows}{%
  O-Voxel 1024 & 2.17 & 0.495 & 17.13 & 1.56 & 0.719 & 18.43 & 0.85 & 0.646 & 13.98 & 1.81 & 1.067 & 21.26 \\%
  O-Voxel 1536 & 4.91 & 0.178 & 6.41 & 3.55 & 0.312 & 9.44 & 1.93 & 0.331 & 7.20 & 4.08 & 0.519 & 12.22 \\%
  \midrule%
  FCT 1024 & 2.17 & 0.415 & 15.48 & 1.56 & 0.554 & 17.92 & 0.85 & 0.719 & 17.14 & 1.81 & 0.900 & 23.06 \\%
  FCT 2048 & 8.76 & 0.097 & 2.55 & 6.34 & 0.149 & 5.18 & 3.45 & 0.269 & 9.14 & 7.27 & 0.275 & 9.45 \\%
  \midrule%
  AOC 512/2048 & 1.02 & 0.215 & 5.85 & 0.89 & 0.390 & 7.87 & 0.48 & 0.555 & 7.58 & 1.35 & 0.883 & 11.19 \\%
  AOC 512/4096 & 1.83 & 0.110 & 1.89 & 1.71 & 0.267 & 3.72 & 0.97 & 0.409 & 4.83 & 2.88 & 0.680 & 6.19 \\%
  AOC 512/8192 & 3.70 & 0.080 & 1.33 & 3.87 & 0.233 & 2.63 & 1.83 & 0.374 & 4.33 & 6.31 & 0.604 & 5.17 \\%
  AOC 512/16384 & 7.61 & 0.073 & 1.20 & 9.91 & 0.222 & 2.31 & 3.24 & 0.364 & 4.26 & 13.15 & 0.574 & 5.05 \\%
  \midrule%
  AOC 1024/4096 & 3.23 & 0.065 & 1.02 & 2.65 & 0.115 & 2.07 & 1.49 & 0.214 & 3.38 & 3.65 & 0.256 & 3.99 \\%
  AOC 1024/8192 & 5.07 & \textbf{0.037} & \textbf{0.62} & 4.79 & \textbf{0.082} & \textbf{1.10} & 2.36 & \textbf{0.180} & \textbf{2.78} & 6.96 & \textbf{0.199} & \textbf{2.36} \\%
}
\newcommand{\PerObjVaeRows}{%
  \multicolumn{6}{@{}l}{\emph{Chicken}} \\%
  AOC-VAE (ours) & \textbf{3.825} & \textbf{5.658} & \textbf{91.0} & \textbf{99.76} & \textbf{33.44} \\%
  Trellis-2 1024 & 22.703 & 116.955 & 51.5 & 77.73 & 97.29 \\%
  SparseFlex 1024 & 16.331 & 212.818 & 73.3 & 92.81 & 258.73 \\%
  \midrule%
  \multicolumn{6}{@{}l}{\emph{Flower}} \\%
  AOC-VAE (ours) & \textbf{2.013} & \textbf{1.264} & \textbf{97.5} & \textbf{100.00} & \textbf{18.12} \\%
  Trellis-2 1024 & 41.896 & 221.663 & 16.5 & 46.32 & 75.40 \\%
  SparseFlex 1024 & 5.774 & 15.071 & 91.7 & 99.32 & 56.26 \\%
  \midrule%
  \multicolumn{6}{@{}l}{\emph{Sink}} \\%
  AOC-VAE (ours) & \textbf{2.203} & \textbf{1.065} & \textbf{99.0} & \textbf{99.99} & \textbf{10.00} \\%
  Trellis-2 1024 & 4.917 & 20.287 & 93.3 & 96.11 & 81.53 \\%
  SparseFlex 1024 & 6.454 & 18.751 & 86.3 & 99.49 & 28.28 \\%
  \midrule%
  \multicolumn{6}{@{}l}{\emph{Light bulb}} \\%
  AOC-VAE (ours) & \textbf{2.074} & \textbf{1.044} & \textbf{98.9} & \textbf{99.99} & \textbf{14.44} \\%
  Trellis-2 1024 & 9.538 & 46.259 & 82.3 & 91.09 & 75.28 \\%
  SparseFlex 1024 & 7.281 & 69.659 & 90.7 & 98.17 & 132.73 \\%
}

\begin{table*}[t]
  \caption{\textbf{Per-object scores of the representations} on the four objects of \cref{fig:qual-sofa-airplane,fig:qual-violin-flower}.
  Tok.: tokens in millions (AOC leaves, O-Voxel and FCT cells).
  CD and HD99 are defined as in \cref{tab:scaling-toys4k}, but scored with $10^6$ samples per surface, as in \cref{tab:vae-full}.
  Bold: best per object.
  See \cref{app:qual-representations}.}
  \label{tab:qual-rep-metrics}
  \scriptsize
  \centering
  \setlength{\tabcolsep}{3.5pt}
  \begin{tabular}{@{}lrrrrrrrrrrrr@{}}
    \toprule
    & \multicolumn{3}{c}{Sofa} & \multicolumn{3}{c}{Airplane} & \multicolumn{3}{c}{Violin} & \multicolumn{3}{c}{Flower} \\
    \cmidrule(lr){2-4}\cmidrule(lr){5-7}\cmidrule(lr){8-10}\cmidrule(l){11-13}
    Setting & Tok. & CD $\downarrow$ & HD99 $\downarrow$ & Tok. & CD $\downarrow$ & HD99 $\downarrow$ & Tok. & CD $\downarrow$ & HD99 $\downarrow$ & Tok. & CD $\downarrow$ & HD99 $\downarrow$ \\
    & ($10^6$) & ($10^{-5}$) & ($10^{-5}$) & ($10^6$) & ($10^{-5}$) & ($10^{-5}$) & ($10^6$) & ($10^{-5}$) & ($10^{-5}$) & ($10^6$) & ($10^{-5}$) & ($10^{-5}$) \\
    \midrule
    \PerObjRepRows
    \bottomrule
  \end{tabular}
\end{table*}

\paragraph{Injection and audit.}
Two mechanisms let teacher forcing see the mistakes of the free run: a small fraction of the true leaves, and the children that the model would wrongly create, are expanded in each pass and supervised to collapse.
Injection expands 5\% of the true leaves with surface, at most 512 per level, through the ordinary expansion path.
Audit does the same for the children that the model itself would create in free run: the octants that its occupancy head would open under true leaves that its stop head would not stop, for at most 2048 such leaves per level.
The targets are stop 1, empty occupancy, and leaf fields from the parent's plane split, i.e., the tokens of the eight children of a cell whose surface is the plane through its anchor with its normal.
Both sets enter the level means of the two sums in \cref{eq:vae-loss} as extra entries, with weight 0.5 and without class balancing or level multipliers.
Both are used in stages 1 and 2 of the stage chain below; in stages 3 and 4 the cascade does not learn, and both are off.
Scheduled sampling~\cite{bengio2015scheduledsampling} and DAgger~\cite{ross2011dagger} train on a model's own errors in a similar spirit.

\paragraph{Stage chain.}
The model was trained in four stages, each starting from the weights of the previous one.
\begin{enumerate}[leftmargin=*,nosep]
 \item \textbf{Funnel and cascade.}
 The funnel and the cascade were first trained without the trunk on a 1k-object development set.
 The pretrained Trellis-2 trunk (\cref{app:vae-arch}) was then inserted between them and trained with them on the same set.
 Finally, the latent bottleneck was initialized by a principal component analysis of the latent, and the model was fine-tuned with it on the same set.
 This stage used the loss of \cref{eq:vae-loss} without the terms that did not exist yet: the subdivision loss before the trunk was inserted, and the KL term before the bottleneck was added.
 \item \textbf{End to end.}
 Every parameter was then trained for 50k steps on 100,160 Objaverse-XL objects, 8 objects per step on 8 A100-80GB GPUs.
 The learning rate was $10^{-4}$, with a 1k-step warm-up of the trunk and a tenfold drop at 40k.
 This stage used the full loss of \cref{eq:vae-loss}, with injection and audit.
 \item \textbf{Refiners.}
 With every other parameter frozen, the refiners were trained for 13k steps.
 \item \textbf{Smoother network.}
 With the refiners also frozen, the smoother network was trained for 2k steps.
\end{enumerate}
The losses of stages 3 and 4 are given in the next paragraph.
The last three stages are the 65k steps of \cref{sec:vae-method}.
The latent was then narrowed to 64 channels, again initialized by a principal component analysis, and stages 2 to 4 were repeated with the same data and schedule; this is the model of \cref{sec:vae-evaluation}.

\paragraph{Refiners and smoother network.}
In stages 3 and 4, the rest of the model runs without gradients, so only the refiners, or only the smoother network, learn.
Both stages use the objects, level multipliers, and image loss of stage 2, but not the $\ell_0+1$ crops.
The terms of \cref{eq:vae-loss} that do not depend on the network being trained are still computed, but they have no effect, so only the remaining terms are listed.
The refiners minimize
\begin{align*}
 \mathcal L_{\mathrm{ref}}=\mathcal L_{\mathrm{tok}}+\mathcal L_{\mathrm{tok}}^{\mathrm{free}}+\lambda_{\mathrm{coh}}\mathcal L_{\mathrm{coh}}^{\mathrm{flat}}+\lambda_{\mathrm{img}}\mathcal L_{\mathrm{img}}^{\mathrm{free}},
\end{align*}
with $\lambda_{\mathrm{coh}}=6$ in this stage.
$\mathcal L_{\mathrm{tok}}$ is the part of the second sum of \cref{eq:vae-loss} with the anchor, activity, and sign losses, computed with the refined logits.
$\mathcal L_{\mathrm{tok}}^{\mathrm{free}}$ is the same part for the leaves of the model's own free run.
Each free-running leaf of a refined level receives a target from the true tokens alone.
A leaf that is a true leaf receives that leaf's anchor and signs, and a leaf inside a true leaf receives that leaf's plane split down to its cell, with zero signs where the plane misses the cell.
A misplaced leaf, with no true leaf at, above, or below it, receives zero signs and no anchor target; a leaf coarser than the true leaves receives no target.
$\mathcal L_{\mathrm{img}}^{\mathrm{free}}$ is the image loss of the free-running mesh, so it also sees the leaves without a target.
$\mathcal L_{\mathrm{coh}}^{\mathrm{flat}}$ is the coherence loss on $\ell_0+1$ and $\ell_{\max}$, averaged over the two levels, in which the sum runs only over flat leaves, i.e., leaves whose true normal lies within $15^\circ$ of those of their face neighbors; the division is still by $|\mathcal C|$.
The learning rate is $10^{-4}$, with a tenfold drop at 10k.

The smoother network minimizes
\begin{align*}
 \mathcal L_{\mathrm{sm}}=\mathcal L_{\mathrm{tok}}^{\mathrm{anc}}+\lambda_{\mathrm{coh}}\mathcal L_{\mathrm{coh}}^{\mathrm{flat}}+\lambda_{\mathrm{img}}\mathcal L_{\mathrm{img}}+\lambda_{\mathrm{shade}}\mathcal L_{\mathrm{shade}},
\end{align*}
with $\lambda_{\mathrm{coh}}=3$ and $\lambda_{\mathrm{shade}}=6.82$, where every loss uses the moved anchors on the teacher-forced mesh.
$\mathcal L_{\mathrm{tok}}^{\mathrm{anc}}$ is the part of the second sum of \cref{eq:vae-loss} with the anchor loss, and $\mathcal L_{\mathrm{coh}}^{\mathrm{flat}}$ is now on $\ell_{\max}$ only.
The shading loss compares face normals in flat regions:
\begin{align*}
 \mathcal L_{\mathrm{shade}}=\sum_{\ell\in\{\ell_0+1,\ell_{\max}\}}\frac{1}{|\mathcal T_\ell|}\sum_{f\in\mathcal T_\ell^{\mathrm{flat}}}\big\|\hat{\bm\gamma}_f-\bm\gamma_f\big\|_2.
\end{align*}
$\mathcal T_\ell$ are the faces whose three vertices are leaves of level $\ell$, and $\mathcal T_\ell^{\mathrm{flat}}$ are those whose three vertices are flat leaves, here with true normals within $5^\circ$ of those of their face neighbors.
$\hat{\bm\gamma}_f$ is the unit normal of face $f$, and $\bm\gamma_f$ is the unit normal of the same face built from the true anchors; faces whose $\bm\gamma_f$ deviates by more than $10^\circ$ from the true normals of their vertices are skipped.
The MLP of the smoother network was initialized from a fit to the same cues on development objects, with zero weight on the level cue, and trained with a learning rate of $10^{-3}$.

\paragraph{Optimizer.}
All stages used AdamW with moment decay rates 0.9 and 0.99, no weight decay, and gradient clipping at 1.
The funnel and the trunk use fp16 weights with fp32 master copies, and the cascade uses fp32.
An exponential moving average of the weights with rate 0.999 was used for every evaluation.
Because the sparse-convolution backend cannot back-propagate through frozen weights, freezing was implemented by withholding the gradients of the frozen parameters.

\section{Qualitative Results}
\label{app:qualitative}

Each object is shown from one fixed view, the same for all methods, with an orthographic camera.
In the mesh panels, the color of a face shows the direction in which the face points.
The unit normal $\bm n$ of the face, in camera coordinates, has three components between $-1$ and $1$.
They are mapped to values between 0 and 1 by $(\bm n+\bm 1)/2$ and used as the red, green, and blue values of the face.
Faces that point in the same direction therefore have the same color, and a small bend of the surface changes the color, so steps, bumps, and fold-overs are easy to see.
No lighting is used.
In the cell-resolution panels, the color of a face instead shows the resolution of the cell that produced it.

\begin{table}[t]
  \caption{\textbf{Per-object VAE scores} on the four objects of \cref{fig:qual-vae}.
  Metrics as in \cref{tab:vae-recon}.
  Bold: best per object.
  See \cref{app:qual-vae}.}
  \label{tab:qual-vae-metrics}
  \scriptsize
  \centering
  \setlength{\tabcolsep}{2.2pt}
  \begin{tabular}{@{}lrrrrr@{}}
    \toprule
    Method & CD $\downarrow$ & MD $\downarrow$ & MD-F1 $\uparrow$ & F $\uparrow$ & HD99 $\downarrow$ \\
    & ($10^{-5}$) & ($10^{-9}$) & (\%) & (\%) & ($10^{-5}$) \\
    \midrule
    \PerObjVaeRows
    \bottomrule
  \end{tabular}
\end{table}

\subsection{Representations and Scaling}
\label{app:qual-representations}
\Cref{fig:qual-sofa-airplane,fig:qual-violin-flower} show the representation round trip on four Toys4K objects: from mesh to representation and back to mesh, without any learned model.
They cover every setting of \cref{sec:scaling}: O-Voxel at $1024^3$ and $1536^3$, FCT at $1024^3$ and $2048^3$, and AOC from 512/2048 to 512/16384 and at 1024/4096 and 1024/8192.
All four objects come from the Toys4K evaluation set of Trellis-2, from which the \ScalN{} objects of \cref{tab:scaling-toys4k} were sampled (\cref{sec:eval-protocol}).
Each row has four images.
They show the whole decoded mesh, a zoom on a region of fine detail, a close-up with every triangle edge, and the zoom colored by cell resolution.
The color gives the resolution of the cell that produced each face: one color for a grid, and a mix of leaf levels for AOC.
On all four objects, the grids break the zoomed detail, even at their highest resolution.
AOC already reduces these artifacts at 512/2048, compared with the grids at the matched resolution of $1024^3$ (\cref{sec:scaling}).
From 512/4096 upwards, AOC reconstructs the detail cleanly.
It refines only along the detail, up to $16384^3$ where needed, and keeps flat and smooth regions at the base level.
\Cref{fig:qual-closeups} in the main text uses the close-ups of the reference, O-Voxel $1536^3$, FCT $2048^3$, and AOC 1024/8192 from these figures.
\Cref{tab:qual-rep-metrics} gives the token count, CD, and HD99 of every setting on these objects.
The scores use exact point-to-triangle distances, as in \cref{app:vae-evaluation}.
On all four objects, AOC 1024/8192 has the lowest CD and HD99, with fewer tokens than FCT $2048^3$.
The means over all \ScalN{} objects are in \cref{tab:scaling-toys4k}.

\definecolor{qres512}{HTML}{FEF0D9}\definecolor{qres1024}{HTML}{FDD49E}\definecolor{qres1536}{HTML}{FDBB84}
\definecolor{qres2048}{HTML}{FC8D59}\definecolor{qres4096}{HTML}{EF6548}\definecolor{qres8192}{HTML}{D7301F}
\definecolor{qres16384}{HTML}{990000}
\newcommand{\qaSwatch}[1]{\fcolorbox{gray}{#1}{\rule{0pt}{4pt}\rule{6pt}{0pt}}}
\newcommand{\qaLegend}{%
  cell resolution:\enspace
  \qaSwatch{qres512}~$512^3$\enspace \qaSwatch{qres1024}~$1024^3$\enspace \qaSwatch{qres1536}~$1536^3$\enspace
  \qaSwatch{qres2048}~$2048^3$\enspace \qaSwatch{qres4096}~$4096^3$\enspace \qaSwatch{qres8192}~$8192^3$\enspace
  \qaSwatch{qres16384}~$16384^3$}
\newlength{\qaTile}\setlength{\qaTile}{0.585in}
\newcommand{\qaImg}[2]{\raisebox{-0.5\height}{\includegraphics[width=\qaTile]{fig/qualitative/tiles/#1/#2.jpg}}}
\newcommand{\qaRow}[3]{%
  \parbox[c]{2.05cm}{\raggedleft #3} &
  \qaImg{#1}{#2_c1_full} & \qaImg{#1}{#2_c2_zoom} & \qaImg{#1}{#2_c3_closeup_edges} & \qaImg{#1}{#2_c4_cellres} \\}
\newcommand{\qaRefRow}[1]{%
  \parbox[c]{2.05cm}{\raggedleft Reference} &
  \qaImg{#1}{reference_c1_full} & \qaImg{#1}{reference_c2_zoom} & \qaImg{#1}{reference_c3_closeup_edges} & \\}
\newcommand{\qaBlock}[1]{%
  \begin{tabular}{@{}r@{\hspace{2pt}}cccc@{}}
    & mesh & zoom & close-up, edges & cell resolution \\
    \qaRefRow{#1}
    \qaRow{#1}{ovoxel_1024}{O-Voxel $1024^3$}
    \qaRow{#1}{ovoxel_1536}{O-Voxel $1536^3$}
    \qaRow{#1}{fct_1024}{FCT $1024^3$}
    \qaRow{#1}{fct_2048}{FCT $2048^3$}
    \qaRow{#1}{aot_512-2048}{AOC 512/2048}
    \qaRow{#1}{aot_512-4096}{AOC 512/4096}
    \qaRow{#1}{aot_512-8192}{AOC 512/8192}
    \qaRow{#1}{aot_512-16384}{AOC 512/16384}
    \qaRow{#1}{aot_1024-4096}{AOC 1024/4096}
    \qaRow{#1}{aot_1024-8192}{AOC 1024/8192}
  \end{tabular}}
\newcommand{\qaCommon}{%
  Rows: the input mesh, O-Voxel and FCT at two resolutions each, and AOC at six base/finest leaf resolutions.
  Columns, from left to right: the decoded mesh, the zoom, the close-up with every triangle edge, and the zoom colored by the resolution of the cell behind each face (legend above).
  Boxes mark the next view.
  Normal colors in camera space.
  All images use an orthographic view from the same direction.}

\begin{figure*}[p]
  \centering\scriptsize
  \setlength{\tabcolsep}{1pt}\renewcommand{\arraystretch}{0.5}
  \begin{subfigure}[t]{0.49\textwidth}
    \centering\qaBlock{sofa_028}
    \caption{Sofa: armrest pleats above a piping seam.
    The grids leave ragged grooves and a broken seam.
    AOC refines exactly along the pleats and the seam.
    The cushions stay at the base level.}
    \label{fig:qual-sofa}
  \end{subfigure}\hfill
  \begin{subfigure}[t]{0.49\textwidth}
    \centering\qaBlock{airplane_028}
    \caption{Airplane: landing gear seen from below.
    Every grid puts spikes where the wheel fairing meets the leg.
    AOC is clean from 512/4096 on.
    It refines only along that junction, the wheel opening, and the wire ends.
    The input mesh is low-poly, so its own triangles are large.}
    \label{fig:qual-airplane}
  \end{subfigure}\\[2pt]
  \qaLegend
  \caption{\textbf{Representation round trip at every resolution, sofa and airplane.}
  \qaCommon{}
  See \cref{sec:scaling} and \cref{app:qual-representations}.}
  \label{fig:qual-sofa-airplane}
\end{figure*}

\begin{figure*}[p]
  \centering\scriptsize
  \setlength{\tabcolsep}{1pt}\renewcommand{\arraystretch}{0.5}
  \begin{subfigure}[t]{0.49\textwidth}
    \centering\qaBlock{violin_007}
    \caption{Violin: bridge and strings.
    The grids bead the strings and break their edges into slivers.
    AOC keeps the strings smooth.
    It uses fine cells along the strings and the hole rims, and coarse cells on the flat bridge and top plate.}
    \label{fig:qual-violin}
  \end{subfigure}\hfill
  \begin{subfigure}[t]{0.49\textwidth}
    \centering\qaBlock{flower_007}
    \caption{Flower: hair-thin leaves on the stem.
    The grids break them into fragments.
    From AOC 512/4096 on, each leaf is a continuous blade, refined to $4096^3$ to $16384^3$.
    The stem and sepals stay at the base level.}
    \label{fig:qual-flower}
  \end{subfigure}\\[2pt]
  \qaLegend
  \caption{\textbf{Representation round trip at every resolution, violin and flower.}
  \qaCommon{}
  See \cref{sec:scaling} and \cref{app:qual-representations}.}
  \label{fig:qual-violin-flower}
\end{figure*}

\subsection{VAE Reconstructions}
\label{app:qual-vae}
\Cref{fig:qual-vae} shows four Toys4K objects reconstructed by the AOC-VAE, Trellis-2 at $1024^3$, and SparseFlex at $1024^3$, next to the reference.
\Cref{fig:qual-vae-closeups} in the main text uses their zooms.
The four objects are from the evaluation set of \cref{tab:vae-recon}.
Where Trellis-2 deviates most from the input, its uniform grid leaves sawtooth ridges, pits, and spikes on thin and smooth parts.
The AOC-VAE stays close to the input there, apart from a few small specks.
The cell-resolution column shows that the AOC-VAE predicts fine leaves only along the detail, such as the thin petal edge.
Flat parts stay coarse.
\Cref{tab:qual-vae-metrics} lists the scores of these reconstructions.
They are among the per-object scores that the means of \cref{tab:vae-recon} average.
On all four objects, the AOC-VAE has the best value in every metric.

\definecolor{qvres512}{HTML}{FEF0D9}\definecolor{qvres1024}{HTML}{FDD49E}\definecolor{qvres2048}{HTML}{FC8D59}
\newcommand{\qvSwatch}[1]{\fcolorbox{gray}{#1}{\rule{0pt}{4pt}\rule{6pt}{0pt}}}
\newlength{\qvTileW}\setlength{\qvTileW}{0.66in}
\newcommand{\qvImg}[2]{\raisebox{-0.5\height}{\includegraphics[width=\qvTileW]{fig/qualitative_vae/#1/#2.jpg}}}
\newcommand{\qvARow}[3]{%
  \parbox[c]{1.25cm}{\raggedleft #3} &
  \qvImg{#1}{#2__whole} & \qvImg{#1}{#2__zoom} & \qvImg{#1}{#2__close} & \qvImg{#1}{#2__cells} \\}
\newcommand{\qvARefRow}[1]{%
  \parbox[c]{1.25cm}{\raggedleft Reference} &
  \qvImg{#1}{reference__whole} & \qvImg{#1}{reference__zoom} & \qvImg{#1}{reference__close} & \\}
\newcommand{\qvABlock}[1]{%
  \begin{tabular}{@{}r@{\hspace{2pt}}cccc@{}}
    & mesh & zoom & close-up, edges & cell resolution \\
    \qvARefRow{#1}
    \qvARow{#1}{ours_c64}{AOC-VAE}
    \qvARow{#1}{t2_1k}{Trellis-2}
    \qvARow{#1}{sf_1k}{SparseFlex}
  \end{tabular}}

\begin{figure*}[p]
  \centering\scriptsize
  \setlength{\tabcolsep}{1pt}\renewcommand{\arraystretch}{0.5}
  \begin{subfigure}[t]{0.49\textwidth}
    \centering\qvABlock{chicken_018}
    \caption{Chicken: thin feathers.
    Trellis-2 leaves sawtooth ridges along the feather.
    The AOC-VAE leaves a few small fragments at the thinnest edge.}
    \label{fig:qual-vae-chicken}
  \end{subfigure}\hfill
  \begin{subfigure}[t]{0.49\textwidth}
    \centering\qvABlock{flower_011}
    \caption{Flower: a thin petal edge.
    Trellis-2 forms a blocky ledge, and SparseFlex a torn flap.
    The AOC-VAE refines to $2048^3$ along the edge and stays coarse on the flat petal.}
    \label{fig:qual-vae-flower}
  \end{subfigure}\\[4pt]
  \begin{subfigure}[t]{0.49\textwidth}
    \centering\qvABlock{sink_020}
    \caption{Sink: a flat inner wall.
    Trellis-2 pits it.
    The AOC-VAE shows a few specks.}
    \label{fig:qual-vae-sink}
  \end{subfigure}\hfill
  \begin{subfigure}[t]{0.49\textwidth}
    \centering\qvABlock{light_bulb_009}
    \caption{Light bulb: a smooth outer surface with an inner surface just below it.
    Trellis-2 leaves a ridge band, pit-like spikes, and a smooth dent.
    This suggests that it merges the inner surface with the outer surface (\cref{fig:aot-overview}a--b).
    The AOC-VAE keeps the two surfaces apart.}
    \label{fig:qual-vae-bulb}
  \end{subfigure}\\[4pt]
  cell resolution:\enspace
  \qvSwatch{qvres512}~$512^3$\enspace \qvSwatch{qvres1024}~$1024^3$\enspace \qvSwatch{qvres2048}~$2048^3$
  \caption{\textbf{Qualitative VAE reconstructions} of four Toys4K objects.
  The AOC-VAE preserves fine details better than Trellis-2 and SparseFlex at $1024^3$.
  Rows: the reference and the three decoded meshes.
  Columns, from left to right: the decoded mesh, the zoom, the close-up with every triangle edge, and the zoom colored by the resolution of the cell behind each face (legend above).
  Boxes mark the next view.
  The uniform grids have one color; for the AOC-VAE, the color is the level of the predicted leaf.
  Normal colors in camera space.
  See \cref{sec:vae-evaluation} and \cref{app:qual-vae}.}
  \label{fig:qual-vae}
\end{figure*}

\clearpage
\section{Quantitative Results}
\label{app:experiments}

This appendix gives the full threshold study of \cref{sec:tau-study}, the full resolution study of \cref{sec:scaling}, and the full VAE results of \cref{sec:vae-evaluation}.
Each study uses its own set of objects, described in its subsection.
As in \cref{sec:experiments}, AOC 512/2048 denotes the base resolution $R_0=512$ and the maximum resolution $R_{\max}=2048$.
The threshold and resolution studies involve no learned model.

\subsection{Threshold study on Objaverse-XL}
\label{app:tau-objaverse}
\newcommand{\TauObjUnitCdLowPctHi}{21.8}
\newcommand{\TauObjUnitCdLowPctLo}{16.3}
\newcommand{\TauObjUnitCdOffPctHi}{42.0}
\newcommand{\TauObjUnitCdOffPctLo}{33.5}

This subsection reports the threshold study summarized in \cref{sec:tau-study}.

\paragraph{Setup.}
The objects come from the Sketchfab subset of Objaverse-XL~\cite{deitke2023objaversexl} that Trellis filtered by aesthetic score~\cite{xiang2025trellis}.
They were taken in the order of a fixed seeded draw, until \TauObjN{} objects had been reconstructed in all 21 settings.
The base resolution was $R_0=512$, and the maximum resolution was $R_{\max}\in\{2048,4096,8192\}$.
At each maximum resolution, we tested $\tau\in\{0.00625,0.0125,0.025,0.05,0.1,0.2\}$ and Off, 21 settings in all.
Off disables the residual test of \cref{eq:split} but keeps the topology test and face balancing.
Normalization and decoding follow \cref{sec:eval-protocol}, and outputs received no repair.

\paragraph{Metrics.}
CD is defined as in \cref{app:scaling-toys4k}: the mean of the two directional mean distances, each a Euclidean distance, not squared, from a sample to the closest point on the other mesh.
It uses \TauObjSamples{} samples per surface, drawn uniformly by area with a fixed seed.
Unlike in \cref{app:scaling-toys4k}, the distances of each object are divided by the diagonal of its reference bounding box.
All results are ratios between settings on the same objects, so this division only changes the weight of each object in the mean.
Tokens are the AOC leaf tokens, as in \cref{sec:eval-protocol}, and triangles are those of the decoded mesh.
Each setting is compared with $\tau=0.05$ at the same $R_{\max}$ by the ratio of their means over the \TauObjN{} objects.
The 95\% intervals come from 10{,}000 paired bootstrap resamples of the objects.
The study uses one pose per object and one sampling seed, and it compares AOC settings with each other.

\begin{figure}[t]
  \centering
  \includegraphics[width=\columnwidth]{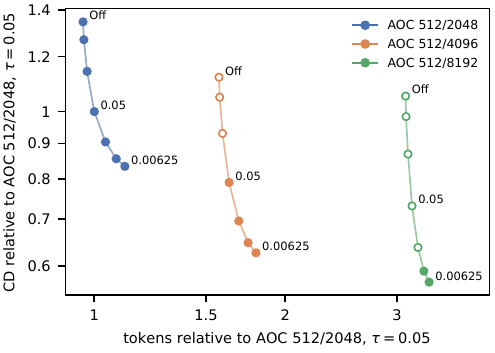}
  \caption{\textbf{Accuracy against tokens for all 21 settings.}
  Averages over \TauObjN{} Objaverse-XL objects, relative to the average of AOC 512/2048 at $\tau=0.05$.
  Each curve runs from Off (top) to $\tau=0.00625$ (bottom) at one maximum resolution.
  Lower and left is better.
  A filled marker means that no other setting has both a lower CD and fewer tokens.
  See \cref{app:tau-objaverse}.}
  \label{fig:tau-objaverse-front}
\end{figure}

\newcommand{\AOTTauObjaverseRows}{%
  512/2048 & $0.00625$ & 1.117 & 1.104 & 0.834 & 0.806--0.863 \\%
   & $0.0125$ & 1.083 & 1.073 & 0.855 & 0.829--0.881 \\%
   & $0.025$ & 1.041 & 1.036 & 0.904 & 0.885--0.922 \\%
   & $0.05$ & 1.000 & 1.000 & 1.000 & 1.000--1.000 \\%
   & $0.1$ & 0.974 & 0.978 & 1.142 & 1.112--1.175 \\%
   & $0.2$ & 0.963 & 0.968 & 1.269 & 1.210--1.333 \\%
   & Off & 0.960 & 0.965 & 1.346 & 1.278--1.427 \\%
  \midrule%
  512/4096 & $0.00625$ & 1.102 & 1.090 & 0.792 & 0.759--0.825 \\%
   & $0.0125$ & 1.072 & 1.062 & 0.819 & 0.788--0.849 \\%
   & $0.025$ & 1.036 & 1.031 & 0.880 & 0.859--0.901 \\%
   & $0.05$ & 1.000 & 1.000 & 1.000 & 1.000--1.000 \\%
   & $0.1$ & 0.977 & 0.980 & 1.176 & 1.139--1.216 \\%
   & $0.2$ & 0.966 & 0.971 & 1.326 & 1.257--1.403 \\%
   & Off & 0.964 & 0.969 & 1.417 & 1.334--1.512 \\%
  \midrule%
  512/8192 & $0.00625$ & 1.064 & 1.057 & 0.777 & 0.743--0.811 \\%
   & $0.0125$ & 1.044 & 1.039 & 0.806 & 0.774--0.839 \\%
   & $0.025$ & 1.022 & 1.019 & 0.872 & 0.849--0.894 \\%
   & $0.05$ & 1.000 & 1.000 & 1.000 & 1.000--1.000 \\%
   & $0.1$ & 0.986 & 0.987 & 1.187 & 1.148--1.228 \\%
   & $0.2$ & 0.979 & 0.981 & 1.344 & 1.270--1.424 \\%
   & Off & 0.977 & 0.979 & 1.439 & 1.351--1.536 \\%
}

\begin{table}[t]
  \centering
  \caption{\textbf{Subdivision threshold $\tau$ on \TauObjN{} Objaverse-XL objects.}
  All values are ratios of means to $\tau=0.05$ at the same maximum resolution.
  The 95\% intervals for CD come from a paired bootstrap over the objects.
  Tokens are the AOC leaf tokens, and Tris.\ are the triangles of the decoded mesh.
  CD is divided per object by the diagonal of the reference bounding box.
  Off disables only the residual test of \cref{eq:split}.
  See \cref{app:tau-objaverse}.}
  \label{tab:tau-objaverse}
  \footnotesize
  \setlength{\tabcolsep}{2.6pt}
  \begin{tabular}{@{}llcccc@{}}
    \toprule
    AOC & $\tau$ & Tokens & Tris. & CD $\downarrow$ & 95\% CI \\
    \midrule
    \AOTTauObjaverseRows
    \bottomrule
  \end{tabular}
\end{table}

\begin{figure}[t]
  \centering
  \includegraphics[width=\columnwidth]{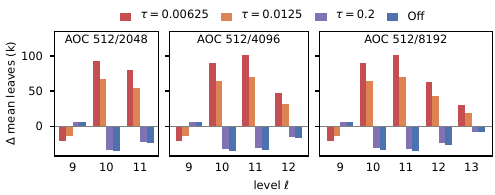}
  \caption{\textbf{Where the threshold changes the leaf count.}
  Change of the mean leaf count per level relative to $\tau=0.05$ at the same maximum resolution, over \TauObjN{} Objaverse-XL objects.
  Tighter thresholds add leaves mainly at intermediate levels; disabling the residual test removes them there.
  See \cref{app:tau-objaverse}.}
  \label{fig:tau-objaverse-levels}
\end{figure}

\paragraph{Results.}
\label{sec:tau-ablation}
At every maximum resolution, a smaller $\tau$ gave a lower CD and more tokens (\cref{fig:tau-objaverse-front}).
Tightening $\tau$ from $0.05$ to $0.00625$ reduced CD by \TauObjCdLowPctTwoK\% to \TauObjCdLowPctEightK\%, for \TauObjTokLowPctLo\% to \TauObjTokLowPctHi\% more tokens.
Off raised CD by \TauObjCdOffPctTwoK\% to \TauObjCdOffPctEightK\% and saved at most \TauObjTokOffPctMax\% of the tokens.
With unit-cube distances, as in \cref{app:scaling-toys4k}, tightening $\tau$ reduced CD by \TauObjUnitCdLowPctLo\% to \TauObjUnitCdLowPctHi\%, and Off raised it by \TauObjUnitCdOffPctLo\% to \TauObjUnitCdOffPctHi\%.
All other results of this subsection also hold with these distances.
\Cref{tab:tau-objaverse} lists all 21 settings.
The number of decoded triangles followed the token count closely.

Lowering the threshold was also more efficient than adding depth.
Relative to AOC 512/2048 at $\tau=0.05$, AOC 512/4096 at $\tau=0.00625$ reached CD \TauObjFrontCdFourLow{} with \TauObjFrontTokFourLow{} times the tokens.
AOC 512/8192 at $\tau=0.05$ reached CD \TauObjFrontCdEightDef{} with \TauObjFrontTokEightDef{} times the tokens.
For \TauObjDominatedEight{} of the seven AOC 512/8192 settings, an AOC 512/4096 setting with a smaller $\tau$ had both a lower CD and fewer tokens.

\paragraph{Object size.}
The effect of the threshold grew with the size of the input mesh.
We split the objects into fifths by their number of input triangles.
At AOC 512/4096, $\tau=0.00625$ reduced CD to \TauObjStrataQfiveCd{} of its value at $\tau=0.05$ in the largest fifth, with at least \TauObjStrataQfiveFaces{} input triangles, for \TauObjStrataQfiveTok{} times the tokens.
In the smallest fifth, with fewer than \TauObjStrataQoneFaces{} input triangles, it reduced CD to \TauObjStrataQoneCd{}, for \TauObjStrataQoneTok{} times the tokens.
Off raised CD to \TauObjStrataQoneCdOff{} of its value at $\tau=0.05$ in the smallest fifth and to \TauObjStrataQfiveCdOff{} in the largest.

\paragraph{Depth.}
Deeper octrees responded more strongly to the threshold.
We compare the CD ratio of a setting to $\tau=0.05$ between two maximum resolutions; a factor below 1 means that the threshold lowered CD more at the deeper one.
For $\tau=0.00625$, the factor was \TauObjInterLowTwoFour{} from $R_{\max}=2048$ to $4096$ (95\% interval \TauObjInterLowTwoFourLo--\TauObjInterLowTwoFourHi) and \TauObjInterLowFourEight{} from $4096$ to $8192$ (\TauObjInterLowFourEightLo--\TauObjInterLowFourEightHi).
For Off, the factors were \TauObjInterOffTwoFour{} and \TauObjInterOffFourEight{}, so the CD increase from disabling the residual test also grew with depth.

\paragraph{Where refinement is placed.}
The leaf count per level shows where the threshold acted (\cref{fig:tau-objaverse-levels}).
At AOC 512/8192, tightening $\tau$ to $0.00625$ added leaves mainly at the intermediate levels $\ell=10$ to $12$.
These levels accounted for \TauObjLeafMidSharePct\% of the net change in leaves, and the finest level for \TauObjLeafTopSharePct\%.
The base level lost leaves, because more of its cells were split.
Disabling the residual test removed leaves at the same intermediate levels.
Most of the effect of the threshold therefore comes from splitting coarse cells that span curved surface, not from adding leaves at the maximum resolution.

\subsection{Resolution study on Toys4K}
\label{app:scaling-toys4k}

\begin{figure}[t]
  \centering
  \includegraphics[width=\columnwidth]{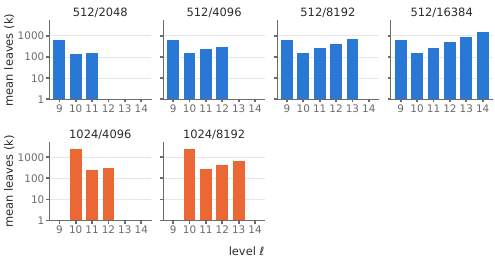}
  \caption{\textbf{Where the leaves sit.}
  Mean leaf count per level $\ell$ for each AOC setting over \ScalN{} Toys4K objects, on a logarithmic axis.
  Each panel is labeled $R_0/R_{\max}$.
  See \cref{app:scaling-toys4k}.}
  \label{fig:scaling-toys4k-levels}
\end{figure}

This subsection completes \cref{sec:scaling}.

\paragraph{Data and settings.}
As stated in \cref{sec:eval-protocol}, we used \ScalN{} objects from the Toys4K~\cite{stojanov2021toys4k} evaluation set of Trellis-2~\cite{xiang2025trellis2}, up to five from each of \ScalCategories{} categories.
The mesh of each object was normalized and cleaned once, which gives its reference mesh (\cref{app:aot-normalization}).
All settings of an object were encoded from its reference mesh and measured against it.
Each encoding was decoded in a separate process, from the leaf tokens alone and without access to the reference mesh (\cref{app:aot-decoding}).
The outputs received no repair, welding, or simplification.
At the default threshold $\tau=0.05$, we tested AOC 512/2048, 512/4096, 512/8192, and 512/16384, and, with a finer base resolution, AOC 1024/4096 and 1024/8192.
The baselines were O-Voxel~\cite{xiang2025trellis2} at $1536^3$ with floating-point offsets and FCT~\cite{luo2026faithful} at $2048^3$.
Their rows at $1024^3$ come from an earlier run on the same reference meshes (see below).
All jobs ran on NVIDIA Quadro RTX 8000 GPUs with 48\,GB of GPU memory and 128\,GiB of host memory.

\paragraph{Metrics.}
All distances are measured in our unit cube, in which every reference has a longest side of $0.99999$ (\cref{app:aot-normalization}), i.e., in units of the longest bounding-box side, as in \cref{tab:scaling-toys4k}.
All settings, including O-Voxel and FCT, were encoded from the same reference in this cube, and the distances are not normalized further.
CD~\cite{fan2017pointset} is the mean of the two directional mean distances, over \ScalSamples{} samples per surface.
Each distance is Euclidean, not squared, from a sample to the closest point on the other mesh.
HD95 and HD99 are the larger of the two directional 95th and 99th percentiles of the same distances.
The normal deviation (ND) is the mean angle between the normal at a sample and the normal of the closest triangle on the other mesh, over both directions.
Self-intersecting triangles were found with Blender's BVH overlap test.
SI in \cref{tab:scaling-toys4k} is the share of the output surface area that these triangles cover.
\Cref{tab:scaling-toys4k-topology} also gives their share of the triangles, which depends on how finely the same surface is cut, and the triangle count differs widely between the settings.
Non-manifold edges were counted on the decoded mesh as emitted.
Tokens are the AOC leaf tokens and the O-Voxel and FCT cells, as in \cref{sec:eval-protocol}.
The AOC internal cells, which the decoder rebuilds from the leaf addresses, are not counted.
All statistics are means over the \ScalN{} objects, as in \cref{tab:scaling-toys4k}, unless stated otherwise.

\paragraph{Published numbers.}
Other papers use other conventions, so their numbers are not directly comparable with ours (\cref{sec:eval-protocol}).
Trellis-2 squares the distances in its CD and mesh distance~\cite{xiang2025trellis2}, so its values are not linear in ours.
The FCT paper scales meshes into the cube $[-1,1]^3$, with a margin of $0.025$~\cite{luo2026faithful}.
This cube has twice the side of ours, so the same error is about twice as large there.
We do not report the F-score~\cite{tatarchenko2019singleview}, because it does not separate the settings.
Recent work uses the thresholds $0.01$ and $0.001$~\cite{he2025sparseflex,yang2025log3d}, but does not state the size of the cube to which its meshes are scaled.
Dora~\cite{chen2025dora} and the FCT paper~\cite{luo2026faithful} use the cube $[-1,1]^3$, whose side is twice ours, so a distance of $0.01$ there equals $5\times10^{-3}$ in our unit cube.
We therefore applied the halved thresholds $5\times10^{-3}$ and $5\times10^{-4}$ to our distances.
This is the stricter choice, since the unhalved thresholds would be easier to meet.
At $5\times10^{-3}$, the mean F-score of every setting was at least \ScalMeanFOneMin{}.
At $5\times10^{-4}$, the F-score was at least $0.99$ on almost all objects for every setting, because both directional 99th percentiles lay below the threshold.

\paragraph{Depth.}
At $R_0=512$, each doubling of the maximum resolution raised the mean token count less than twofold.
From $R_{\max}=2048$ to $4096$, $8192$, and $16384$, the factors were \ScalMRFourKVsTwoKTok{}, \ScalMREightKVsFourKTok{}, and \ScalMRSixteenKVsEightKTok{}.
The factor grew with depth because the finest levels held a growing share of the tokens (\cref{fig:scaling-toys4k-levels}).
The internal cells also grew with depth, from a mean of \ScalMeanInternalTwoK\% of all cells at 512/2048 to \ScalMeanInternalSixteenK\% at 512/16384.

\paragraph{Comparison with O-Voxel and FCT.}
The O-Voxel 1024 and FCT 1024 rows of \cref{tab:scaling-toys4k} come from an earlier run on the same reference meshes.
For the three settings that both runs share, all token counts were identical, and the mean CD differed by at most \ScalCrossMeanCdDiffMax\%.

\newcommand{\AOTScalingToysTopologyRows}{%
  AOC 512/2048 & 1.76 & 0.023 & \textbf{455} & 6.6 & \textbf{724} \\%
  AOC 512/4096 & 2.38 & 0.024 & 689 & 4.7 & 1{,}137 \\%
  AOC 512/8192 & 3.78 & 0.025 & 1{,}057 & 4.0 & 1{,}507 \\%
  AOC 512/16384 & 6.78 & 0.026 & 1{,}784 & 3.8 & 1{,}941 \\%
  \midrule%
  AOC 1024/4096 & 6.03 & \textbf{0.011} & 697 & 2.8 & 1{,}478 \\%
  AOC 1024/8192 & 7.44 & 0.013 & 1{,}069 & \textbf{2.1} & 1{,}732 \\%
  \midrule%
  O-Voxel 1024$^\dagger$ & 5.13 & 0.101 & 4{,}594 & 110.8 & 1{,}216 \\%
  O-Voxel 1536 & 11.56 & 0.085 & 8{,}689 & 96.3 & 2{,}027 \\%
  FCT 1024$^\dagger$ & 5.13 & 0.050 & 2{,}185 & 56.1 & 1{,}215 \\%
  FCT 2048 & 20.57 & 0.026 & 4{,}413 & 30.9 & 2{,}573 \\%
}

\begin{table}[t]
  \centering
  \caption{\textbf{Topology on \ScalN{} Toys4K objects.}
  Averages over objects.
  Self-intersecting triangles are given as a share of the output triangles, as a count, and as a share of the output surface area, the SI column of \cref{tab:scaling-toys4k}.
  Non-manifold (NM) edges are counted only on the \ScalRefCleanN{} reference meshes that have neither self-intersecting triangles nor non-manifold edges.
  Bold marks the lowest value in each column but the triangle count.
  $^\dagger$From an earlier run on the same reference meshes, as in \cref{tab:scaling-toys4k}.
  See \cref{sec:scaling}.}
  \label{tab:scaling-toys4k-topology}
  \footnotesize
  \setlength{\tabcolsep}{2pt}
  \begin{tabular}{@{}lrrrrr@{}}
    \toprule
    & & \multicolumn{3}{c}{Self-intersecting tris.\ $\downarrow$} & NM edges $\downarrow$ \\
    \cmidrule(lr){3-5}
    Setting & Tris.\ ($10^6$) & share (\%) & count & area ($10^{-5}$) & clean refs. \\
    \midrule
    \AOTScalingToysTopologyRows
    \bottomrule
  \end{tabular}
\end{table}

\paragraph{Topology.}
\Cref{tab:scaling-toys4k-topology} gives the self-intersections of every setting and its non-manifold edges.
The self-intersecting area fell with each added level, and every AOC setting had less of it than O-Voxel 1536 and FCT 2048.
Of the reference meshes, \ScalRefSiPct\% have self-intersecting triangles and \ScalRefNmPct\% have non-manifold edges.
We therefore count non-manifold edges only on the \ScalRefCleanN{} references with neither defect, so that none of them can come from the reference itself.
On these, every AOC setting had fewer non-manifold edges than O-Voxel 1536 and FCT 2048.

\paragraph{Where depth adds leaves.}
\label{app:scaling-levels}
The leaf count per level shows where the additional depth acted (\cref{fig:scaling-toys4k-levels}).
At AOC 512/2048, \ScalBaseShareTwoK\% of all leaves remained at the base level.
At AOC 512/16384, only \ScalBaseShareSixteenK\% did, and the finest level held \ScalTopShareSixteenK\%, the largest share of any level.
Across the four settings with $R_0=512$, the base level kept almost the same number of leaves, so the added leaves came from refinement alone.
Above $\ell=10$, the leaf count rose from each level to the next.

\subsection{VAE reconstruction: full results}
\label{app:vae-evaluation}

\begin{table*}[t]
  \centering
  \caption{\textbf{VAE reconstruction with latent and output sizes} on Toys4K and Dora-bench (Dora-bench: ABO, GSO, and Meta objects; none from Objaverse).
  Means over the \VaeToysN{} Toys4K and \VaeDoraN{} Dora-bench objects that every method reconstructed.
  Res.\ is the output grid resolution, for ours the base/finest leaf resolution; Latent is the sparse latent grid, with 8 channels for SparseFlex, 32 for Trellis-2, and 64 for ours.
  Lat.\ cells are the active cells of the latent grid per object, and Faces the triangles of the output mesh.
  CD: Chamfer-L1; MD: mean squared distance; HD99: 99th-percentile Hausdorff distance, all from exact point-to-mesh distances in units of the longest bounding-box side.
  MD-F1: F1 at $d<10^{-4}$; F: F-score at $d<5\times10^{-4}$.
  $^\dagger$: decoder pruning on.
  Best in bold, second best underlined; values tied for best are all bold.
  See \cref{app:vae-evaluation} and \cref{sec:vae-evaluation}.}
  \label{tab:vae-full}
  \scriptsize
  \setlength{\tabcolsep}{2.6pt}
  \begin{tabular}{@{}lcc rrrrrrr rrrrrrr@{}}
    \toprule
    & & & \multicolumn{7}{c}{Toys4K (\VaeToysN{} objects)} & \multicolumn{7}{c}{Dora-bench (\VaeDoraN{} objects)} \\
    \cmidrule(lr){4-10}\cmidrule(l){11-17}
    Method & Res. & Latent & Lat.\ cells & Faces & CD $\downarrow$ & MD $\downarrow$ & MD-F1 $\uparrow$ & F $\uparrow$ & HD99 $\downarrow$ & Lat.\ cells & Faces & CD $\downarrow$ & MD $\downarrow$ & MD-F1 $\uparrow$ & F $\uparrow$ & HD99 $\downarrow$ \\
    & & & (K) & (M) & ($10^{-5}$) & ($10^{-9}$) & (\%) & (\%) & ($10^{-5}$) & (K) & (M) & ($10^{-5}$) & ($10^{-9}$) & (\%) & (\%) & ($10^{-5}$) \\
    \midrule
    \AOTVaeMainRows
    \bottomrule
  \end{tabular}
\end{table*}

\newcommand{\AOTVaeFineRows}{%
  Trellis-2~\cite{xiang2025trellis2} & 1536 & $96^3$ & 10.91 & 0.689 & 0.519 & 99.21 & 99.98 & 7.01 & 14.08 & 0.787 & 0.221 & 99.81 & \textbf{100.00} & 4.89 \\%
  \midrule%
  AOC-VAE (ours) & 1024/4096 & $256^3$ & 5.74 & \textbf{0.352} & \textbf{0.093} & \textbf{99.90} & \textbf{100.00} & \textbf{2.78} & 6.35 & \textbf{0.336} & \textbf{0.038} & \textbf{99.99} & \textbf{100.00} & \textbf{1.99} \\%
}
\newcommand{\VaeFineToysN}{458}
\newcommand{\VaeFineDoraN}{469}

\begin{table*}[t]
  \caption{\textbf{VAE reconstruction at a finer setting} on Toys4K and Dora-bench.
  The AOC-VAE is the same model as in \cref{tab:vae-full}, trained at 512/2048.
  Here it runs at 1024/4096 without any extra training.
  Means over the objects that both methods reconstructed, \VaeFineToysN{} on Toys4K and \VaeFineDoraN{} on Dora-bench.
  Res.\ is the output grid resolution, for ours the base/finest leaf resolution; Latent is the sparse latent grid; Faces are the triangles of the output mesh.
  Metrics as in \cref{tab:vae-full}; bold: best per column.
  See \cref{app:vae-scaling}.}
  \label{tab:vae-scaling}
  \scriptsize
  \centering
  \setlength{\tabcolsep}{2.5pt}
  \begin{tabular}{@{}lcc rrrrrr rrrrrr@{}}
    \toprule
    & & & \multicolumn{6}{c}{Toys4K (\VaeFineToysN{} objects)} & \multicolumn{6}{c}{Dora-bench (\VaeFineDoraN{} objects)} \\
    \cmidrule(lr){4-9}\cmidrule(l){10-15}
    Method & Res. & Latent & Faces & CD $\downarrow$ & MD $\downarrow$ & MD-F1 $\uparrow$ & F $\uparrow$ & HD99 $\downarrow$ & Faces & CD $\downarrow$ & MD $\downarrow$ & MD-F1 $\uparrow$ & F $\uparrow$ & HD99 $\downarrow$ \\
    & & & (M) & ($10^{-5}$) & ($10^{-9}$) & (\%) & (\%) & ($10^{-5}$) & (M) & ($10^{-5}$) & ($10^{-9}$) & (\%) & (\%) & ($10^{-5}$) \\
    \midrule
    \AOTVaeFineRows
    \bottomrule
  \end{tabular}
\end{table*}

This subsection completes \cref{sec:vae-evaluation}.

\paragraph{Benchmarks.}
As stated in \cref{sec:eval-protocol}, we sampled \VaeToysSampled{} Toys4K objects and \VaeDoraDistinct{} distinct Dora-bench objects.
As in \cref{sec:eval-protocol}, we kept the objects for which every method produced a mesh: \VaeToysN{} of the \VaeToysSampled{} Toys4K objects and \VaeDoraN{} of the \VaeDoraDistinct{} Dora-bench objects.
All results of this subsection refer to these objects.
The Toys4K objects were drawn from all of Toys4K, independently of the representation study (\cref{app:scaling-toys4k}).
Dora-bench~\cite{chen2025dora} contains objects from ABO, GSO, Meta, and Objaverse.
Our model was trained on Objaverse-XL objects (\cref{app:vae-training}), so we used only its ABO, GSO, and Meta objects.
The ground truth of Dora-bench is Dora's watertight remeshing, so this benchmark tests closed surfaces only.

\paragraph{Methods.}
All latents are sparse.
The released Trellis-2 shape VAE ran at $1024^3$, with a $64^3\times32$ latent.
SparseFlex~\cite{he2025sparseflex} ran with its released weights at $1024^3$, with a $256^3\times8$ latent, once with decoder pruning off and once with it on ($\dagger$), as in \cref{sec:eval-protocol}.
The AOC-VAE ran at 512/2048, with a $128^3\times64$ latent (\cref{app:vae-arch}).
As stated in \cref{sec:eval-protocol}, all methods decode the latent mean in free run, without post-processing.
The face-balance step, the refiners, and the smoother network of the AOC-VAE are parts of its decoder (\cref{app:vae-arch}).
All VAE reconstructions, including those of \cref{app:vae-scaling}, were computed on A100 GPUs with 80\,GB of memory.

\paragraph{Protocol and metrics.}
Every method encodes the same reference mesh, normalized as in the representation study: bounding box centered at the origin and longest side scaled to $0.99999$ (\cref{app:aot-normalization}).
Each method then converts this mesh into its own input format.
All distances are measured in this unit cube, in units of the longest bounding-box side, as in \cref{tab:vae-recon,tab:vae-full}.
On each surface, $10^6$ points are sampled uniformly by area.
The reference samples are seeded per object, so every method is measured against the same points.
Each distance is the exact Euclidean distance from a sample to the closest point on the other mesh, over the whole surface, computed as in the representation study (\cref{app:scaling-toys4k}).
CD is the mean of the two directional mean distances, and HD99 is the larger of the two directional 99th percentiles.
MD is the mean of the two directional means of the squared distances, as defined by Trellis-2.
MD-F1 is the F-score of Trellis-2, the harmonic mean of precision and recall, at $d<10^{-4}$; Trellis-2 states this threshold as $10^{-8}$ on squared distances.
F is the same F-score at $d<5\times10^{-4}$.
Trellis-2 also normalizes all meshes to a unit cube, so its thresholds apply to our distances unchanged.
Unlike our CD, the CD of Trellis-2 squares the distances and uses point clouds of the visible outer surface.
SparseFlex reports the F-score at $0.001$ without stating the size of the cube to which its meshes are scaled.
If that cube is $[-1,1]^3$, whose side is twice ours, this threshold equals our $5\times10^{-4}$, as explained in \cref{app:scaling-toys4k}.
All values are averages over these objects, and every object counts once.

\paragraph{Sizes and all metrics.}
\Cref{tab:vae-full} repeats \cref{tab:vae-recon} and adds the active latent cells and the output faces of every method.
The AOC-VAE has the best CD, MD, MD-F1, and HD99 on both benchmarks and the best F on Toys4K.
On Dora-bench, the F-score is saturated for Trellis-2 and the AOC-VAE alike, and Trellis-2 is slightly higher (\cref{sec:vae-evaluation}).
SparseFlex's CD, with or without pruning, is at least \VaeSfRatioToys{} times that of the AOC-VAE on Toys4K and \VaeSfRatioDora{} times on Dora-bench.
The AOC-VAE uses more active latent cells than Trellis-2, but far fewer than SparseFlex.
It keeps the $16\times$ spatial compression of Trellis-2 but applies it to leaves of up to $2048^3$, so its latent grid is $128^3$ instead of $64^3$ (\cref{sec:vae-evaluation}).
In return, its output meshes have the fewest faces of all methods.
We believe that its latent can be compressed further with more training data and more compute for training the VAE.

\subsection{VAE at a Finer Setting}
\label{app:vae-scaling}

Trellis-2 applies the same VAE at $1536^3$ (\cref{sec:vae-evaluation}).
In the same way, we applied the AOC-VAE of \cref{tab:vae-recon} one octree level deeper, at 1024/4096, without retraining.
At this setting, it encodes and decodes leaves from $1024^3$ to $4096^3$.
For both methods, the finer setting gives a larger latent grid: $96^3$ instead of $64^3$ for Trellis-2, and $256^3$ instead of $128^3$ for the AOC-VAE (\cref{tab:vae-scaling}).
\Cref{tab:vae-scaling} compares the two methods on the \VaeFineToysN{} Toys4K and \VaeFineDoraN{} Dora-bench objects of \cref{tab:vae-full} for which both produced a mesh at this setting.
The AOC-VAE is better in CD, MD, MD-F1, and HD99 on both benchmarks, with about half the output faces of Trellis-2.
The F-score is saturated for both methods.
\Cref{fig:qual-vae-scaling} shows four Toys4K objects at this setting.
Per-object results of every VAE setting except SparseFlex$^\dagger$ are in \crefrange{fig:qual-vae-detail-snake}{fig:qual-vae-detail-dragon}.
At this setting, the AOC-VAE thus stays closer to the input than Trellis-2, both in the metrics of \cref{tab:vae-scaling} and visually in these figures.

\newcommand{\qsW}{0.188\textwidth}
\newcommand{\qsTile}[2]{\includegraphics[width=\qsW]{fig/qualitative_vae1012/#1/#2.jpg}}
\newcommand{\qsRow}[2]{%
  \rotatebox{90}{\parbox{\qsW}{\centering\scriptsize #2}} &
  \qsTile{#1}{reference__whole} & \qsTile{#1}{reference__context} & \qsTile{#1}{reference__zoom} &
  \qsTile{#1}{ours_1012__zoom} & \qsTile{#1}{t2_1536__zoom} \\}
\begin{figure*}[t]
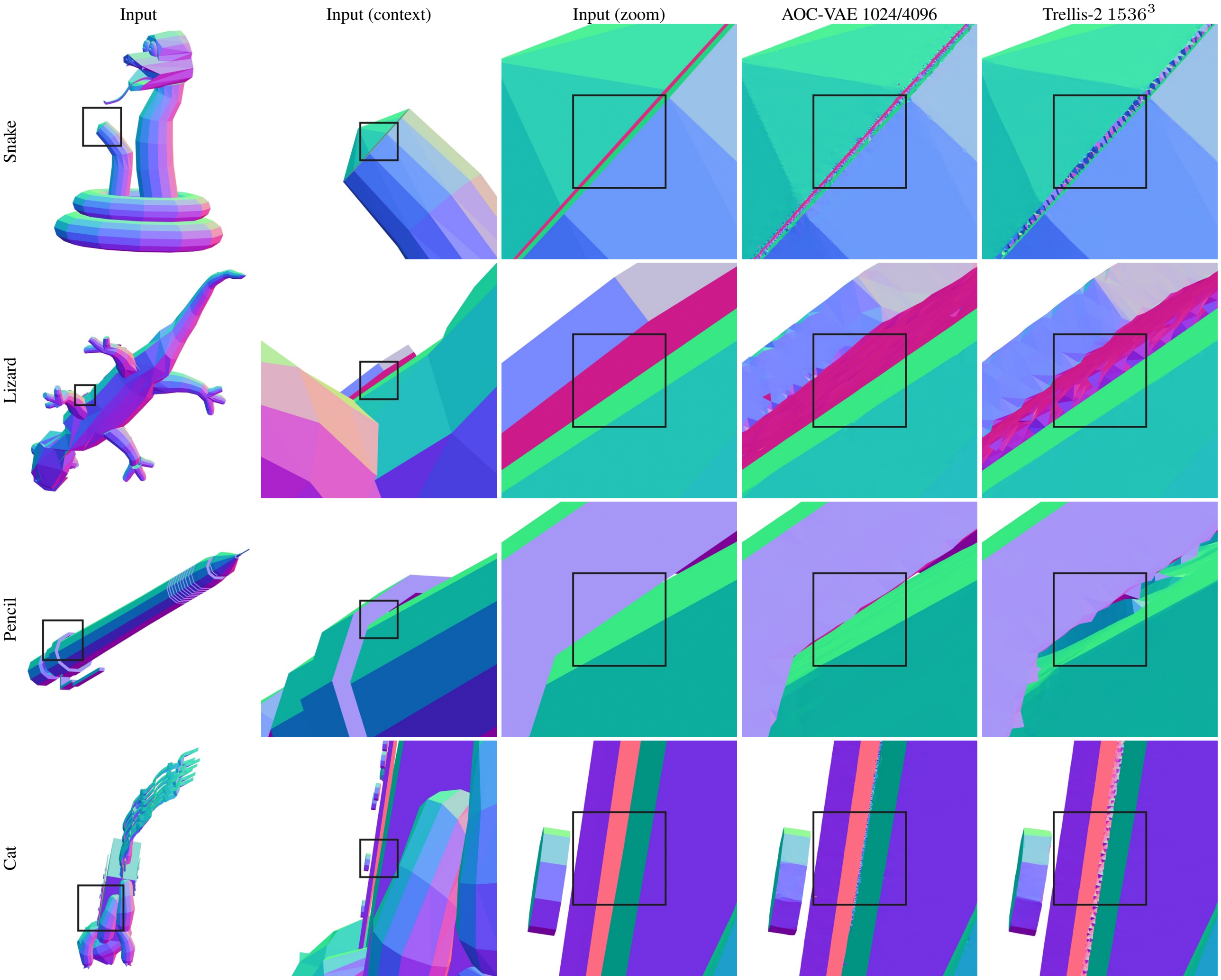

  \centering\scriptsize
  \setlength{\tabcolsep}{1pt}\renewcommand{\arraystretch}{0.6}
  \begin{tabular}{@{}cccccc@{}}
    & Input & Input (context) & Input (zoom) & AOC-VAE 1024/4096 & Trellis-2 $1536^3$ \\
    \qsRow{snake_018}{Snake}
    \qsRow{lizard_010}{Lizard}
    \qsRow{pencil_023}{Pencil}
    \qsRow{cat_053}{Cat}
  \end{tabular}
  \caption{\textbf{VAE reconstructions at a finer setting} on four Toys4K objects.
  Per object: the input (box: context), the input around the zoom (box: zoom), and the zoom of the input, of the AOC-VAE at 1024/4096, and of Trellis-2 at $1536^3$.
  The boxes in the zooms mark the closer views of \cref{fig:qual-vae-detail-snake,fig:qual-vae-detail-lizard,fig:qual-vae-detail-pencil,fig:qual-vae-detail-cat}.
  In the zooms, Trellis-2 breaks or loses a thin strip or a sharp step that the AOC-VAE keeps.
  Colors show surface normals.
  See \cref{app:vae-scaling}.}
  \label{fig:qual-vae-scaling}
\end{figure*}

\newcommand{\qdW}{0.178\textwidth}
\newcommand{\qdTile}[2]{\includegraphics[width=\qdW]{fig/qualitative_vae1012/#1/#2.jpg}}
\newcommand{\qdRow}[3]{%
  \rotatebox{90}{\parbox{\qdW}{\centering\scriptsize #3}} &
  \qdTile{#1}{#2__whole} & \qdTile{#1}{#2__context} & \qdTile{#1}{#2__zoom} & \qdTile{#1}{#2__close} & \qdTile{#1}{#2__octree} \\}
\newcommand{\qdFigure}[5]{%
\begin{figure*}[p]
  \centering\scriptsize
  \setlength{\tabcolsep}{1pt}\renewcommand{\arraystretch}{0.6}
  \begin{tabular}{@{}cccccc@{}}
    & Decoded mesh & Context & Zoom & Triangle edges & Cell resolution \\
    \qdRow{#1}{reference}{Input}
    \qdRow{#1}{ours_1012}{AOC-VAE 1024/4096}
    \qdRow{#1}{ours_c64}{AOC-VAE 512/2048}
    \qdRow{#1}{t2_1536}{Trellis-2 $1536^3$}
    \qdRow{#1}{t2_1k}{Trellis-2 $1024^3$}
    \qdRow{#1}{sf_1k}{SparseFlex $1024^3$}
  \end{tabular}\\[3pt]
  \includegraphics[width=0.6\textwidth]{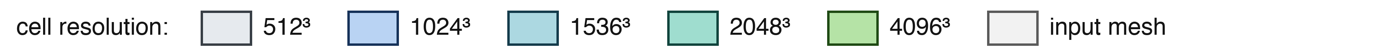}
  \caption{\textbf{All VAE settings on the #2} (Toys4K, #3), except SparseFlex$^\dagger$ (decoder pruning on).
  Columns: decoded mesh, context, zoom, closer view with triangle edges, and closer view colored by cell resolution (for the AOC-VAE, the level of each face's leaf).
  #4}
  \label{#5}
\end{figure*}}

\qdFigure{snake_018}{snake}{the first object of \cref{fig:qual-vae-scaling}}{%
Trellis-2 at $1536^3$ turns the thin stripe along the edge into a zigzag of large facets, and SparseFlex loses it.
The AOC-VAE keeps the stripe, with fine noise at 1024/4096 and with spikes and a small detached piece at 512/2048.}{fig:qual-vae-detail-snake}

\qdFigure{lizard_010}{lizard}{the second object of \cref{fig:qual-vae-scaling}}{%
Trellis-2 breaks the narrow strip along the edge into facets at both resolutions, and SparseFlex loses it.
The AOC-VAE keeps the strip, with jaggies along its edge that are small at 1024/4096 and larger at 512/2048.}{fig:qual-vae-detail-lizard}

\qdFigure{pencil_023}{pencil}{the third object of \cref{fig:qual-vae-scaling}}{%
Trellis-2 turns the sharp step in the band into a staircase at both resolutions, and SparseFlex rounds it.
The AOC-VAE keeps the corner, with small jaggies along the band that are larger at 512/2048.}{fig:qual-vae-detail-pencil}

\qdFigure{cat_053}{cat}{the fourth object of \cref{fig:qual-vae-scaling}}{%
Trellis-2 zigzags along one edge of the thin strip at both resolutions.
The AOC-VAE keeps the edge straight, with fine noise at 1024/4096; at 512/2048 it has spikes along the strip and deforms the small block next to it.}{fig:qual-vae-detail-cat}

\qdFigure{dragon_037}{dragon}{not in \cref{fig:qual-vae-scaling}}{%
On the smooth wing surface, Trellis-2 adds rows of spikes at both resolutions, and SparseFlex stays smooth.
The AOC-VAE has a few tiny specks at 1024/4096 and a short band of small spikes at 512/2048.}{fig:qual-vae-detail-dragon}

\end{document}